\PassOptionsToPackage{colorlinks}{hyperref}
\documentclass[preprint,3p,nonatbib,nopreprintline]{elsarticle}
\usepackage{placeins}
\usepackage[no-math]{fontspec}
\usepackage[table]{xcolor}

\definecolor{ink}          {HTML}{393a34}  %
\definecolor{paper}        {HTML}{faf9f5}  %
\definecolor{parchment}    {HTML}{f0ece3}  %
\definecolor{tan}          {HTML}{c8bfb0}  %
\definecolor{warmgrey}     {HTML}{998f84}

\definecolor{deeppurple}   {HTML}{5B2DA8}
\definecolor{purple}       {HTML}{7E57D6}
\definecolor{deepblue}     {HTML}{163E9E}
\definecolor{blue}         {HTML}{3D8BE0}
\definecolor{deepteal}     {HTML}{0E7F86}
\definecolor{teal}         {HTML}{22A8A0}
\definecolor{deepgreen}    {HTML}{2B8A3E}
\definecolor{green}        {HTML}{6FB52C}
\definecolor{gold}         {HTML}{D99A0B}
\definecolor{deeporange}   {HTML}{D2600C}
\definecolor{orange}       {HTML}{EE8A1C}
\definecolor{deepred}      {HTML}{C4302A}
\definecolor{red}          {HTML}{D42A1E}
\definecolor{brown}        {HTML}{7A2415}

\colorlet{linkcolour}     {deepblue}    %
\colorlet{urlcolour}      {deeppurple}  %
\colorlet{citecolour}     {deepred}     %
\colorlet{headingnumber}  {ink}         %
\definecolor{unknown}     {HTML}{C4302A}  %

\colorlet{boxframe}       {tan}
\colorlet{boxtitle}       {parchment}
\colorlet{tableband}      {deepblue!6}   %

\colorlet{algaccent}      {deepgreen}   %
\colorlet{alglight}       {green}
\colorlet{exaccent}       {deeporange}  %
\colorlet{exlight}        {orange}
\colorlet{tabaccent}      {deepteal}    %
\colorlet{tablight}       {teal}
\colorlet{solaccent}      {deeppurple}  %
\colorlet{sollight}       {purple}

\colorlet{codekeyword}    {deeppurple}  %
\colorlet{codefunction}   {deepblue}    %
\colorlet{codereturn}     {red}
\colorlet{codeoutput}     {deeporange}
\colorlet{codecomment}    {warmgrey}
\colorlet{codeliteral}    {deepteal}
\colorlet{indentone}      {orange}      %
\colorlet{indenttwo}      {teal}
\colorlet{indentthree}    {purple}

\usepackage{amsmath,amssymb,mathrsfs,dsfont,bm}
\usepackage{mleftright}
\mleftright
\usepackage{siunitx}

\usepackage{graphicx}
\usepackage{adjustbox}
\usepackage{subcaption}
\usepackage{booktabs,multirow,array,tabularx,diagbox}
\usepackage{needspace}
\usepackage{lipsum}

\usepackage{libertinust1math}
\usepackage{microtype}

\usepackage{titlesec}
\titleformat{\section}
  {\large\sffamily\bfseries\color{ink}}
  {\textcolor{headingnumber}{\thesection}}{0.7em}{}
\titleformat{\subsection}
  {\normalsize\sffamily\bfseries\color{ink}}
  {\textcolor{headingnumber}{\thesubsection}}{0.7em}{}
\titleformat{\subsubsection}[runin]
  {\normalsize\sffamily\color{ink}}{\thesubsubsection}{0.7em}{}[.]
\titlespacing*{\section}{0pt}{2.2ex plus .6ex minus .2ex}{0.8ex plus .2ex}
\titlespacing*{\subsection}{0pt}{1.6ex plus .4ex minus .2ex}{0.5ex plus .1ex}
\titlespacing*{\subsubsection}{0pt}{1.2ex plus .3ex minus .2ex}{0.6em}

\AtBeginDocument{\def\elsarticletitlealign{flushleft}}
\makeatletter
\newcommand{\tarorule}{{\color{boxframe}\hrule height 0.4pt}}
\long\def\pprintMaketitle{\clearpage
  \resetTitleCounters
  \def\baselinestretch{1}%
  \printFirstPageNotes
  \begin{\elsarticletitlealign}%
    \thispagestyle{pprintTitle}%
    {\fontsize{19}{23}\selectfont\sffamily\color{ink}\@title\par}\vskip14pt
    {\normalsize\elsauthors\par}\vskip6pt
    {\footnotesize\color{warmgrey}\elsaddress\par}\vskip18pt
    \tarorule\vskip10pt
    \ifvoid\absbox\else\unvbox\absbox\par\vskip6pt\fi
    \ifvoid\keybox\else\unvbox\keybox\par\vskip6pt\fi
    \tarorule\vskip12pt
  \end{\elsarticletitlealign}%
  \gdef\thefootnote{\arabic{footnote}}%
}
\patchcmd{\abstract}{\textbf{\@elsarticleabstitle}}
  {{\small\sffamily\bfseries\color{ink}\@elsarticleabstitle}}{}{\PackageWarning{typography}{abstract patch failed}}
\patchcmd{\MaketitleBox}{\elsaddress\par\vskip36pt}{\elsaddress\par\vskip12pt}{}{\PackageWarning{typography}{title gap patch failed}}
\makeatother

\makeatletter\let\c@author\relax\makeatother
\usepackage[
  backend      = biber,
  style        = alphabetic,
  sorting      = nyt,
  maxalphanames= 1,
  minalphanames= 1,
  maxbibnames  = 99,
  doi          = true,
  url          = true,
  eprint       = false,
]{biblatex}
\DeclareFieldFormat{url}{\url{#1}}
\DeclareFieldFormat{doi}{%
  \mkbibacro{DOI}\addcolon\space\href{https://doi.org/#1}{\nolinkurl{#1}}}
\usepackage{hyperref}
\usepackage{xurl}
\usepackage{orcidlink}
\usepackage[nameinlink]{cleveref}
\crefname{section}{Section}{Sections}
\crefname{subsection}{Section}{Sections}
\crefname{subsubsection}{Section}{Sections}
\crefname{appendix}{Appendix}{Appendices}
\crefname{figure}{Figure}{Figures}
\crefname{table}{Table}{Tables}
\crefname{equation}{Equation}{Equations}

\AtBeginDocument{%
  \hypersetup{
    linkcolor  = linkcolour,
    urlcolor   = urlcolour,
    citecolor  = citecolour,
  }%
}
\let\oldhref\href
\renewcommand{\href}[2]{\oldhref{#1}{{\fontseries{b}\selectfont #2}}}

\usepackage{tikz}
\usepackage{tcolorbox}

\tcbuselibrary{skins,breakable}

\tcbset{
  taro/.style={
    enhanced,
    colframe         = boxframe,
    boxrule          = 0.6pt,
    arc              = 3pt,
    borderline north = {3pt}{0.5pt}{#1},
    colbacktitle     = boxtitle,
    coltitle         = ink,
    fonttitle        = \normalsize\sffamily,
    toptitle         = 5pt,
    bottomtitle      = 3pt,
    titlerule        = 0.4pt,
    titlerule style  = boxframe,
    colback          = white,
    top = 6pt, bottom = 6pt, left = 6pt, right = 6pt,
    before upper     = {\parindent=0pt},
  },
}

\newcommand{\taroboxtitle}[5]{%
  {\bfseries\textcolor{#1}{#3}}%
  \enspace{\textcolor{boxframe}{\large\textbar}}\enspace
  \textcolor{#2}{#4}\hfill\textcolor{#2}{#5}%
}

\newcounter{algbox}\crefname{algbox}{Algorithm}{Algorithms}
\newtcolorbox{algbox}[3][]{%
  taro = algaccent,
  code = {\refstepcounter{algbox}},
  title = {\taroboxtitle{algaccent}{alglight}{Algorithm~\thealgbox}%
    {\juliaextrabold #2}{#3}},
  top = 4pt,
  #1}

\newcounter{example}\crefname{example}{Example}{Examples}
\newtcolorbox{example}[2][]{%
  taro = exaccent,
  code = {\refstepcounter{example}},
  title = {\taroboxtitle{exaccent}{exlight}{Example~\theexample}{#2}{}},
  top = 8pt,
  #1}

\newcounter{thtable}\crefname{thtable}{Table}{Tables}
\newtcolorbox{thtable}[3][]{%
  taro = tabaccent,
  code = {\refstepcounter{thtable}},
  title = {\taroboxtitle{tabaccent}{tablight}{Table~\thethtable}{#2}{#3}},
  top = 4pt,
  halign = center,
  before upper = {\small\color{ink}\setlength{\tabcolsep}{5pt}%
                  \arrayrulecolor{boxframe}},
  #1}

\newcounter{figbox}\crefname{figbox}{Solution}{Solutions}
\newtcolorbox{figbox}[3][]{%
  taro = solaccent,
  code = {\refstepcounter{figbox}},
  title = {\taroboxtitle{solaccent}{sollight}{Solution~\thefigbox}{#2}{#3}},
  grow to left by  = 0.3\marginparwidth,
  grow to right by = 0.3\marginparwidth,
  halign = center,
  fontlower = \small,
  halign lower = justify,
  segmentation style = {boxframe, solid},
  #1}

\usepackage[
  indLines       = true,
  noEnd          = true,
  italicComments = true,
  rightComments  = true,
  commentColor   = codecomment,
]{algpseudocodex}

\newfontfamily\juliamono{IBMPlexMono}[
  Extension   = .otf,
  UprightFont = *-Regular,
  BoldFont    = *-Bold,
  FontFace    = {sb}{n}{*-SemiBold},
  FontFace    = {eb}{n}{*-Bold},
]
\newcommand{\juliaextrabold}{\juliamono\fontseries{eb}\selectfont}

\newcommand{\pkg}[1]{\textnormal{{\small\juliamono #1}}}

\algrenewcommand\algorithmicif       {\textcolor{codekeyword}{\textbf{if}}}
\algrenewcommand\algorithmicthen     {\textcolor{codekeyword}{\textbf{then}}}
\algrenewcommand\algorithmicelse     {\textcolor{codekeyword}{\textbf{else}}}
\algrenewcommand\algorithmicfor      {\textcolor{codekeyword}{\textbf{for}}}
\algrenewcommand\algorithmicforall   {\textcolor{codekeyword}{\textbf{for all}}}
\algrenewcommand\algorithmicdo       {\textcolor{codekeyword}{\textbf{do}}}
\algrenewcommand\algorithmicwhile    {\textcolor{codekeyword}{\textbf{while}}}
\algrenewcommand\algorithmicrepeat   {\textcolor{codekeyword}{\textbf{repeat}}}
\algrenewcommand\algorithmicuntil    {\textcolor{codekeyword}{\textbf{until}}}
\algrenewcommand\algorithmicreturn   {\textcolor{codereturn}{\textbf{return}}}
\algrenewcommand\algorithmicoutput   {\textcolor{codeoutput}{\textbf{output}}}
\algrenewcommand\algorithmicprocedure{\textcolor{codefunction}{\textsc{procedure}}}
\algrenewcommand\algorithmicfunction {\textcolor{codefunction}{\textsc{function}}}

\makeatletter
\tikzset{
  algpxIndentLine/.style={
    draw, line width=0.55pt,
    /utils/exec={%
      \ifcase\value{ALG@nested}\or
        \pgfkeysalso{color=indentone!60}\or
        \pgfkeysalso{color=indenttwo!60}\else
        \pgfkeysalso{color=indentthree!60}%
      \fi
    }
  }
}
\makeatother

\newcommand{\best}[1]{\ifmmode\bm{#1}\else\textbf{#1}\fi} %

\newcommand{\orcidauthor}[1]{\hspace{2pt}\orcidlink{#1}}

\begin{document}

\begin{frontmatter}

\title{
  {Robust and accurate physics-informed neural networks}
}

\author[ox]{Joseph Webb\orcidauthor{0000-0002-3473-5625}}
\author[ox]{Coralia Cartis\orcidauthor{0000-0002-0963-5550}}

\affiliation[ox]{organisation={Mathematical Institute, University of Oxford, United Kingdom}}

\makeatletter
\gdef\elsauthors{\normalsize
  \begin{minipage}[t]{\textwidth}
  \begin{tabular}[t]{@{}l@{}}Joseph Webb\orcidauthor{0000-0002-3473-5625}\\[-1pt]
    {\footnotesize\href{mailto:joseph.webb@worc.ox.ac.uk}{\texttt{\mdseries joseph.webb@worc.ox.ac.uk}}}\end{tabular}\hspace{2.2em}%
  \begin{tabular}[t]{@{}l@{}}Coralia Cartis\orcidauthor{0000-0002-0963-5550}\\[-1pt]
    {\footnotesize\href{mailto:coralia.cartis@maths.ox.ac.uk}{\texttt{\mdseries coralia.cartis@maths.ox.ac.uk}}}\end{tabular}\hfill
  \begin{tabular}[t]{@{}r@{}}{\footnotesize\itshape Mathematical Institute}\\[-1pt]
    {\footnotesize\itshape University of Oxford, United Kingdom}\end{tabular}
  \end{minipage}}
\gdef\elsaddress{\vskip-18pt}
\makeatother
\begin{abstract}
We present a robust approach to training physics-informed neural networks (PINNs) that yields highly accurate solutions of partial differential equations (PDEs) based on substantial improvements to our DSGNAR optimiser and framework. These consist of a careful interplay of modified step and model selection procedures. By exploiting the curvature that a Gauss–Newton model neglects, the trial steps of the optimiser’s search are efficiently corrected, and this curvature is further leveraged to determine step lengths. Further changes, such as a truncated factorisation, reduce the cost of each iteration and make the choice of step more reliable. Our new DSGNAR algorithm brings new classes of problems within reach of PINNs. We demonstrate that using PINNs, Navier--Stokes problems can now be solved to near machine precision, the chaotic Kuramoto--Sivashinsky equation to the accuracy of spectral schemes in double precision, and the Black--Scholes--Barenblatt equation in 100 dimensions to machine precision at 99\% of sampled points. We also obtain complex flow phenomena with PINNs, including a vortex street behind a cylinder at Reynolds number 1000 and cascades of nested corner eddies in a lid-driven cavity at Reynolds number 10{,}000. The same optimiser solves inverse problems, recovering unknown coefficients and fields from sparse data. The optimiser can also obtain approximate solutions accurate to more than 3 figures for many PDEs within seconds.

We also present a package for training PINNs and a website of examples, available at \url{https://taro.wephy.com}.
\end{abstract}

\end{frontmatter}

\begin{center}
\begin{minipage}[t]{0.318\textwidth}\includegraphics[width=\linewidth]{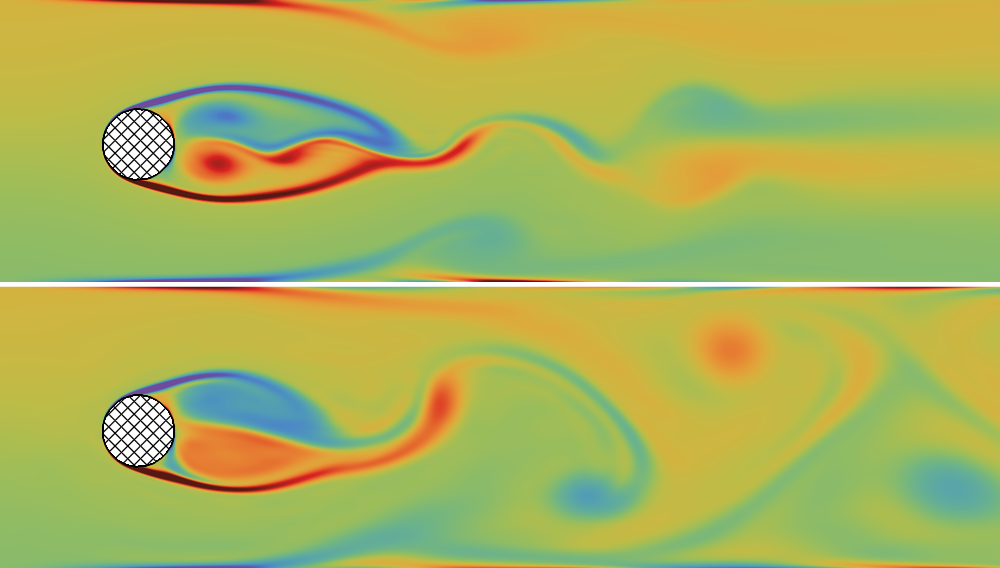}\par\nointerlineskip\vspace{3pt}{\scriptsize\strut Cylinder wake \hfill $\mathrm{Re} = 1000$\par}\end{minipage}\hfill
\begin{minipage}[t]{0.318\textwidth}\includegraphics[width=\linewidth]{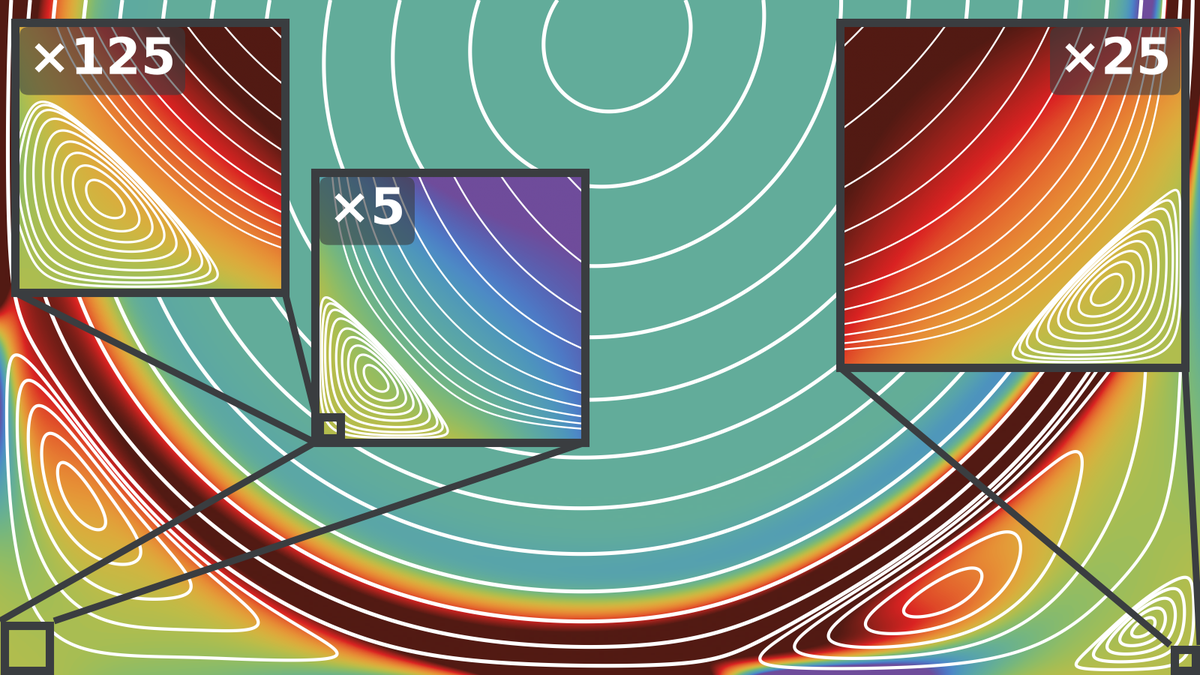}\par\nointerlineskip\vspace{3pt}{\scriptsize\strut Lid-driven cavity \hfill $\mathrm{Re} = 10{,}000$\par}\end{minipage}\hfill
\begin{minipage}[t]{0.318\textwidth}\includegraphics[width=\linewidth]{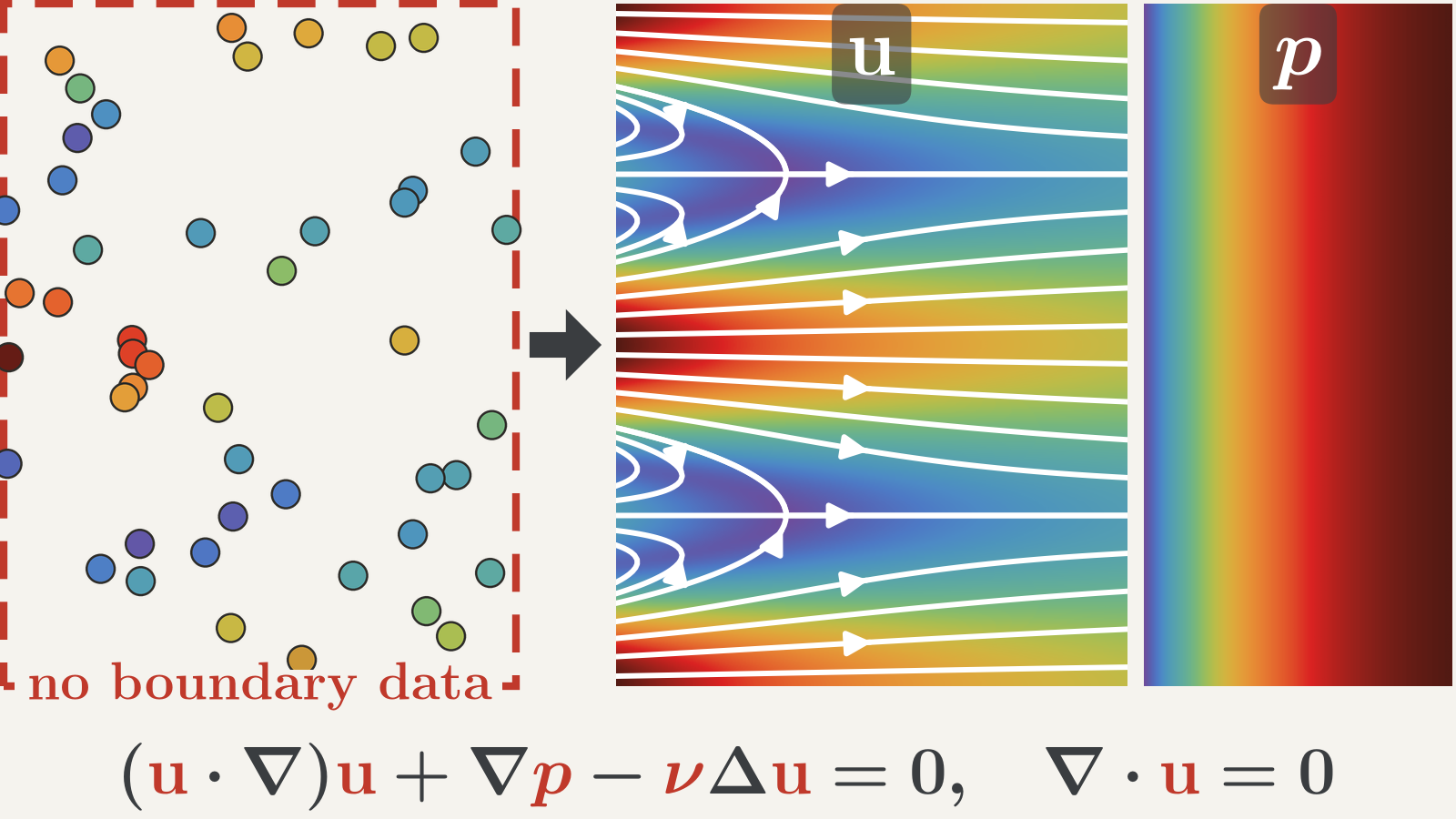}\par\nointerlineskip\vspace{3pt}{\scriptsize\strut Steady flow from 50 velocity samples \hfill $3.9 \times 10^{-14}$\par}\end{minipage}\par\vspace{8pt}
\begin{minipage}[t]{0.318\textwidth}\includegraphics[width=\linewidth]{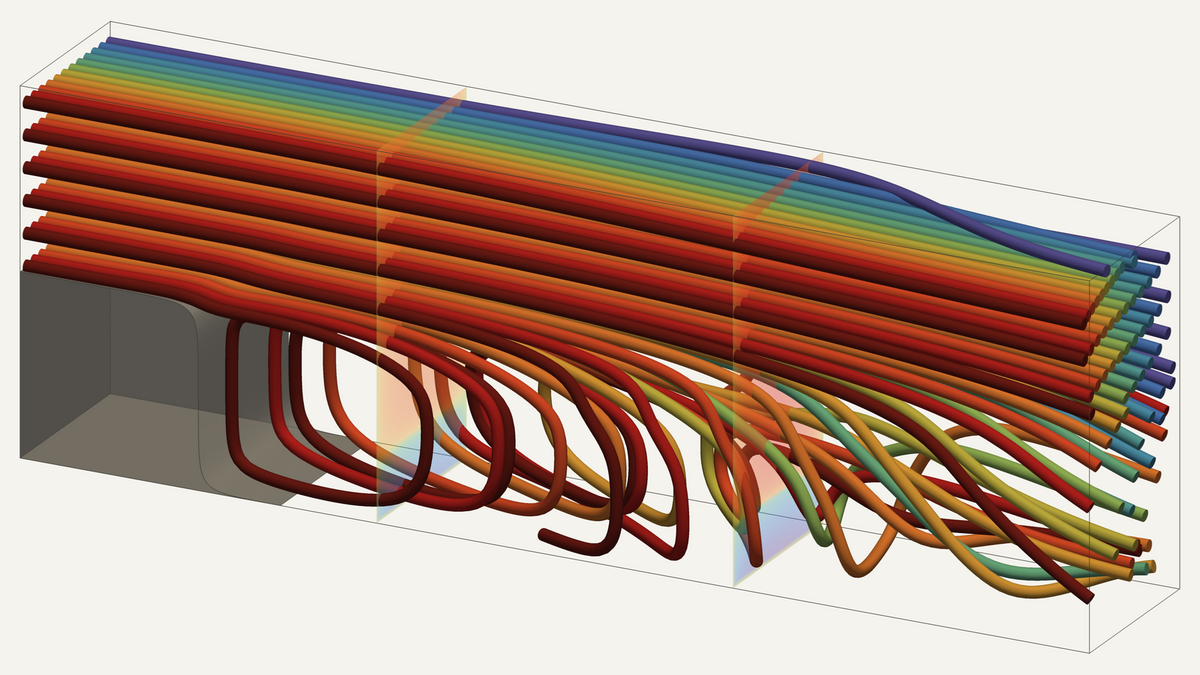}\par\nointerlineskip\vspace{3pt}{\scriptsize\strut 3D backward-facing step \hfill $2.8 \times 10^{-7}$\par}\end{minipage}\hfill
\begin{minipage}[t]{0.318\textwidth}\includegraphics[width=\linewidth]{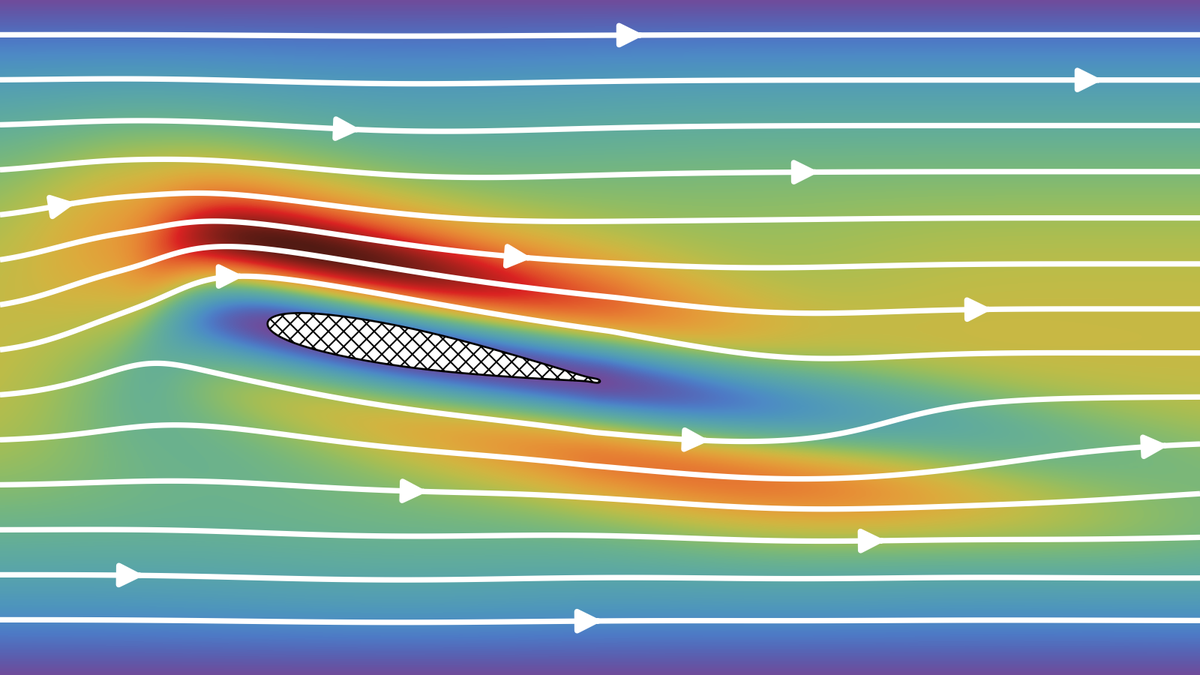}\par\nointerlineskip\vspace{3pt}{\scriptsize\strut NACA 0012 \hfill $1.3 \times 10^{-11}$\par}\end{minipage}\hfill
\begin{minipage}[t]{0.318\textwidth}\includegraphics[width=\linewidth]{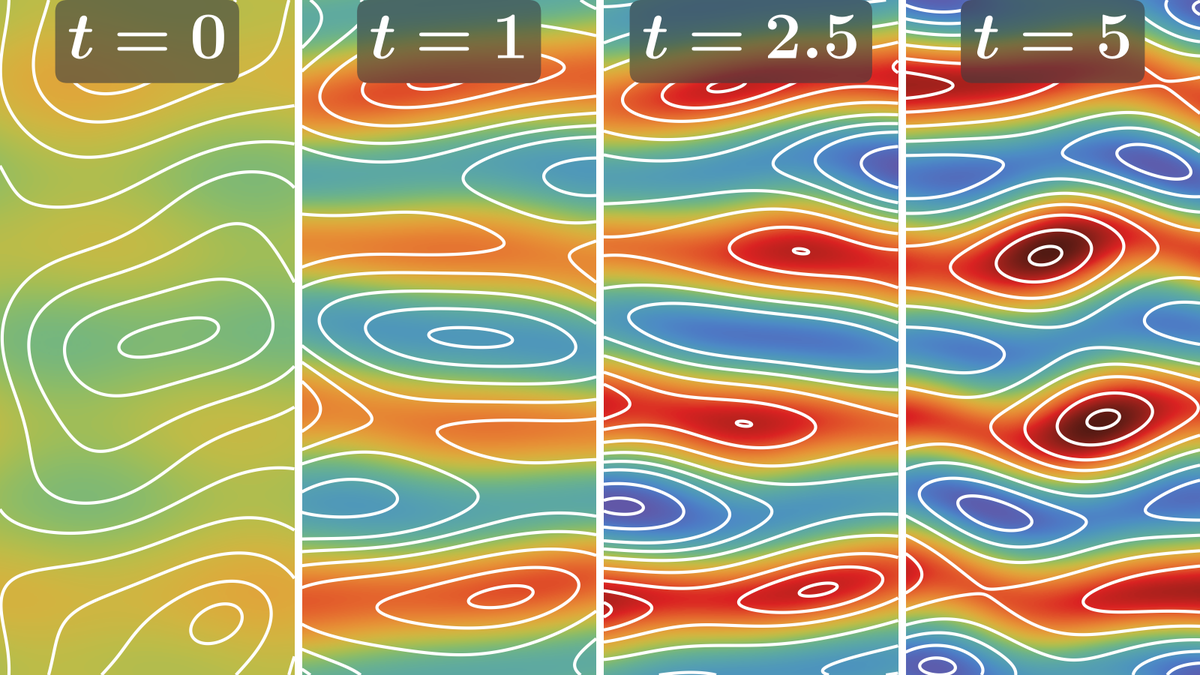}\par\nointerlineskip\vspace{3pt}{\scriptsize\strut Kolmogorov flow \hfill $5.7 \times 10^{-7}$\par}\end{minipage}\par\vspace{8pt}
\begin{minipage}[t]{0.318\textwidth}\includegraphics[width=\linewidth]{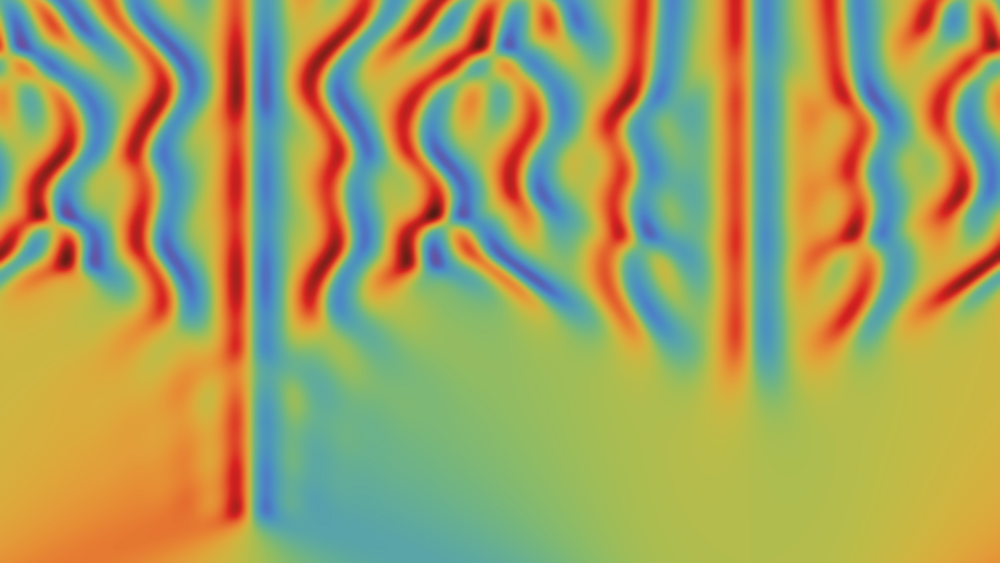}\par\nointerlineskip\vspace{3pt}{\scriptsize\strut Kuramoto--Sivashinsky \hfill $1.7 \times 10^{-10}$\par}\end{minipage}\hfill
\begin{minipage}[t]{0.318\textwidth}\includegraphics[width=\linewidth]{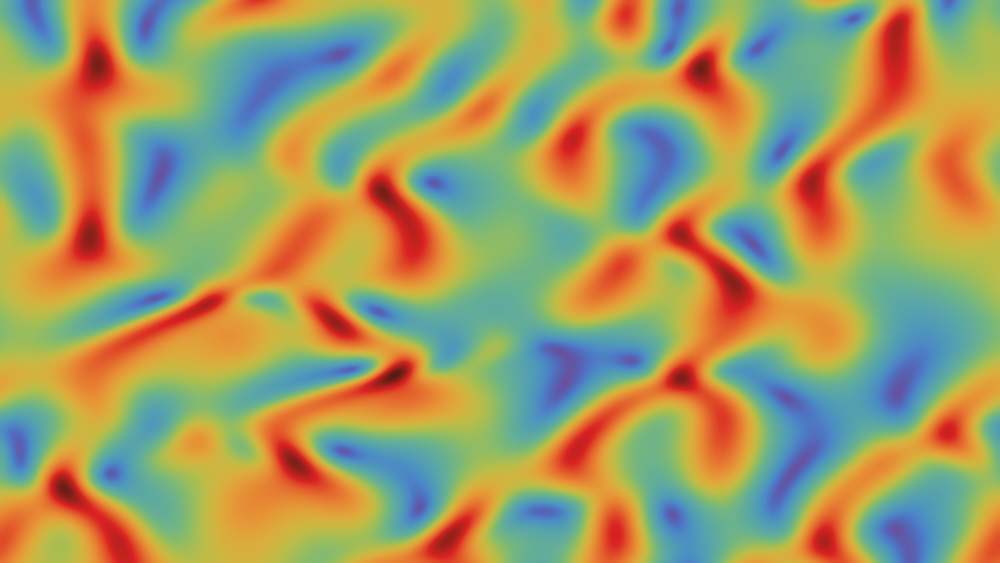}\par\nointerlineskip\vspace{3pt}{\scriptsize\strut Complex Ginzburg--Landau \hfill $9.6 \times 10^{-11}$\par}\end{minipage}\hfill
\begin{minipage}[t]{0.318\textwidth}\includegraphics[width=\linewidth]{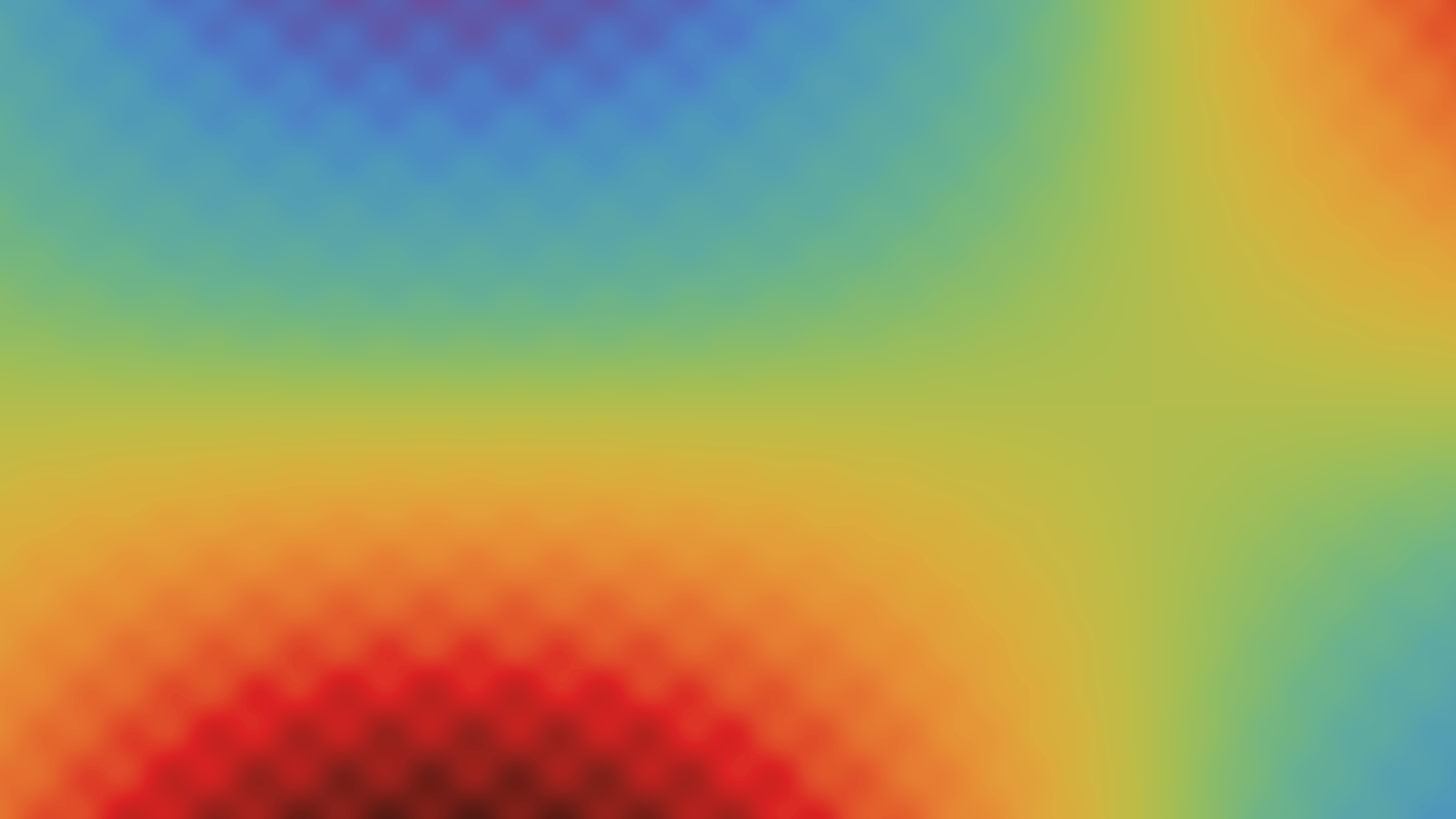}\par\nointerlineskip\vspace{3pt}{\scriptsize\strut Multiscale diffusion \hfill $6.8 \times 10^{-13}$\par}\end{minipage}\par\vspace{8pt}
\begin{minipage}[t]{0.318\textwidth}\includegraphics[width=\linewidth]{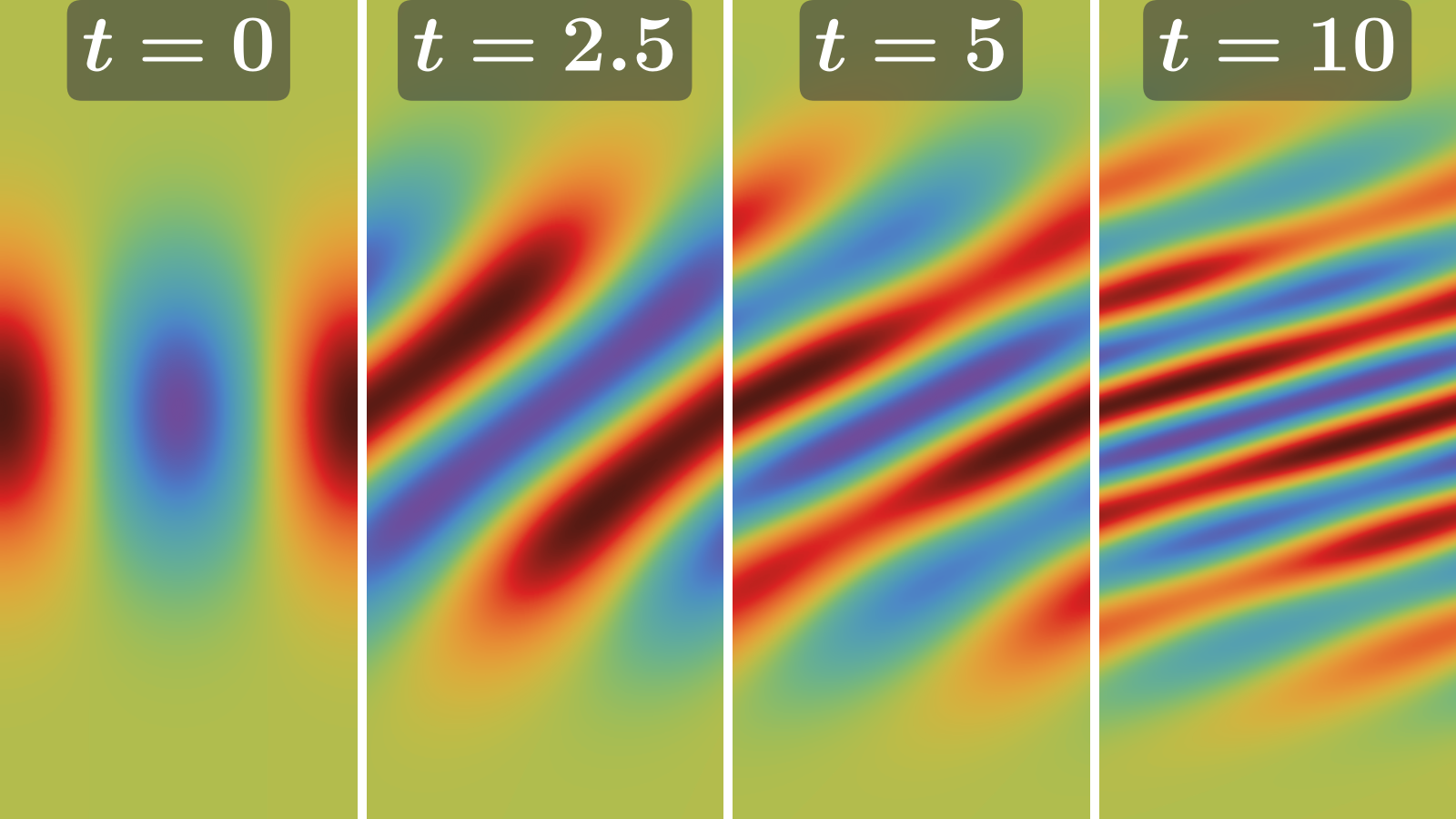}\par\nointerlineskip\vspace{3pt}{\scriptsize\strut Landau damping \hfill $1.2 \times 10^{-11}$\par}\end{minipage}\hfill
\begin{minipage}[t]{0.318\textwidth}\includegraphics[width=\linewidth]{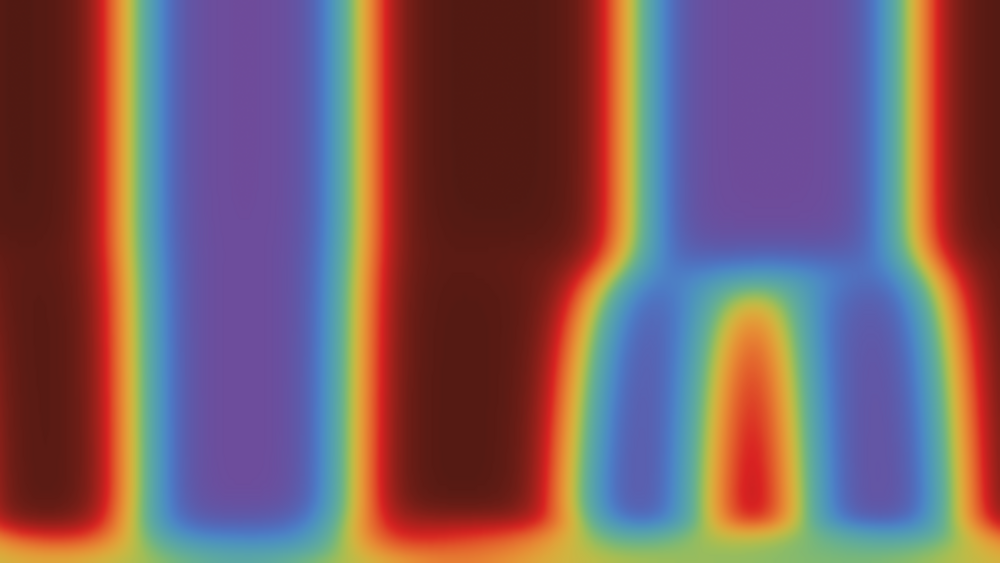}\par\nointerlineskip\vspace{3pt}{\scriptsize\strut Cahn--Hilliard \hfill $2.4 \times 10^{-14}$\par}\end{minipage}\hfill
\begin{minipage}[t]{0.318\textwidth}\includegraphics[width=\linewidth]{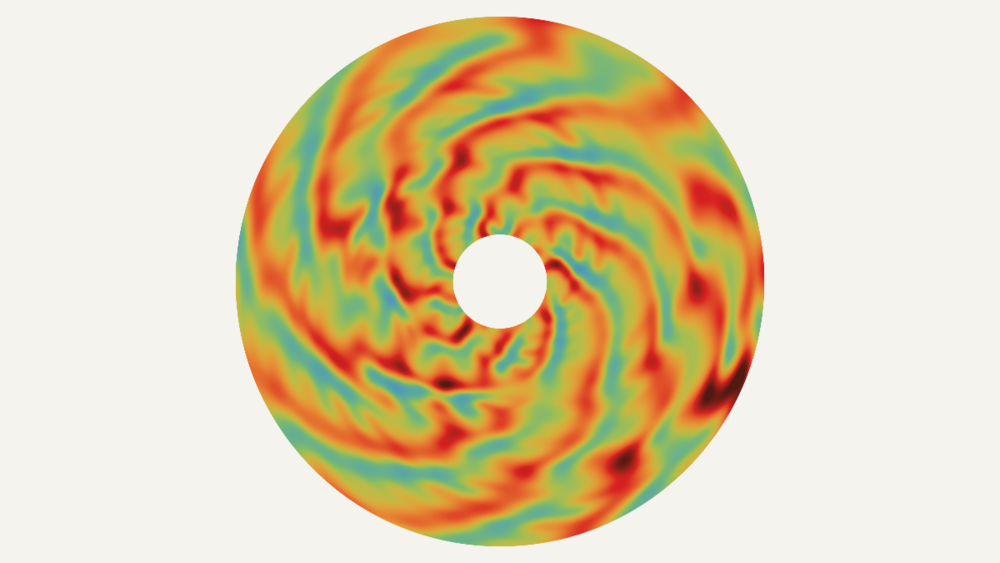}\par\nointerlineskip\vspace{3pt}{\scriptsize\strut Lorenz-96 \hfill $2.4 \times 10^{-12}$\par}\end{minipage}

\end{center}

\clearpage
\noindent{\small\textsc{On the title page.}}\enspace {\small Each panel is a solution computed by a PINN trained with the updated DSGNAR optimiser. The first row shows two phenomena, labelled by their Reynolds numbers, and an inverse problem, whose number is the relative error of the recovered viscosity; the velocity $\bm{u}$, solved for simultaneously from just the 50 samples, has a relative $L^2$ error of $5.3 \times 10^{-11}$. The number beside every other panel is the relative $L^2$ error of its solution ($\ell^2$ for Ginzburg--Landau) against a reference or exact solution. The page of each problem on the website, \url{https://taro.wephy.com}, gives its error in further norms. All are trained with the same optimiser, at its default settings except where \cref{sec:experiments} says otherwise, and problems differ only in their objective and architecture.\par}

\vspace{14pt}
\begin{center}
\begin{tikzpicture}[x=1pt, y=1pt, line cap=round]
  \definecolor{ornament}{gray}{0.55}
  \draw[ornament, line width=0.4pt] (-150, 0) -- (-46, 0);
  \draw[ornament, line width=0.6pt, domain=-46:46, samples=240, smooth]
    plot (\x, {6.5*exp(-((\x+46)/30))*sin(deg(\x*0.42+19.32))});
  \fill[ornament] (46, 0) circle (1.3pt);
  \draw[ornament, line width=0.4pt] (52, 0) -- (150, 0);
\end{tikzpicture}
\end{center}
\vspace{6pt}

\tableofcontents
\clearpage

\section{Introduction}
\label{sec:introduction}
Physics-informed neural networks (PINNs)~\cite{Raissi2019Physics-InformedEquations,Sirignano2018DGM} are a powerful tool in scientific machine learning (SciML) for forward and inverse problems involving differential equations. A PINN represents the solution by a neural network, and an optimiser updates the network's parameters to \textit{minimise} its violations of the equations, conditions and data of the problem. Neural networks suit this task for their representation power and because modern machine-learning frameworks differentiate them efficiently and accurately, both in the inputs, for the differential equations, and in the parameters, for the optimiser. Classical solvers are extraordinarily effective in many areas, yet many frontier problems remain difficult: high-dimensional systems, irregular geometries, inverse problems, multiscale dynamics, and the coupling of sensor data. The PINN formulation needs no mesh, treats forward and inverse problems in the same way, and extends readily to high dimensions and complicated geometries~\cite{Karniadakis2021Physics-informedLearning}, which makes it a strong candidate for these problems.

Since the inception of PINNs, however, one severe weakness has remained: their accuracy. Many existing optimisation algorithms have been tried with PINNs, including those that succeed in other machine-learning applications~\cite{Kingma2015Adam,Liu1989Limited}, yet PINN solutions have stayed many orders of magnitude less accurate than those of classical solvers, even on the limited problems they could tackle. In particular, these optimisers consistently fail to find parameters at which the residual is near the level of rounding error, although such parameters are expected to exist for the PDE problems tested. Until recently, a well-tuned PINN in double precision could be expected to reach at most eight figures of accuracy ~\cite{Kiyani2025OptimizingNetworks, Jnini2026Curvature}, although double precision carries about sixteen significant figures. Higher accuracy had been reached only by changing the model, with a sequence of networks that each fit the remaining error, and only on simple problems, such as a linear diffusion equation in one space dimension with a polynomial solution, to a relative error of about $5 \times 10^{-11}$~\cite{Wang2024MultiStage}. This lack of accuracy has increasingly been attributed to the optimisation algorithms~\cite{Rathore2024ChallengesPerspective,Kiyani2025OptimizingNetworks}, rather than to other causes such as the formulation itself. Training a PINN is a nonlinear least-squares problem that is non-convex and severely ill-conditioned. The ill-conditioning comes mainly through the network rather than the equations, and so does not prevent accurate solutions. The conditions also differ in scale by orders of magnitude. Further difficulties come from how the conditions are weighted~\cite{Wang2021Gradient,Wang2022NTK} and from how and where the collocation points are sampled~\cite{Wu2023Sampling}.

This difficulty in training PINNs has been studied widely. \textcite{Krishnapriyan2021Failure} traced failures on particular problems to the loss landscape rather than the network. Besides Adam~\cite{Kingma2015Adam} and L-BFGS~\cite{Liu1989Limited}, other proposals include NysNewton-CG~\cite{Rathore2024ChallengesPerspective}, SOAP~\cite{Vyas2025SOAP,Wang2025GradientPerspective} and the self-scaled BFGS and Broyden methods~\cite{Al-Baali1998NumericalAlgorithms,Urban2025UnveilingBe,Kiyani2025OptimizingNetworks}. The energy natural gradient of \textcite{Muller2023AchievingDescent} is a Gauss--Newton step, and it reduced errors by several orders of magnitude compared with Adam. Its cost has been reduced by matrix-free solves~\cite{Jnini2026GaussNewton}, Kronecker factors~\cite{Dangel2024Kronecker-FactoredNetworks}, the Woodbury identity with SPRING~\cite{Guzman-Cordero2025ImprovingRandomization,Goldshlager2024Kaczmarz} and sketching~\cite{BestMckay2025Near-OptimalNetworks}. \textcite{Jnini2026Curvature} recently gave a comprehensive study of curvature-aware optimisers for PINNs, with efficient implementations of several of the methods above. In our earlier work~\cite{Webb2026Optimisation} we created an optimiser tailored to the PINN problem: \textbf{DSGNAR}, a doubly sketched Gauss--Newton optimiser. It belongs to the randomised Gauss--Newton methods~\cite{Pilanci2017NewtonConvergence,Cartis2022Randomised,Bellavia2025ALeast-Squares}, and is unique among them in sketching both sides of the problem, and in its novel computation of steps. Unlike the matrix-free methods above, it forms a small sketch of the Jacobian, reduced in both its rows and its columns~\cite{Halko2011FindingDecompositions,Martinsson2020RandomizedAlgorithms}.

The PINN optimisation problem differs from other machine-learning tasks. Most importantly, its training data are uncorrupted, and there is no risk of overfitting: a loss of zero is not only possible but desired. This motivates the novel step selection of DSGNAR. At each iteration, it takes the step for which the measured decrease of the objective is a prescribed fraction of the decrease that its model predicts, a desired target ratio. A short step realises nearly all of its predicted decrease, so a low target ratio is met by a long step that still guarantees some small decrease in the true objective. DSGNAR runs in two stages, and in the first its target ratio is low. Unusually for an optimiser, it avoids large decreases of the objective in this stage: it finds steps that would decrease the objective significantly more, but does not take them. The long steps that it takes instead can leave the neighbourhood of a local minimum near the current iterate. In the regularised model that we choose, a longer step also has a smaller regularisation $\lambda$, and as $\lambda$ decreases over the iterations of the first stage, DSGNAR is navigating parameter space until the data can be best utilised and the PINN problem can be solved accurately. Only in its second stage, once $\lambda$ begins to increase and the quality of the final minimum is essentially decided, does it prioritise decreasing the objective.

DSGNAR also guards against ill-conditioning in every operation: each is numerically safe and avoids any amplification of the condition number.
On many benchmark PDE problems it reached relative errors near machine precision, showing for the first time that a plain PINN can be trained this accurately. Those results suggested that more was possible, which we aim for in this paper: high accuracy on much harder problems, reached more reliably and in less time.

This paper presents a major update to the DSGNAR optimiser and how it trains PINNs. The update consists of a careful interplay of modified step and model selection procedures. Its main improvements make use of the curvature of the residual, the function that maps the network's parameters to the vector of residuals. This curvature is the term that the Gauss--Newton model, which linearises the residual, neglects, and it differs greatly from one problem to another. Accounting for it changes the step that DSGNAR selects at every iteration. Geodesic acceleration~\cite{transtrum2011geodesic} corrects each trial step of DSGNAR's search for this curvature, which we implement by reusing the existing factorisation, with just two further residual evaluations per iteration. The curvature is measured and approximated in such a way that it can be used efficiently and effectively by DSGNAR's many trial steps. It also selects the step lengths themselves: in the first stage, the target ratio that each step must meet is now set by the curvature measured along recent steps, in place of a fixed target. A telescoping search locates the target step more precisely, and with fewer evaluations of the objective, than the single grid of the original DSGNAR, and a truncated factorisation computes the steps in a Krylov subspace only as large as a backward-error test requires, rather than factorising the sketched Jacobian in full.

Simple and difficult, small- and large-scale, forward and inverse problems are all solved accurately by the same optimiser, typically with no tuning whatsoever (\cref{sec:experiments}). The forward problems range from chaotic systems of ordinary differential equations to the Navier--Stokes equations in three dimensions. A chaotic Kuramoto--Sivashinsky equation problem, for example, is solved to a relative error of $1.7 \times 10^{-10}$, where the best PINN error besides DSGNAR (that we know of) is $6.5 \times 10^{-4}$~\cite{Kiyani2025OptimizingNetworks}. At the final time, its error, $5.6 \times 10^{-10}$, is within a factor of about two of the smallest error of the ETDRK4 spectral scheme of \textcite{Kassam2005Fourth} in double precision, and lower than that scheme's error at 41 of the 47 timesteps between $1.25 \times 10^{-5}$ and $2.9 \times 10^{-5}$. For the Cahn--Hilliard equation the PINN, at $2.4 \times 10^{-14}$, is at least eighty times more accurate than that scheme at every timestep.
In inverse problems, the unknown coefficients of an equation are recovered together with its solution. For Kovasznay flow~\cite{Kovasznay1948Laminar}, the viscosity is recovered to a relative error of $3.9 \times 10^{-14}$, along with the flow fields, from just 50 samples of the velocity and with no boundary conditions given. Flows for which no reference solution is available are judged instead against experiment and theory, and the PINNs reproduce their known phenomena (\cref{sec:phenomena}). Behind a cylinder in a channel, a pair of recirculating eddies appears at a Reynolds number of about $5.5$ and lengthens linearly with it, as observed in experiments~\cite{Taneda1956Wakes}. At a Reynolds number of 1000 the PINN reproduces the shedding of a vortex street. In a lid-driven cavity, further eddies appear below the lid as the Reynolds number rises from 1000 to 10{,}000. Each bottom corner holds a cascade of three nested eddies of alternating sign, the last with a largest $\lvert\psi\rvert$ about five million times smaller than the first in the bottom-right corner, and four hundred million times smaller in the bottom-left; any eddies smaller still would lie in a region that contains no collocation points. At a Reynolds number of 12{,}000 the flow computed by the PINN is unsteady, as expected for this cavity at that Reynolds number~\cite{Shen1991Hopf}. In Stokes flow in a triangle driven by its lid, the PINN resolves five, and arguably six, of the nested corner eddies predicted by \textcite{Moffatt1964Eddies}, each about 400 times weaker than the one above it, with peak speeds of $6.7 \times 10^{-12}$ in the fifth and $1.7 \times 10^{-14}$ in the sixth.

The paper is organised as follows. \Cref{sec:background} states the training of a PINN as a nonlinear least-squares problem, and recalls the Gauss--Newton, Levenberg--Marquardt and trust-region methods on which DSGNAR builds. \Cref{sec:framework} restates DSGNAR, and \cref{sec:extending} presents the improvements. DSGNAR is implemented in the
JAX~\cite{JAX2018} package \pkg{taro} (\cref{sec:package}). Every result is published on the Taro website\footnote{\url{https://taro.wephy.com}}, together with many further solved problems, each with its formulation, training statistics, reference solution and, where available, a comparison with previous results (\cref{sec:website}).

\section{Background}
\label{sec:background}

\subsection{Problem setup}

We consider an initial-boundary value problem: on a space-time domain $\Omega \times [0, T]$, we have a triplet of operators $(\bm{\mathcal{P}}, \bm{\mathcal{I}}, \bm{\mathcal{B}})$ acting on a solution $\bm{u}$. For a system of $n$ equations, the problem is expressed as:
\begin{align*}
    \bm{\mathcal{P}}\bm{u} &= \bm{0}, & (\bm{x}, t) &\in \Omega \times [0, T],  \\
    \bm{\mathcal{I}}\bm{u} &= \bm{0}, & (\bm{x}, t) &\in \Omega \times \{0\},  \\
    \bm{\mathcal{B}}\bm{u} &= \bm{0}, & (\bm{x}, t) &\in \partial\Omega \times [0, T],
\end{align*}
with $\bm{u}: \Omega \times [0, T] \to \mathbb{R}^n$. With the composite operator $\bm{\mathcal{F}}$:
\begin{equation*}
    \bm{\mathcal{F}}\bm{u} = \begin{pmatrix}\bm{\mathcal{P}}\bm{u} \\
    \bm{\mathcal{I}}\bm{u} \\
    \bm{\mathcal{B}}\bm{u}
\end{pmatrix},\end{equation*}
the solution $\bm{u}$ satisfies the operator identity $\bm{\mathcal{F}}\bm{u} = \bm{0}$, that is, $\bm{u} \in \ker(\bm{\mathcal{P}}) \cap \ker(\bm{\mathcal{I}}) \cap \ker(\bm{\mathcal{B}})$. A PINN approximates the solution by a neural network $\bm{u}_{\bm\theta}$, with trainable parameters $\bm{\theta} \in \mathbb{R}^{d_{\bm\theta}}$, by optimising for $\bm{\mathcal{F}} \bm{u}_{\bm\theta}(\bm{x}, t) = \bm{0}$. Data to be matched add a component $\bm{\mathcal{D}}\bm{u} = \bm{0}$ on their own domain. In an inverse problem, the parameters $\bm\theta$ also include the unknowns of $\bm{\mathcal{F}}$.

\subsection{PINNs as nonlinear least squares}

The problem is written as scalar conditions $\mathcal{F}^{(m)} \bm{u} = 0$, $m = 1, \dots, M$, one for each component of each equation, so the incompressible Navier--Stokes equations in two dimensions give three, before any initial or boundary conditions. Each condition is imposed at \textit{collocation points}, a set of samples $\mathcal{X}^{(m)}$ from the domain on which it holds. \textit{Training} refers to the optimisation of $\bm\theta$ over iterations $k = 0, 1, 2, \dots$ until termination. At iteration $k$ the objective is the weighted mean squared residual of every condition,
\begin{equation}
	\mathcal{L}_k(\bm{\theta}) := \dfrac{1}{2} \lVert \bm{\mathcal{F}}\bm{u}_{\bm\theta} \rVert ^2_{\bm{\mathcal{X}}, \bm{w}_k} = \dfrac{1}{2} \sum_{m=1}^{M} \frac{w_k^{(m)}}{|\mathcal{X}^{(m)}|} \sum_{(\bm{x}, t) \in \mathcal{X}^{(m)}}  \bigl[ \mathcal{F}^{(m)}\bm{u}_{\bm\theta}(\bm{x}, t) \bigr]^2.\label{eq:variation_objective}
\end{equation}
The weights $\bm{w}_k$ change between iterations to handle the scales of the conditions, which can differ by orders of magnitude and change during training (\cref{sec:weights}).

Absorbing the factor $\sqrt{w_k^{(m)} / \lvert \mathcal{X}^{(m)} \rvert}$ into each residual gives a nonlinear least-squares problem:
\begin{equation}
    \mathcal{L}_k(\bm\theta) = \frac{1}{2} \sum_{j=1}^{N} (r^{(j)}(\bm\theta))^2 = \frac{1}{2} \lVert \mathbf{r}(\bm\theta) \rVert^2,
    \qquad N = \sum_{m=1}^{M} \lvert \mathcal{X}^{(m)} \rvert.\label{eq:nlls}
\end{equation}

\subsection{Gauss--Newton and Levenberg--Marquardt steps}
\label{sec:lm}

A nonlinear least squares objective, as in \cref{eq:nlls}, has residuals $r^{(j)}: \mathbb{R}^{d_{\bm\theta}} \to \mathbb{R}$, and thus the Jacobian $\mathbf{J}(\bm\theta) \in \mathbb{R}^{N \times d_{\bm\theta}}$ has the gradients $\nabla r^{(j)}(\bm\theta)^\mathsf{T}$ as its rows. Let the Jacobian and residual vector evaluated at $\bm\theta_k$ be $\mathbf{J}_k$ and $\mathbf{r}_k$. The gradient and Hessian of the objective are
\begin{equation*}
    \nabla \mathcal{L}_k(\bm\theta_k)
    = \mathbf{J}_k^\mathsf{T} \mathbf{r}_k,
    \qquad
    \nabla^2 \mathcal{L}_k(\bm\theta_k) = \mathbf{J}_k^\mathsf{T} \mathbf{J}_k + \sum_{j=1}^{N} r^{(j)}(\bm\theta_k) \nabla^2 r^{(j)}(\bm\theta_k).
\end{equation*}
The Gauss--Newton method approximates the Hessian with the positive semi-definite $\mathbf{J}_k^\mathsf{T}\mathbf{J}_k$, and minimises the linearised model $\tfrac{1}{2} \lVert \mathbf{r}_k + \mathbf{J}_k\mathbf{p} \rVert^2$. When $\mathbf{J}_k$ is ill-conditioned, this step can be arbitrarily long, far beyond where the linearisation is a good approximation. The Levenberg--Marquardt (LM) method~\cite{Levenberg1944ASquares,Marquardt1963AnParameters} regularises the model, which gives the steps
\begin{equation*}
    \mathbf{p}^{\textsf{LM}}_k(\lambda) = \operatorname*{arg\,min}_{\mathbf{p}}\;
    \tfrac{1}{2} \lVert \mathbf{r}_k + \mathbf{J}_k\mathbf{p} \rVert^2 + \tfrac{\lambda}{2} \lVert \mathbf{p} \rVert^2
    = -\bigl(\mathbf{J}_k^\mathsf{T}\mathbf{J}_k + \lambda \mathbf{I}\bigr)^{-1} \mathbf{J}_k^\mathsf{T} \mathbf{r}_k,
    \qquad \lambda \ge 0.
\end{equation*}
The parameter $\lambda$ moves the step from the Gauss--Newton step at $\lambda = 0$ towards a short step along $-\nabla\mathcal{L}_k(\bm\theta_k)$ as $\lambda \to \infty$.

\subsection{Trust-region methods}
\label{sec:trust-region}

A trust-region (TR) method~\cite{Nocedal2006NumericalOptimization} bounds the step directly. At each iteration it minimises the model within a ball of radius $\Delta$, the region in which the model is trusted:
\begin{equation}
    \mathbf{p}^{\textsf{TR}}_k(\Delta) = \operatorname*{arg\,min}_{\lVert \mathbf{p} \rVert \le \Delta}\;
    \tfrac{1}{2} \lVert \mathbf{r}_k + \mathbf{J}_k\mathbf{p} \rVert^2.\label{eq:tr}
\end{equation}
TR and LM produce the same family of steps: each LM step minimises the model among all steps of at most its length. Precisely, $\mathbf{p}^{\textsf{LM}}_k(\lambda)$ solves \cref{eq:tr} with $\Delta = \lVert \mathbf{p}^{\textsf{LM}}_k(\lambda) \rVert$, and $\lambda$ is the Lagrange multiplier of the constraint. Traditionally, these methods judge a step $\mathbf{p}$ from the current iterate $\bm\theta_k$ by the ratio of the realised decrease of the objective to the decrease predicted by the model,
\begin{equation}
    \varrho =
    \frac{\mathcal{L}_k(\bm\theta_k) - \mathcal{L}_k(\bm\theta_k + \mathbf{p})}
         {\tfrac{1}{2}\lVert \mathbf{r}_k \rVert^{2} - \tfrac{1}{2}\lVert \mathbf{r}_k + \mathbf{J}_k\mathbf{p} \rVert^{2}}.\label{eq:ratio}
\end{equation}
A ratio near one indicates that the model is accurate over the step, and a ratio near zero or negative that the step has left the region where the model is a good approximation. Traditional methods enlarge $\Delta$ for the next iteration when $\varrho$ is large and reduce it when $\varrho$ is small. The radius, and implicitly $\lambda$, therefore changes only between iterations, never within one.

\section{DSGNAR}
\label{sec:framework}

DSGNAR~\cite{Webb2026Optimisation} is an optimisation framework for the least-squares problem of \cref{eq:nlls}, built on a doubly sketched Gauss--Newton model. This section restates its key elements, namely a sketched model, a step chosen to meet a target ratio, and a search over the radius $\Delta$ of the step. The improvements of this paper follow in \cref{sec:extending}.

\subsection{The sketched model}
\label{sec:sketch}

For PINNs, both the number of residuals $N$ and the number of parameters $d_{\bm\theta}$ can be large. Forming $\mathbf{J}_k$ then costs $N d_{\bm\theta}$ in memory, and factorising it typically costs $\mathcal{O}(N d_{\bm\theta}^2)$. DSGNAR does not need the exact Jacobian, only a model good enough that the steps it computes, and the decreases it predicts for them, are close to those of the exact model. The better the model, the smaller the $\lambda$ at which they are.

We therefore sketch the model on both sides. A residual sketch $\mathbf{S}_r \in \mathbb{R}^{d_r \times N}$ compresses the rows, and a parameter sketch $\mathbf{S}_p \in \mathbb{R}^{d_{\bm\theta} \times d_p}$ the columns, giving
\begin{equation}
    \tilde{\mathbf{J}}_k = \mathbf{S}_r \mathbf{J}_k \mathbf{S}_p \in \mathbb{R}^{d_r \times d_p},
    \qquad
    \tilde{\mathbf{r}}_k = \mathbf{S}_r \mathbf{r}_k,
    \qquad
    \mathbf{p} = \mathbf{S}_p \mathbf{y}.\label{eq:sketched-model}
\end{equation}
Steps are restricted to the range of $\mathbf{S}_p$, and $\mathbf{y} \in \mathbb{R}^{d_p}$ is the step in sketch coordinates. What follows uses only $\tilde{\mathbf{J}}_k$ and $\tilde{\mathbf{r}}_k$, so it applies equally to the exact Jacobian ($\mathbf{S}_r = \mathbf{I}$, $\mathbf{S}_p = \mathbf{I}$) or another approximation of it, as above. Every subsequent operation acts on a model of size $d_r \times d_p$, with both sizes chosen freely, so the rest of the optimiser can be affordable regardless of the size of the problem.

The residual sketch is applied once, and no quantity is mapped back to $\mathbb{R}^{N}$. It need only be linear, so that $\tilde{\mathbf{J}}_k$ can be accumulated over batches of rows and the full Jacobian is never held in memory. In practice $\mathbf{S}_r$ is, as in our earlier work~\cite{Webb2026Optimisation}, a CountSketch~\cite{Charikar2004FindingStreams}, which adds each row of the residual, with a random sign, into randomly chosen rows of the sketch. Let $n_{\mathrm{h}}$ be the number of rows of the sketch that each residual row is added into; each copy is scaled by $1/\sqrt{n_{\mathrm{h}}}$, so that $\mathbb{E}\lVert \mathbf{S}_r\mathbf{v} \rVert^2 = \lVert \mathbf{v} \rVert^2$ for every $\mathbf{v}$~\cite{Nelson2013OSNAP}. %
We take $n_{\mathrm{h}} = 4$ (\cref{tab:optimiser-defaults}). A row sketch such as CountSketch adds rows from every condition into shared buckets, so a condition with much larger residuals would dominate every bucket to which it contributes. The weights $\bm{w}_k$ of \cref{sec:background} are therefore updated after every step to keep the conditions on a comparable scale (\cref{sec:weights}).

The parameter sketch, by contrast, maps every step back to the parameters, as $\mathbf{p} = \mathbf{S}_p\mathbf{y}$, and it is chosen to approximately preserve lengths. For $\mathbf{S}_p$, we use a padded subsampled randomised cosine transform (SRCT)~\cite{Martinsson2020RandomizedAlgorithms,Ailon2009TheNeighbors}: random signs, a random permutation and an orthonormal discrete cosine transform, restricted and then padded to $d_p$ columns. A fast Fourier transform is fastest when its length is a product of small primes. The transform therefore runs at the smallest length of at least $d_{\bm\theta}$ whose prime factors are at most $7$, with the parameters padded by zeros. For $d_{\bm\theta} = 15{,}066$ this length is $15{,}120 = 2^4 \cdot 3^3 \cdot 5 \cdot 7$, a padding of 0.36\%. %
Our earlier work~\cite{Webb2026Optimisation} describes how to build $\tilde{\mathbf{J}}_k$ quickly and in little memory.

\subsection{The target ratio}
\label{sec:ratio}

The Levenberg--Marquardt step of \cref{sec:lm}, taken on the sketched model, is
\begin{equation*}
    \mathbf{y}_1(\lambda) = \operatorname*{arg\,min}_{\mathbf{y}}\;
    \tfrac{1}{2} \lVert \tilde{\mathbf{r}}_k + \tilde{\mathbf{J}}_k\mathbf{y} \rVert^2 + \tfrac{\lambda}{2} \lVert \mathbf{y} \rVert^2,
    \qquad
    \mathbf{p}_1(\lambda) = \mathbf{S}_p\mathbf{y}_1(\lambda),
\end{equation*}
a one-parameter family of candidate steps controlled by the regularisation $\lambda \geq 0$. These steps depend on the iterate through $\tilde{\mathbf{J}}_k$ and $\tilde{\mathbf{r}}_k$, and we leave the index $k$ off them and off the quantities that follow from them. For any step $\mathbf{y}$, the Gauss--Newton model $\tfrac{1}{2}\lVert \tilde{\mathbf{r}}_k + \tilde{\mathbf{J}}_k\mathbf{y} \rVert^{2}$ predicts the decrease
\begin{equation}
    \operatorname{pred}(\mathbf{y}) = \tfrac{1}{2}\lVert \tilde{\mathbf{r}}_k \rVert^{2} - \tfrac{1}{2}\lVert \tilde{\mathbf{r}}_k + \tilde{\mathbf{J}}_k\mathbf{y} \rVert^{2}
    = -\mathbf{y}^\mathsf{T}\tilde{\mathbf{J}}_k^\mathsf{T}\tilde{\mathbf{r}}_k - \tfrac{1}{2}\lVert \tilde{\mathbf{J}}_k\mathbf{y} \rVert^{2}.\label{eq:pred}
\end{equation}
The step $\mathbf{y}_1(\lambda)$ satisfies $(\tilde{\mathbf{J}}_k^\mathsf{T}\tilde{\mathbf{J}}_k + \lambda\mathbf{I})\mathbf{y}_1 = -\tilde{\mathbf{J}}_k^\mathsf{T}\tilde{\mathbf{r}}_k$, and substituting this into \cref{eq:pred} gives
\begin{equation*}
    \operatorname{pred}(\mathbf{y}_1(\lambda)) = \tfrac{1}{2}\lVert \tilde{\mathbf{J}}_k\mathbf{y}_1(\lambda) \rVert^{2} + \lambda \lVert \mathbf{y}_1(\lambda) \rVert^{2} > 0.
\end{equation*}
By \cref{sec:trust-region}, $\mathbf{y}_1(\lambda)$ minimises the (sketched) model within the trust region of radius $\lVert \mathbf{y}_1(\lambda) \rVert$. DSGNAR takes the step $\mathbf{p}(\lambda) = \mathbf{S}_p\mathbf{y}(\lambda)$. In the original DSGNAR this is the LM step itself, $\mathbf{y}(\lambda) = \mathbf{y}_1(\lambda)$, and \cref{sec:geodesic} adds a correction to it. In both cases we let
\begin{equation}
    \varrho(\mathbf{p}(\lambda)) =
    \frac{\mathcal{L}_k(\bm\theta_k) - \mathcal{L}_k(\bm\theta_k + \mathbf{p}(\lambda))}
         {\operatorname{pred}(\mathbf{y}(\lambda))}\label{eq:rho-lambda}
\end{equation}
be the ratio of \cref{eq:ratio}, of the measured to the predicted decrease. DSGNAR does \textit{not} choose its step to make the objective $\mathcal{L}_k$ small. In the first stage it takes the step at which the ratio equals a small prescribed value $\varrho^\star$, so that the measured decrease is a set fraction of the predicted one,
\begin{equation*}
    \lambda_k \;\text{such that}\; \varrho(\mathbf{p}(\lambda_k)) \approx \varrho^\star,
    \qquad
    \bm\theta_{k+1} = \bm\theta_k + \mathbf{p}(\lambda_k).
\end{equation*}
The target selects $\lambda$ through the length of the step. At a fixed iterate the length $\lVert \mathbf{y}_1(\lambda) \rVert$ decreases monotonically in $\lambda$ (\cref{sec:length}), so each length corresponds to exactly one $\lambda$. A short step, at large $\lambda$, stays where the linearisation of the residual is accurate, and $\varrho$ is close to one. As $\lambda$ decreases the step lengthens, leaves that region, and $\varrho$ typically decreases. A low target is therefore met by a long step and a small $\lambda$: the least regularisation at which the model still realises the fraction $\varrho^\star$ of its prediction. A high target is met by a short step and a large $\lambda$. Small and large are relative to the current iterate, not absolute.

The numerator of $\varrho$ uses the full objective, and its denominator the sketched model. An accepted step therefore \textit{decreases} the true objective, by $\varrho\operatorname{pred}(\mathbf{y}) > 0$, however inaccurate the model or sketch.

DSGNAR runs in two stages. In the first, with a low target, $\lambda_k$ decreases over the iterations~\cite{Webb2026Optimisation}, while the objective decreases by a small fraction of its predicted decrease at each step. Once $\lambda_k$ increases, DSGNAR switches to its second stage, in which a high target gives short steps that each realise most of their predicted decrease, and the objective decreases faster. The first-stage target is now set as in \cref{sec:curvature-target}.

\subsection{The family of steps from one factorisation}
\label{sec:factorisation}

DSGNAR requires the step $\mathbf{y}_1(\lambda)$, its length, and its predicted decrease at multiple values of $\lambda$ per iteration. All three follow from a single thin singular value decomposition of the sketched Jacobian,
\begin{equation*}
    \tilde{\mathbf{J}}_k = \mathbf{U}\bm\Sigma\mathbf{V}^\mathsf{T}
    = \sum_{i=1}^{q} \sigma_i \mathbf{u}_i \mathbf{v}_i^\mathsf{T},
    \qquad \sigma_1 \ge \dots \ge \sigma_q > 0.
\end{equation*}
Here $q$ is the rank of $\tilde{\mathbf{J}}_k$. Writing $c_i = \mathbf{u}_i^\mathsf{T} \tilde{\mathbf{r}}_k$ for the components of the residual along the left singular vectors, the minimiser of the regularised model is
\begin{equation}
    \mathbf{y}_1(\lambda)
    = -\mathbf{V}\bigl(\bm\Sigma^2 + \lambda\mathbf{I}\bigr)^{-1}\bm\Sigma\mathbf{U}^\mathsf{T}\tilde{\mathbf{r}}_k
    = -\sum_{i=1}^{q} \frac{\sigma_i c_i}{\sigma_i^2 + \lambda}\mathbf{v}_i,\label{eq:filter}
\end{equation}
so $\lambda$ acts as a filter on each singular direction: components with $\sigma_i^2 \gg \lambda$ take the full Gauss--Newton step, and those with $\sigma_i^2 \ll \lambda$ are suppressed. The predicted decrease and the step length are sums over the same coefficients,
\begin{equation*}
    \operatorname{pred}(\mathbf{y}_1(\lambda))
    = \frac{1}{2}\sum_{i=1}^{q} c_i^2
      \frac{\sigma_i^2\left(\sigma_i^2 + 2\lambda\right)}{\left(\sigma_i^2 + \lambda\right)^2},
    \qquad
    \lVert \mathbf{y}_1(\lambda) \rVert^2
    = \sum_{i=1}^{q} \frac{\sigma_i^2 c_i^2}{\left(\sigma_i^2 + \lambda\right)^2}.
\end{equation*}
Measuring the actual decrease of $\mathbf{p}(\lambda)$ costs just one evaluation of the residuals, at $\bm\theta_k + \mathbf{p}(\lambda)$.

Besides giving the whole family of steps at once, a singular value decomposition is the numerically safest way to compute the steps, and we have found this safety necessary for accurate solutions. The truncated factorisation of \cref{sec:truncated} keeps it, since it also computes its steps through a singular value decomposition, of a much smaller matrix, with accuracy checks in place.

\subsection{Searching over the radius}
\label{sec:length}
Over a run, $\lambda$ typically spans twenty to thirty orders of magnitude and can change quickly from one iteration to the next, whereas the radius of an acceptable step stays within a few orders of magnitude for most of training, helped by the choice of network (\ref{app:networks}). The step search of \cref{sec:search} therefore chooses its trial steps by their radius $\Delta$ rather than by $\lambda$, and recovers for each radius the $\lambda$ whose step has that length: the root $\lambda(\Delta)$ of
\begin{equation*}
    \lVert \mathbf{y}_1(\lambda) \rVert = \Delta.
\end{equation*}
The length $\lVert \mathbf{y}_1(\lambda) \rVert$ decreases monotonically in $\lambda$, so the root is unique for $0 < \Delta < \lVert \mathbf{y}_1(0) \rVert$. It is found by Newton's method on the secular equation $1/\lVert \mathbf{y}_1(\lambda) \rVert = 1/\Delta$~\cite{More1978Levenberg,More1983Computing}, whose left-hand side is nearly linear in $\lambda$, so the method converges in a few iterations. Each trial step and its predicted decrease then follow from the single factorisation, and only its measured ratio $\varrho(\mathbf{p}(\lambda(\Delta)))$ needs a further evaluation of the residual.

\subsection{Finding the target step}
\label{sec:search}

At each iteration $k$, we seek a radius $\Delta$ whose measured ratio meets the target $\varrho^\star$,
\begin{equation*}
\varrho(\mathbf{p}(\lambda(\Delta))) \approx \varrho^\star.
\end{equation*}
Although the measurements can be made in parallel, each measured ratio costs one residual evaluation, so the search is designed to locate the crossing with few of them.

The search is centred on a radius $\bar\Delta_k$ that is carried from one iteration to the next, starting from $\bar\Delta_0$ (\cref{tab:optimiser-defaults}). When iteration $k$ accepts a step, $\bar\Delta_{k+1}$ is the radius $\Delta$ from which that step was formed; when it accepts none, the centre is decreased (\cref{sec:telescoping}). Around $\bar\Delta_k$, DSGNAR places trial radii $\Delta^{(1)} < \Delta^{(2)} < \dots$ on a geometric grid and measures the ratio $\varrho^{(j)} = \varrho(\mathbf{p}(\lambda^{(j)}))$ of each, where $\lambda^{(j)} = \lambda(\Delta^{(j)})$. Measured ratios need not be monotone in $\Delta$, so they are clipped to $[-1, 1]$ and then made non-increasing by a running minimum from the shortest step,
\begin{equation*}
    \hat\varrho^{(j)} = \min_{i \le j} \varrho^{(i)}.
\end{equation*}
In the original DSGNAR, the values $\hat\varrho^{(j)}$ are interpolated against $\log \Delta$ by a monotone cubic (PCHIP)~\cite{Fritsch1980Monotone} over all the trial radii, and $\Delta_\times$ is where the interpolant crosses $\varrho^\star$. Because $\hat\varrho$ is non-increasing, so is the interpolant, and it crosses $\varrho^\star$ at most once. The step $\mathbf{p}(\lambda(\Delta_\times))$ is then measured, and it is accepted if its ratio is positive.
A crossing exists only when the trial steps bracket the target, with one ratio above $\varrho^\star$ and one below. Otherwise there is nothing to interpolate, and a step is chosen among the trial steps (\cref{sec:telescoping}).

\section{An updated DSGNAR}
\label{sec:extending}

\subsection{Step corrections}
\label{sec:geodesic}

The family of steps $\mathbf{p}(\lambda)$ of DSGNAR can include modified steps, as long as it remains indexed by $\lambda$. We use this to correct each step for the curvature of the residual, which the Gauss--Newton model neglects, following geodesic acceleration~\cite{transtrum2011geodesic}. Expanding the residual along the Levenberg--Marquardt step $\mathbf{p}_1$ of \cref{sec:ratio} gives
\begin{equation*}
\mathbf{r}(\bm\theta_k + \mathbf{p}_1) = \mathbf{r}_k + \mathbf{J}_k\mathbf{p}_1 + \tfrac{1}{2}\mathbf{a} + \mathcal{O}\bigl(\lVert \mathbf{p}_1 \rVert^{3}\bigr), \qquad \mathbf{a} = \frac{\mathrm{d}^2}{\mathrm{d}\xi^2}\,\mathbf{r}(\bm\theta_k + \xi\mathbf{p}_1)\Big|_{\xi=0},
\end{equation*}
where $\mathbf{a}$ is the second directional derivative of the residual along the step. The Gauss--Newton model keeps only $\mathbf{r}_k + \mathbf{J}_k\mathbf{p}_1$, so it misses the term $\tfrac{1}{2}\mathbf{a}$, which grows with the square of the step length. Cancelling this term brings the residual after a step closer to the model's prediction for the LM step.

We therefore add a correction $\tfrac{1}{2}\mathbf{p}_2$ to the step, chosen to cancel this term. To first order, the correction changes the residual by $\tfrac{1}{2}\mathbf{J}_k\mathbf{p}_2$, so
\begin{equation*}
\mathbf{r}(\bm\theta_k + \mathbf{p}_1 + \tfrac{1}{2}\mathbf{p}_2) = \mathbf{r}_k + \mathbf{J}_k\mathbf{p}_1 + \tfrac{1}{2}\bigl(\mathbf{a} + \mathbf{J}_k\mathbf{p}_2\bigr) + \mathcal{O}\bigl(\lVert \mathbf{p}_1 \rVert^{3}\bigr).
\end{equation*}
The curvature term vanishes when
\begin{equation}
\mathbf{J}_k\mathbf{p}_2 = -\mathbf{a},\label{eq:correction-condition}
\end{equation}
and the residual after the corrected step then equals the model's prediction for the LM step, $\mathbf{r}_k + \mathbf{J}_k\mathbf{p}_1$, up to terms of third order.

\Cref{eq:correction-condition} is a linear system for $\mathbf{p}_2$ with the same matrix as the Gauss--Newton system $\mathbf{J}_k\mathbf{p}_1 = -\mathbf{r}_k$. We sketch it in the same way as \cref{eq:sketched-model}: substituting $\mathbf{p}_2 = \mathbf{S}_p\mathbf{y}_2$ and applying $\mathbf{S}_r$ to both sides gives
\begin{equation*}
\tilde{\mathbf{J}}_k\mathbf{y}_2 = -\tilde{\mathbf{a}}, \qquad \tilde{\mathbf{a}} = \mathbf{S}_r\mathbf{a},
\end{equation*}
which differs from the sketched system $\tilde{\mathbf{J}}_k\mathbf{y}_1 = -\tilde{\mathbf{r}}_k$ only in its right-hand side. This system similarly requires regularisation, and we choose the same $\lambda$ as $\mathbf{y}_1$,
\begin{equation*}
\mathbf{y}_2(\lambda) = \operatorname*{arg\,min}_{\mathbf{y}}\;
\tfrac{1}{2} \lVert \tilde{\mathbf{a}} + \tilde{\mathbf{J}}_k\mathbf{y} \rVert^2 + \tfrac{\lambda}{2} \lVert \mathbf{y} \rVert^2,
\qquad
\mathbf{p}_2(\lambda) = \mathbf{S}_p\mathbf{y}_2(\lambda).
\end{equation*}
In the factorised form of \cref{sec:factorisation}, both steps are the same filter applied to different vectors,
\begin{equation*}
\mathbf{y}_1 = -\mathbf{V}\bigl(\bm\Sigma^2 + \lambda\mathbf{I}\bigr)^{-1}\bm\Sigma\mathbf{U}^\mathsf{T}\tilde{\mathbf{r}}_k, \qquad \mathbf{y}_2 = -\mathbf{V}\bigl(\bm\Sigma^2 + \lambda\mathbf{I}\bigr)^{-1}\bm\Sigma\mathbf{U}^\mathsf{T}\tilde{\mathbf{a}},
\end{equation*}
so the correction needs no further factorisation. Directions with $\sigma_i^2 \ll \lambda$ are suppressed in the correction as in the LM step, and the curvature is cancelled only along the directions that the LM step resolves. The step that DSGNAR now takes is the corrected step,
\begin{equation*}
\mathbf{y}(\lambda) = \mathbf{y}_1(\lambda) + \tfrac{1}{2}s\mathbf{y}_2(\lambda), \qquad \mathbf{p}(\lambda) = \mathbf{p}_1(\lambda) + \tfrac{1}{2}s\mathbf{p}_2(\lambda),
\end{equation*}
where the scale $s \in [0, 1]$ is set by the safeguards at the end of this subsection, and $s = 1$ applies the full correction.

\textbf{\textit{Approximating the residual curvature.}} Each trial step $\mathbf{p}_1(\lambda)$ has its own curvature $\mathbf{a}(\lambda) \in \mathbb{R}^{N}$, and a central difference for each would cost two residual evaluations per trial step. We instead compute $\mathbf{a}$ once per iteration, along a reference step $\mathbf{p}_{\mathrm{ref}} = \mathbf{p}_1(\lambda(\bar\Delta_k))$, the LM step at the radius $\bar\Delta_k$ on which the search is centred (\cref{sec:search}),
\begin{equation*}
\mathbf{a}_{\mathrm{ref}} \approx \frac{\mathbf{r}(\bm\theta_k + h\mathbf{p}_{\mathrm{ref}}) + \mathbf{r}(\bm\theta_k - h\mathbf{p}_{\mathrm{ref}}) - 2\mathbf{r}_k}{h^{2}},
\end{equation*}
with the displacement $h$ a fraction of the step (\cref{tab:optimiser-defaults}). The residuals are evaluated with the same residual sketch, which gives $\tilde{\mathbf{a}}_{\mathrm{ref}} = \mathbf{S}_r\mathbf{a}_{\mathrm{ref}}$ directly. The curvature vector scales with the square of the step length, so rescaling gives every trial step an estimate,
\begin{equation*}
\tilde{\mathbf{a}}(\lambda) \approx \bigl(\lVert \mathbf{p}_1(\lambda) \rVert / \lVert \mathbf{p}_{\mathrm{ref}} \rVert\bigr)^{2}\tilde{\mathbf{a}}_{\mathrm{ref}},
\end{equation*}
which is exact for steps parallel to $\mathbf{p}_{\mathrm{ref}}$. The correction therefore costs two residual evaluations per iteration, shared by all trial steps, and reuses the existing factorisation.

\textbf{\textit{The prediction of the correct step.}} The ratio $\varrho(\mathbf{p}(\lambda))$ of \cref{eq:rho-lambda} keeps its form, with the unchanged \cref{eq:pred} as its denominator, evaluated at the corrected step $\mathbf{y}(\lambda)$. Since $\mathbf{y}_1$ solves $(\tilde{\mathbf{J}}_k^\mathsf{T}\tilde{\mathbf{J}}_k + \lambda\mathbf{I})\mathbf{y}_1 = -\tilde{\mathbf{J}}_k^\mathsf{T}\tilde{\mathbf{r}}_k$, this splits into the predicted decrease of the LM step and terms in the scale $s$,
\begin{equation}
\operatorname{pred}(\mathbf{y}_1 + \tfrac{1}{2}s\mathbf{y}_2) = \operatorname{pred}(\mathbf{y}_1) + \tfrac{1}{2}s\lambda\mathbf{y}_1^\mathsf{T}\mathbf{y}_2 - \tfrac{1}{8}s^{2}\lVert \tilde{\mathbf{J}}_k\mathbf{y}_2 \rVert^{2}.\label{eq:pred-corrected}
\end{equation}
The right-hand side is a quadratic in $s$ whose coefficients are sums over the singular components already computed. The predicted decrease is therefore available for every $s$ at no further cost, which the second safeguard requires.

\textbf{\textit{Safeguards.}} Two safeguards limit the correction. The scale $s$ is the largest value in $[0, 1]$ for which (i) the correction stays bounded relative to the step, $s\lVert \mathbf{y}_2 \rVert \le \tfrac{1}{2}\gamma\lVert \mathbf{y}_1 \rVert$~\cite{Transtrum2012Improvements}, and (ii) the prediction stays near that of the LM step, $\operatorname{pred}(\mathbf{y}_1 + \tfrac{1}{2}s\mathbf{y}_2) \ge (1 - \kappa)\operatorname{pred}(\mathbf{y}_1)$.

The second safeguard is needed because the correction can lower the predicted decrease in \cref{eq:pred-corrected} to zero and even make it negative. This may result in acceptance of steps (with positive ratios $\varrho$) that nonetheless increase the objective. To prevent such situations, we ensure that the prediction of a corrected step is at least the fraction $1 - \kappa$ of that of the LM step. 

The radius $\Delta$ of a trial step remains that of its LM step (\cref{sec:length}): each correction is applied after $\lambda^{(j)}$ is found, and then $\varrho^{(j)}$ is measured on the corrected and safeguarded step. The limits $\Delta_{\min}$ and $\Delta_{\max}$ of the search therefore bound only $\lVert \mathbf{y}_1 \rVert$, and the correction can make the step taken longer or shorter than they allow.
By the first safeguard, $\lVert \tfrac{1}{2}s\mathbf{y}_2 \rVert \le \tfrac{1}{4}\gamma\lVert \mathbf{y}_1(\lambda) \rVert$, so
\begin{equation*}
    \bigl(1 - \tfrac{1}{4}\gamma\bigr)\lVert \mathbf{y}_1(\lambda) \rVert \le \lVert \mathbf{y}(\lambda) \rVert \le \bigl(1 + \tfrac{1}{4}\gamma\bigr)\lVert \mathbf{y}_1(\lambda) \rVert.
\end{equation*}
The root $\lambda(\Delta)$ exists for $\Delta < \lVert \mathbf{y}_1(0) \rVert$ and gives $\lVert \mathbf{y}_1(\lambda) \rVert = \Delta$. For larger $\Delta$ there is no root, so $\lambda$ is held at its smallest allowed value $(\varepsilon\sigma_{\max})^2$, with $\varepsilon$ the unit roundoff, and $\lVert \mathbf{y}_1(\lambda) \rVert < \Delta$. In either case $\lVert \mathbf{y}_1(\lambda) \rVert \le \Delta \le \Delta_{\max}$, so with the default $\gamma = 4$ a step is at most twice the length of its LM step and never longer than $2\Delta_{\max}$. The lower bound is then zero, and the second safeguard gives a positive lower bound on $\lVert \mathbf{y}(\lambda) \rVert$. By \cref{eq:pred} and the Cauchy--Schwarz inequality, $\operatorname{pred}(\mathbf{y}) \le -\mathbf{y}^\mathsf{T}\tilde{\mathbf{J}}_k^\mathsf{T}\tilde{\mathbf{r}}_k \le \lVert \mathbf{y} \rVert \lVert \tilde{\mathbf{J}}_k^\mathsf{T}\tilde{\mathbf{r}}_k \rVert$ for any step $\mathbf{y}$. Provided $\tilde{\mathbf{J}}_k^\mathsf{T}\tilde{\mathbf{r}}_k \ne \mathbf{0}$, so that 
$\operatorname{pred}(\mathbf{y}_1(\lambda)) > 0$, and since we choose $\kappa < 1$,
the second safeguard then gives
\begin{equation*}
    \lVert \mathbf{y}(\lambda) \rVert \ge \frac{(1 - \kappa)\operatorname{pred}(\mathbf{y}_1(\lambda))}{\lVert \tilde{\mathbf{J}}_k^\mathsf{T}\tilde{\mathbf{r}}_k \rVert} > 0.
\end{equation*}
With a truncated factorisation (\cref{sec:truncated}), every step lies in the span of $\mathbf{V}_q$, and since $\tilde{\mathbf{J}}_k\mathbf{V}_q = \mathbf{U}_{q+b}\mathbf{B}_q$, the predicted decrease computed from the factorisation is exactly that of \cref{eq:pred}, and the bound holds unchanged. For $\mathbf{y}$ in this span, $-\mathbf{y}^\mathsf{T}\tilde{\mathbf{J}}_k^\mathsf{T}\tilde{\mathbf{r}}_k \le \lVert \mathbf{y} \rVert \lVert \mathbf{V}_q^\mathsf{T}\tilde{\mathbf{J}}_k^\mathsf{T}\tilde{\mathbf{r}}_k \rVert \le \lVert \mathbf{y} \rVert \lVert \tilde{\mathbf{J}}_k^\mathsf{T}\tilde{\mathbf{r}}_k \rVert$, so the projected gradient in the denominator gives a larger lower bound.

\subsection{Setting the target from the curvature}
\label{sec:curvature-target}

The first-stage target $\varrho^\star$ is the fraction of its predicted decrease that each step must realise, and a lower target gives a longer step. No single target suits every problem, and the choice matters most where the residual is strongly curved along the step, even after the correction of \cref{sec:geodesic}. The length at which $\varrho$ reaches zero, where the step stops decreasing the objective, depends on the objective alone. At shorter lengths, however, the measured decrease is divided by a Gauss--Newton prediction that neglects the curvature, so the length at which $\varrho$ meets a given target depends on how strongly the residual is curved.

We therefore set the target from the curvature of the residual along the step. The step correction of \cref{sec:geodesic} measures it at no extra cost, through the ratio
\begin{equation*}
    \chi = \lVert \tfrac{1}{2}\mathbf{y}_2 \rVert / \lVert \mathbf{y}_1 \rVert
\end{equation*}
of the correction to the LM step, for the step taken at each iteration and before the safeguards scale $\mathbf{y}_2$.
The correction removes only the part of $\tfrac{1}{2}\mathbf{a}$ that the regularised model can reach, estimated along one reference direction. The rest of the curvature, and every term beyond second order, appears only in the measured decrease, and a high $\chi$ suggests that these remaining terms are large at the current step length.

A low $\chi$ indicates that the residual is close to linear along the step, so the model predicts the decrease well over long steps and a low target can be used. For a high $\chi$ we use a higher target, which keeps the step short enough for the measured decrease to stay close to the predicted one. We set the target as a power law in the curvature, a straight line in logarithmic coordinates, fixed by two anchor points $(\chi_a, \varrho_a) = (\tfrac{1}{2}, 0.05)$ and $(\chi_b, \varrho_b) = (1, 0.15)$:
\begin{equation*}
    \varrho^\star = \varrho_b \left( \frac{\bar\chi}{\chi_b} \right)^{\nu},
    \qquad
    \nu = \frac{\log(\varrho_b / \varrho_a)}{\log(\chi_b / \chi_a)} = \log_2 3,
    \qquad \text{so} \quad
    \varrho^\star = 0.15 \bar\chi^{\log_2 3},
\end{equation*}
clamped to $[0.02, 0.3]$, where $\bar\chi$ is the median of $\chi$ over the last ten iterations. The first iteration, which has no measurement yet, uses $\varrho^\star = 0.1$. The rule applies in the first stage only, and the second stage keeps its fixed target.

\subsection{Balancing the conditions}
\label{sec:weights}

The conditions in a PINN problem, as defined in \cref{eq:variation_objective}, can differ by orders of magnitude in the size of their residuals and Jacobians. A condition whose residuals are much larger than the rest then dominates the objective and its gradient, and the other conditions contribute comparatively little to either. The weights are therefore updated to balance a chosen quantity across the conditions, as in other adaptive weighting schemes for PINNs~\cite{Wang2021Gradient,Wang2022NTK}. Let $w^{(m)}$ be the weight of condition $m$ and $\eta^{(m)}$ the quantity we want to balance. As proposed in the original DSGNAR, the update moves every $w^{(m)} \eta^{(m)}$ towards their mean,
\begin{equation*}
    \hat w^{(m)} = w^{(m)} \left( \frac{\operatorname{mean}_j w^{(j)} \eta^{(j)}}{w^{(m)} \eta^{(m)}} \right)^{\alpha},
    \qquad
    w^{(m)} \leftarrow \frac{\hat w^{(m)}}{\operatorname{mean}_j \hat w^{(j)}},
\end{equation*}
with rate $\alpha$. For fixed $\eta^{(m)}$, the fixed point of this update makes every $w^{(m)}\eta^{(m)}$ equal, so that $w^{(m)} \propto 1/\eta^{(m)}$; we call these the balanced weights. The normalisation keeps the mean weight at one.

Condition $m$ enters the objective of \cref{eq:variation_objective} as $\tfrac{1}{2} w^{(m)} \mathcal{L}^{(m)}$, where $\mathcal{L}^{(m)}$ is its mean squared residual over $\mathcal{X}^{(m)}$, and it influences the step through the gradient of this term,
\begin{equation*}
    \nabla_{\bm\theta} \bigl( \tfrac{1}{2} w^{(m)} \mathcal{L}^{(m)} \bigr) = \frac{w^{(m)}}{|\mathcal{X}^{(m)}|} \sum_{(\bm{x}, t) \in \mathcal{X}^{(m)}} \mathcal{F}^{(m)}\bm{u}_{\bm\theta}(\bm{x}, t) \nabla_{\bm\theta}\mathcal{F}^{(m)}\bm{u}_{\bm\theta}(\bm{x}, t).
\end{equation*}
The Cauchy--Schwarz inequality provides the bound
\begin{equation}
    \bigl\lVert \nabla_{\bm\theta} \bigl( \tfrac{1}{2} w^{(m)} \mathcal{L}^{(m)} \bigr) \bigr\rVert \le w^{(m)} \sqrt{\mathcal{L}^{(m)}} \sqrt{\mathcal{E}^{(m)}},\label{eq:influence}
\end{equation}
where $\mathcal{E}^{(m)}$ is the mean squared norm of $\nabla_{\bm\theta}\mathcal{F}^{(m)}\bm{u}_{\bm\theta}$ over $\mathcal{X}^{(m)}$, that is, of the unweighted Jacobian rows of the condition. The right-hand side is an upper bound on the norm of the gradient that condition $m$ contributes to the objective, and we call it the gradient bound of the condition. It has three factors: the weight, the size of the residuals, and the sensitivity of the residuals to the parameters. Substituting the balanced weight $w^{(m)} \propto 1/\eta^{(m)}$ shows which of these factors each choice of $\eta^{(m)}$ leaves (\cref{tab:balance}).

Balancing the losses, $\eta^{(m)} = \mathcal{L}^{(m)}$ as in the original DSGNAR, leaves $\sqrt{\mathcal{E}^{(m)} / \mathcal{L}^{(m)}}$. This bound tends to infinity as $\mathcal{L}^{(m)} \to 0$ with $\mathcal{E}^{(m)}$ fixed, so nearly satisfied conditions \textit{can} contribute the largest gradients. Balancing the Jacobian rows, $\eta^{(m)} = \mathcal{E}^{(m)}$, leaves $\sqrt{\mathcal{L}^{(m)} / \mathcal{E}^{(m)}}$, which still grows with the residuals, the very imbalance the weights are meant to remove. Balancing the root-mean-square residuals, $\eta^{(m)} = \sqrt{\mathcal{L}^{(m)}}$, leaves $\sqrt{\mathcal{E}^{(m)}}$, which depends on the sensitivity of the residuals and not on how well the condition is satisfied. Balancing the gradient bounds, $\eta^{(m)} = \sqrt{\mathcal{L}^{(m)} \mathcal{E}^{(m)}}$, gives every condition the same bound. Of the choices $\eta^{(m)} = (\mathcal{L}^{(m)})^{a} (\mathcal{E}^{(m)})^{b}$, it is the only one that leaves no factor of the condition in its bound. It is our default, although the other choices also work well and sometimes suit a particular problem better.

\begin{table}[ht]
\centering
\caption{Choices of the balanced quantity $\eta^{(m)}$, and the gradient bound of \cref{eq:influence} that each leaves with balanced weights.}
\label{tab:balance}
\begin{tabular}{lll}
\toprule
$\eta^{(m)}$ & Equalised across conditions & Gradient bound \\
\midrule
$\mathcal{L}^{(m)}$ & weighted losses, $w^{(m)} \mathcal{L}^{(m)}$ & $\sqrt{\mathcal{E}^{(m)} / \mathcal{L}^{(m)}}$ \\
$\sqrt{\mathcal{L}^{(m)}}$ & weighted root-mean-square residuals, $w^{(m)} \sqrt{\mathcal{L}^{(m)}}$ & $\sqrt{\mathcal{E}^{(m)}}$ \\
$\mathcal{E}^{(m)}$ & weighted Jacobian rows, $w^{(m)} \mathcal{E}^{(m)}$ & $\sqrt{\mathcal{L}^{(m)} / \mathcal{E}^{(m)}}$ \\
$\sqrt{\mathcal{L}^{(m)} \mathcal{E}^{(m)}}$ & weighted gradient bounds, $w^{(m)} \sqrt{\mathcal{L}^{(m)} \mathcal{E}^{(m)}}$ & $1$ \\
\bottomrule
\end{tabular}
\end{table}

A condition can carry one weight for each group of its collocation points where its scales are expected to vary, for example over intervals of time, and the update treats each group as a condition of its own.

The weights enter the residuals, so they are held fixed within an iteration. The ratio $\varrho$ uses $\bm{w}_k$, and $\bm{w}_{k+1}$ is computed at the end of iteration $k$. The weights can be set to their balanced values at initialisation, which removes the need to choose initial weights. In our experiments the weights continue to fluctuate while the regularisation decreases, and settle almost exactly at their balanced values during the second stage.

\begin{figure}[t]
    \centering
    \includegraphics[width=\textwidth]{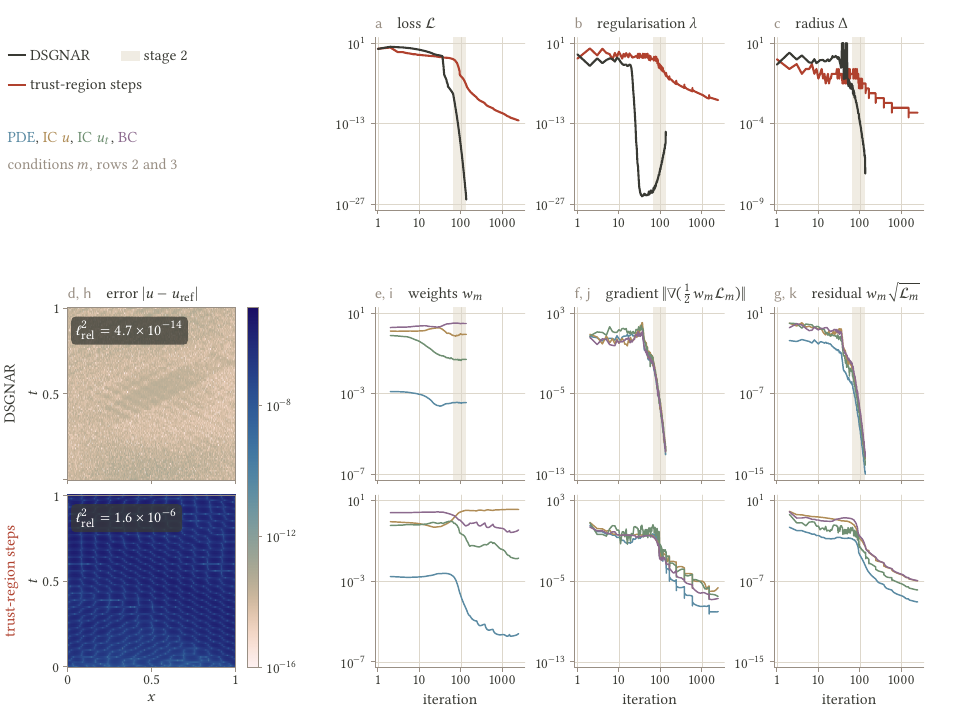}
    \caption{The wave equation $u_{tt} = 4 u_{xx}$ on $[0, 1]^2$ with DSGNAR and with classical trust-region step selection -- the trust-region run solves its subproblem exactly on the full Jacobian -- everything else the same. (a--c) loss, regularisation and radius; (d, h) the error of the final solution; (e--g) DSGNAR and (i--k) trust-region steps, per condition, the weight, the weighted gradient and the residual factor $w^{(m)} \sqrt{\mathcal{L}^{(m)}}$ of the bound in \cref{eq:influence}. Stage 2 of DSGNAR is shaded.}
    \label{fig:tr-comparison}
\end{figure}

\Cref{fig:tr-comparison} compares DSGNAR on the wave equation with a classical trust region whose radius is enlarged or reduced according to the ratio~\cite{Nocedal2006NumericalOptimization}, with the same network, points, initial parameters and balancing. In both runs the balance keeps the weighted gradients of the four conditions close together. Under DSGNAR they decrease together, from about $10$ to below $10^{-10}$ in 135 iterations. Under the trust region they decrease more slowly and spread apart, to between $10^{-8}$ and $2 \times 10^{-6}$ after 2{,}466 iterations. The final errors are $4.7 \times 10^{-14}$ and $1.6 \times 10^{-6}$.

\subsection{A telescoping search}
\label{sec:telescoping}

A single grid of trial radii must trade the width of its window against the spacing of its trial radii. DSGNAR now searches in levels. The first level covers a wide window, and each later level either refines the interval in which the target is crossed or, if there is none, moves the window.

\begin{figure}
    \centering
    \includegraphics[scale=0.8]{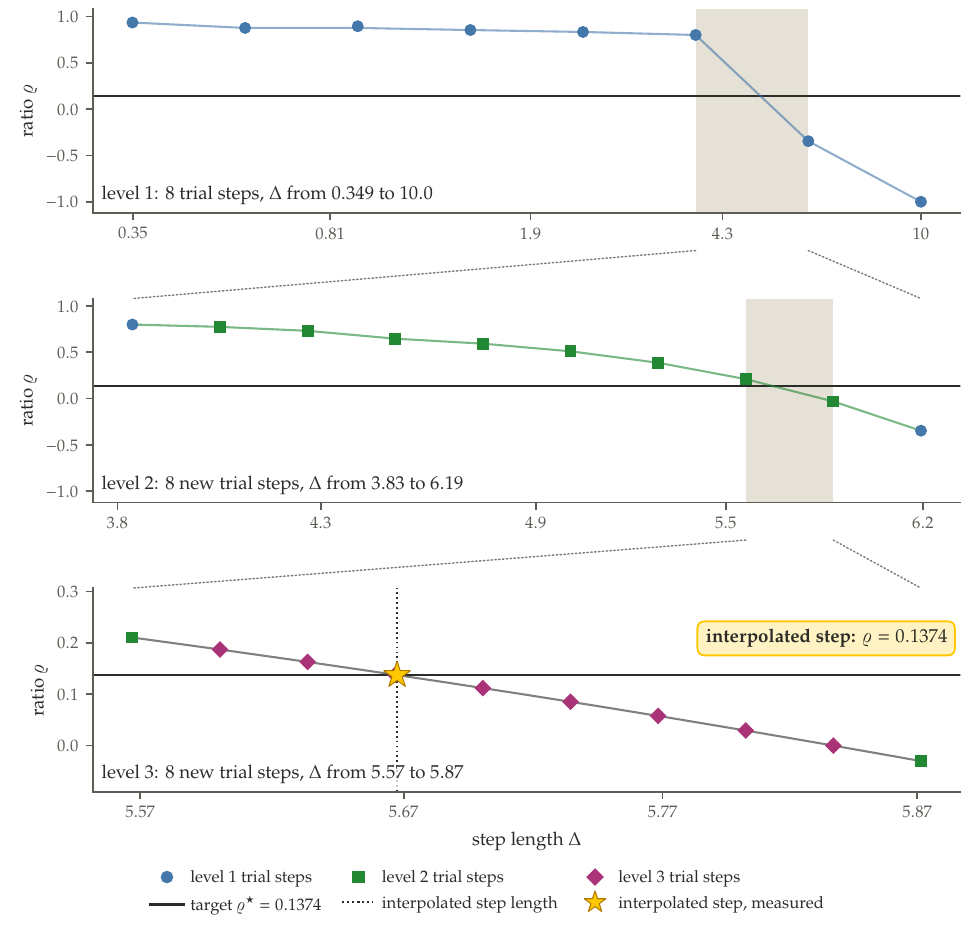}
    \caption{An example of DSGNAR's telescoping search for the target step.}
    \label{fig:search}
\end{figure}

The first level places $m_{\mathrm{t}}$ trial radii on a geometric grid over $[\bar\Delta_k/\tau, \bar\Delta_k \tau]$, cut to $[\Delta_{\min}, \Delta_{\max}]$, and finds the bracket of \cref{sec:search}: two neighbouring trial radii $\Delta^{(a)} < \Delta^{(b)}$ with $\hat\varrho^{(a)} \ge \varrho^\star > \hat\varrho^{(b)}$. The ratios at both ends of a bracket are already measured. Each later level therefore places its $m_{\mathrm{t}}$ trial radii strictly inside the bracket of the level before,
\begin{equation*}
    \Delta^{(j)} = \Delta^{(a)} \left( \frac{\Delta^{(b)}}{\Delta^{(a)}} \right)^{j/(m_{\mathrm{t}}+1)}, \qquad j = 1, \dots, m_{\mathrm{t}},
\end{equation*}
and finds the next bracket among these and the two ends. A level thus divides its bracket into $m_{\mathrm{t}}+1$ intervals, and no ratio is measured twice. If every level brackets the target, after $n_{\mathrm{L}}$ levels the bracket is shorter than the first window by a factor $(m_{\mathrm{t}}-1)(m_{\mathrm{t}}+1)^{n_{\mathrm{L}}-1}$ in $\log\Delta$.

If no pair brackets the target, the next level translates the search, moving to larger radii if all trial steps have a ratio greater than $\varrho^\star$, and to smaller radii if none does. Let $\Delta_{\mathrm{s}}$ and $\Delta_{\mathrm{l}}$ be the smallest and the largest trial radius of the level. The next level places
\begin{equation*}
    \Delta^{(j)} = \Delta_{\mathrm{l}} \left( \frac{\Delta_{\mathrm{l}}}{\Delta_{\mathrm{s}}} \right)^{j/m_{\mathrm{t}}}
    \quad \text{upwards, or} \quad
    \Delta^{(j)} = \Delta_{\mathrm{s}} \left( \frac{\Delta_{\mathrm{s}}}{\Delta_{\mathrm{l}}} \right)^{j/m_{\mathrm{t}}}
    \quad \text{downwards,} \qquad j = 1, \dots, m_{\mathrm{t}}.
\end{equation*}
The end that the two spans share is already measured, so these trial radii are new as well. A span that would pass the largest or the smallest allowed radius, $\Delta_{\max}$ or $\Delta_{\min}$ (\cref{tab:optimiser-defaults}), ends there, and a level that already reaches the limit it would move towards ends the search.

After at most $n_{\mathrm{L}}$ levels (\cref{fig:search}), the trial radii of the final level are interpolated as in \cref{sec:search}, together with the two measured points that complete its grid, with ratios clipped to $[-1, 1]$. Practically, the interpolated step is accepted and accurate in almost every iteration, as inside the final bracket, $\varrho$ is close to linear in $\log\Delta$.

If the last level does not bracket the target, or the step at the crossing does not have a positive ratio, we choose among the trial steps of every level. Their ratios are made non-increasing in $\Delta$ as in \cref{sec:search}, and the step whose ratio $\hat\varrho$ is positive and closest to $\varrho^\star$ is chosen.

Near convergence the ratio of short steps can be nearly constant in $\Delta$, at a value just below $\varrho^\star$, so no trial step reaches the target, and the ratios of steps whose lengths differ by orders of magnitude can be almost equal. As the ratio does not increase with length, the shortest step would then be chosen, although much longer steps realise almost as large a fraction of their predicted decrease. Trial steps whose distance from $\varrho^\star$ is within $0.1\varrho^\star$ of the smallest are therefore treated as equally good, and the longest of them is taken. For example, if the ratio of short steps is about $0.80$ with a target of $0.90$, then every trial step with a ratio of at least $0.71$ qualifies.

Whichever step is taken, the next search is centred on its radius. If no trial step has a positive ratio, the iteration is rejected: the parameters are left unchanged, and the next search is centred a factor $\tau$ below the smallest trial radius measured, but not below $\Delta_{\min}$.

\subsection{Truncated factorisations}
\label{sec:truncated}

A dense singular value decomposition of $\tilde{\mathbf{J}}_k$ costs $\mathcal{O}(d_r d_p^2)$, which dominates the cost of an iteration even after sketching. At large $\lambda$, the filter of \cref{eq:filter} suppresses many singular directions, so the factorisation need only resolve those with $\sigma_i^2$ not much smaller than $\lambda$ at the values of $\lambda$ the search will use. Golub--Kahan bidiagonalisation~\cite{Golub1965Calculating} finds these directly, and we use its block form~\cite{Golub1981Block} with block size $b$. The first block $\mathbf{U}_1$ is an orthonormal basis of $\tilde{\mathbf{r}}_k$ and $b-1$ random vectors, with first column $\tilde{\mathbf{r}}_k / \beta$ and $\beta = \lVert \tilde{\mathbf{r}}_k \rVert$. After $n$ blocks, with $q = nb$ columns in total, this gives orthonormal bases $\mathbf{U}_{q+b}$ and $\mathbf{V}_q$, and a block lower bidiagonal $\mathbf{B}_q \in \mathbb{R}^{(q+b) \times q}$, with
\begin{equation*}
    \tilde{\mathbf{J}}_k \mathbf{V}_q = \mathbf{U}_{q+b} \mathbf{B}_q.
\end{equation*}
Each block costs $b$ products with $\tilde{\mathbf{J}}_k$ and $\tilde{\mathbf{J}}_k^\mathsf{T}$. The columns of $\mathbf{V}_q$ span the block Krylov subspace generated by $\tilde{\mathbf{J}}_k^\mathsf{T}\tilde{\mathbf{J}}_k$ from $\tilde{\mathbf{J}}_k^\mathsf{T}\mathbf{U}_1$.
This subspace does not depend on $\lambda$, so one bidiagonalisation per iteration gives the step $\mathbf{y}_1(\lambda)$ for every $\lambda$ the search tries, as in LSQR~\cite{Paige1982LSQR}. Steps are restricted to this subspace, $\mathbf{y} = \mathbf{V}_q \mathbf{z}$ with $\mathbf{z} \in \mathbb{R}^q$. Since $\tilde{\mathbf{r}}_k = \beta\mathbf{U}_{q+b}\mathbf{e}_1$,
\begin{equation*}
    \tilde{\mathbf{r}}_k + \tilde{\mathbf{J}}_k\mathbf{y} = \mathbf{U}_{q+b}\bigl(\beta\mathbf{e}_1 + \mathbf{B}_q\mathbf{z}\bigr),
    \qquad
    \lVert \mathbf{y} \rVert = \lVert \mathbf{z} \rVert,
\end{equation*}
so, for steps in the subspace, the model, its predicted decrease and the step length are computed exactly from $\mathbf{z}$, with $\mathbf{B}_q$ in place of $\tilde{\mathbf{J}}_k$ and $\beta\mathbf{e}_1$ in place of $\tilde{\mathbf{r}}_k$. The only approximation is the restriction to the subspace, which the choice of $q$ below controls. A singular value decomposition of $\mathbf{B}_q$ then gives every step of the family through \cref{eq:filter}, lifted back by $\mathbf{y} = \mathbf{V}_q\mathbf{z}$.

The size $q$ is chosen each iteration. It grows one block at a time until the step $\mathbf{y}$ at a reference value $\lambda_{\mathrm{ref}}$ satisfies the backward-error test~\cite{Paige1982LSQR}
\begin{equation}
    \bigl\lVert \tilde{\mathbf{J}}_k^\mathsf{T}(\tilde{\mathbf{r}}_k + \tilde{\mathbf{J}}_k\mathbf{y}) + \lambda_{\mathrm{ref}}\mathbf{y} \bigr\rVert
    \le \delta
    \left\lVert \begin{pmatrix} \mathbf{B}_q \\ \sqrt{\lambda_{\mathrm{ref}}}\mathbf{I} \end{pmatrix} \right\rVert_{\mathrm{F}}
    \left( \lVert \tilde{\mathbf{r}}_k + \tilde{\mathbf{J}}_k\mathbf{y} \rVert^2 + \lambda_{\mathrm{ref}} \lVert \mathbf{y} \rVert^2 \right)^{1/2},\label{eq:backward-error}
\end{equation}
with $\delta = 10^{-17}$ in double precision. As in LSQR~\cite{Paige1982LSQR}, the left-hand side is updated from a QR factorisation of the regularised bidiagonal problem, not computed from $\tilde{\mathbf{J}}_k$. This is far below the usual LSQR values, because a small backward error does not imply an accurate step. Stopping earlier would omit weakly determined directions, and the truncation would act as a regulariser that DSGNAR cannot decrease. We use $\lambda_{\mathrm{ref}} = \lambda_{k-1}/10^4$, which lies below the $\lambda$ of most trial steps of the search. Whenever the search nevertheless measures a step with $\lambda < \lambda_{\mathrm{ref}}$, the truncation is tested again at a tenth of the smallest $\lambda$ measured, and the search is repeated. A lower $\lambda_{\mathrm{ref}}$ makes such repeats rarer but every factorisation larger. The required $q$ increases as $\lambda$ decreases, since a smaller $\lambda$ suppresses fewer singular directions (\cref{eq:filter}).

Rounding errors cause a loss of orthogonality in the bases, and steps at small $\lambda$ amplify its effect. We therefore project and normalise each new block twice~\cite{Parlett1998Symmetric,Giraud2005Loss}, which we found necessary when many singular values of $\tilde{\mathbf{J}}_k$ are below $\varepsilon\sigma_{\max}$. If the backward-error test still fails at the largest allowed $q$ (\cref{tab:optimiser-defaults}), we revert to the dense decomposition. Reaching that limit often suggests the problem needs a larger sketch, and possibly a larger network.

\subsection{Other changes}
\label{sec:other-changes}

Besides the improvements above, we make some smaller changes to the original framework. The two sketches of \cref{sec:sketch} no longer share one size. The rank of $\tilde{\mathbf{J}}_k$ is at most $\min(d_r, d_p)$, so with $d_r < d_p$ the model cannot resolve every direction in the range of $\mathbf{S}_p$. With $d_r = d_p$ the rank can be full, but $\mathbf{S}_r$ then distorts the smallest singular values of $\mathbf{J}_k \mathbf{S}_p$, as a random matrix with as many rows as columns is ill-conditioned. Taking more rows than columns bounds this distortion, and we take $d_r = 2d_p$ by default. The sketched Jacobian is built with each point differentiated on its own, vectorised over the batch, rather than in small groups, which gives the same Jacobian about twice as fast. Training runs entirely in double precision, with no single-precision start.

Every input is scaled to $[-1, 1]$, and time is scaled over each subdomain of a time-dependent problem (\ref{app:networks}). A condition may be given one weight for each of several intervals of time.

The second stage still begins once $\lambda_k$ increases, but only after $\lambda_k$ has decreased by eight orders of magnitude from its maximum, or the loss by five, so that an increase of $\lambda_k$ before then does not start the second stage. A run also ends in the second stage once the loss no longer decreases by a set fraction over a window of iterations. \Cref{tab:optimiser-defaults} lists the settings.
\section{Taro: the package and website}
\label{sec:package}

Alongside this paper we release Taro, which consists of a website, where our results can be examined in full, and a maintained Python package, built on JAX, that trains PINNs with DSGNAR.

\subsection{Website}
\label{sec:website}
The website, \url{https://taro.wephy.com}, serves three purposes. First, it opens our results to scrutiny. DSGNAR trains PINNs to relative errors far below those reported before (\cref{sec:solutions}). The figures of \cref{sec:experiments} summarise the training of a few problems, and for every problem the site gives comprehensive training metrics, detailed solution profiles and a thorough investigation of the errors. Each problem is stated completely and unambiguously, so that its result can be reproduced, and so that the reader can judge what the reported accuracy means physically and numerically. The precise settings of the optimiser and the network of every run are recorded with it.
Second, the website collects a broad set of PINN benchmarks. Much of the literature documents failure modes of PINNs~\cite{Krishnapriyan2021Failure,Wang2021Gradient,Wang2022NTK}, which largely reflect loss landscapes that conventional optimisers fail to navigate accurately. DSGNAR shows that these failures are not inherent to PINNs: with it, PINNs solve a wide range of difficult equations, consistently to high accuracy. Their limited accuracy historically has led some to turn from PINNs to other approaches~\cite{Grossmann2024Can,McGreivy2024Weak}, in the view that PINNs cannot reach useful accuracy in difficult regimes. By showing accurate results across these benchmarks, we aim to dispel this belief.
Third, the website aims to make accurate PINN training accessible. It explores what DSGNAR makes possible, with numerous case studies of obstacles met in training and how they were overcome. Further studies and ablations examine how the optimiser, the network and the formulation of a problem interact. The website also serves as documentation for our software.

The website will be updated as results improve, keeping state-of-the-art results and benchmarks in one known place. Snapshots of the website over time will be made available.

\subsection{Software}
\label{secpackage-api:package-api}
We release \pkg{taro}, an open-source Python package that trains PINNs with DSGNAR, available through the website, \url{https://taro.wephy.com}, under the GNU General Public License, version 3. It is built on JAX~\cite{JAX2018} and Equinox~\cite{Kidger2021Equinox}.
The package solves problems of the form of \cref{sec:background}: conditions $\mathcal{F}^{(m)}\bm{u} = 0$, $m = 1, \dots, M$, each holding on its own part of the space-time domain. Measurements enter as one more condition, at the points where they were taken, so inverse problems take the same form. Each condition is given to the package as its residual: a function that takes the network and one point, and is zero when the network satisfies the condition at that point. Each residual comes with a rule for sampling the collocation points $\mathcal{X}^{(m)}$ from that part of the domain, or a fixed set of points for data.

The package is written to be modular and adjustable to the needs of other problems. The networks implemented in the package are those used in the runs of \cref{sec:experiments}: a multilayer perceptron with sine activations and a learnable bias scale per layer, optionally with a periodic embedding of its inputs; and, for problems in five or more dimensions, a separable network~\cite{Cho2023Separable} built on the same principles. Both are defined in \ref{app:networks}. Any Equinox module can be trained in their place.

Every setting of the optimiser starts at its default in \cref{tab:optimiser-defaults}, whose second column gives the name of each setting that the package exposes. Solving a new problem with the defaults needs one main decision: the architecture of the network. The choices that usually need tuning in a PINN are made by DSGNAR itself: the conditions are weighted by balancing (\cref{sec:weights}), each step is chosen by its ratio $\varrho$ against the target $\varrho^\star$ rather than by a learning rate, with its radius found by a search (\cref{sec:ratio,sec:telescoping}), and the truncation size $q$ by an error test (\cref{sec:truncated}). The inputs are normalised to $[-1, 1]$, so that a step of a given radius has a similar effect on the network in every problem (\ref{app:networks}), and the same defaults serve every problem, with the exceptions listed in \cref{sec:experiments}. The sizes of the two sketches follow from the network by default, though the runs of \cref{sec:experiments} choose them for each problem.

A time-dependent problem has a further decision: whether to split its time interval into consecutive subdomains, trained in turn (\cref{sec:experiments}), and how long to make them. A single network often suffices for the whole interval, even on problems where PINNs were reported to fail~\cite{Krishnapriyan2021Failure,Wang2022NTK}. The convection equation $u_t + 50 u_x = 0$, in the regime where \textcite{Krishnapriyan2021Failure} found PINNs to fail, and the wave equation, on which \textcite{Wang2022NTK} showed why they fail to train, are each solved by one network over the time interval of those studies, to relative errors of $4.5 \times 10^{-14}$ and $5.4 \times 10^{-14}$. One network also solves each to much longer time horizons, and the failure mode is no longer seen.

Every run is recorded: its settings, every metric of the optimiser at every iteration, snapshots of the solution, and the network of each trained time subdomain where used. A viewer in the browser displays a run while it trains, with the traces of the solution pages of \cref{sec:solutions}, and exports a finished run as a single HTML file.

\begin{table}[p]
\centering\footnotesize
\caption{Default settings of the optimiser, grouped by role. Symbols are those of the section cited, and code names are those of the package's run configuration.}
\label{tab:optimiser-defaults}
\setlength{\tabcolsep}{3.5pt}\renewcommand{\arraystretch}{1.0}
\begin{tabularx}{\textwidth}{@{}l>{\raggedright\arraybackslash}p{3.85cm}>{\raggedright\arraybackslash}p{1.95cm}>{\raggedright\arraybackslash}X@{}}
\toprule
Symbol & Setting & Default & Comment \\
\midrule
\multicolumn{4}{@{}l}{\textbf{Sketched model} \enspace \cref{sec:sketch}} \\
$d_p$ & \texttt{parameter\_sketch} & $\approx d_{\bm\theta}/2$ & Columns of $\mathbf{S}_p$, to two significant figures. The median over published runs is $0.53\,d_{\bm\theta}$. \\
$d_r$ & \texttt{residual\_sketch} & $2\,d_p$ & Rows of $\mathbf{S}_r$; $d_r \ge d_p$. Fast approximate runs use $1.5\,d_p$. \\
$n_{\mathrm{h}}$ & \texttt{n\_hashes} & $4$ & CountSketch $\mathbf{S}_r$: each residual row is added into $n_{\mathrm{h}}$ rows of the sketch, with random signs. \\
$\mathbf{S}_p$ & --- & SRCT & Signs, permutation, orthonormal cosine transform, $d_p$ columns. \\
\addlinespace[3pt]
\multicolumn{4}{@{}l}{\textbf{Target ratio and step search} \enspace \cref{sec:ratio,sec:length,sec:search,sec:telescoping}} \\
$\varrho^\star_1$ & \texttt{target\_rho\_curvature} & $0.15\bar\chi^{\log_2 3}$ & Stage-1 target (\cref{sec:curvature-target}), clamped to $[0.02, 0.3]$; $\bar\chi$ the median of $\chi$ over $10$ iterations; $0.1$ at the first iteration. \\
$\varrho^\star_2$ & \texttt{stage\_2\_rho} & $0.9$ & Stage-2 target: short steps on an accurate model. \\
$m_{\mathrm{t}}$ & \texttt{n\_probes} & $8$ & Trial radii per level. \\
$n_{\mathrm{L}}$ & \texttt{telescope\_levels} & $3$ & Levels of the search. If every level brackets the target, the final bracket is $567$ times shorter than the first window in $\log\Delta$. \\
$\tau$ & \texttt{window\_scale} & $20$ & The first level spans $[\bar\Delta_k/\tau, \bar\Delta_k\tau]$. \\
$\bar\Delta_0$ & \texttt{initial\_radius} & $1$ & Centre of the first search of a run, and of each time subdomain. \\
& tie & $0.1$ & Without a bracket, the longest of the trial steps whose distance from $\varrho^\star$ is within $0.1 \varrho^\star$ of the smallest is taken. \\
$\Delta_{\min}$ & \texttt{min\_radius} & $10^{-8}$ & Smallest trial radius. \\
$\Delta_{\max}$ & \texttt{max\_radius} & $10$ & Largest trial radius; $3$ for a separable network. \\
 & \texttt{newton\_iters} & $40$ & Newton iterations on $1/\lVert\mathbf{y}_1(\lambda)\rVert = 1/\Delta$. \\
\addlinespace[3pt]
\multicolumn{4}{@{}l}{\textbf{Step correction} \enspace \cref{sec:geodesic}} \\
 & \texttt{geodesic} & on & Every trial step is $\mathbf{y}_1 + \tfrac{1}{2}s\mathbf{y}_2$. \\
$h$ & \texttt{geodesic\_h} & $0.1$ & Central-difference displacement, as a fraction of $\mathbf{p}_{\mathrm{ref}}$. \\
 & \texttt{geodesic\_min\_displacement} & $10^{-2}$ & Smallest displacement $h\lVert\mathbf{p}_{\mathrm{ref}}\rVert$; on short steps $h$ is raised. \\
$\gamma$ & \texttt{geodesic\_cap} & $4$ & Safeguard (i): $s\lVert\mathbf{y}_2\rVert \le \tfrac{1}{2}\gamma\lVert\mathbf{y}_1\rVert$. \\
$\kappa$ & \texttt{geodesic\_pred\_floor} & $0.5$ & Safeguard (ii): $\operatorname{pred} \ge (1-\kappa)\operatorname{pred}(\mathbf{y}_1)$. \\
\addlinespace[3pt]
\multicolumn{4}{@{}l}{\textbf{Truncated factorisation} \enspace \cref{sec:truncated}} \\
 & \texttt{factorisation} & Golub--Kahan & Block Golub--Kahan; the dense singular value decomposition (SVD) as a fallback. \\
$b$ & \texttt{gk\_block} & $100$ & Block size; $q$ grows one block at a time. \\
$q$ & --- & adaptive & The smallest $q$ of at least $q_{k-1}/2$ that passes \cref{eq:backward-error}, rounded up to a compiled size. \\
 & \texttt{fixed\_q} & off & Fixes $q$ instead, for fast approximate runs. \\
$\delta$ & \texttt{gk\_tol} & $10^{-17}$ & Backward-error tolerance. \\
 & \texttt{gk\_lambda\_margin} & $10^4$ & $\lambda_{\mathrm{ref}} = \lambda_{k-1}/10^4$. \\
 & \texttt{gk\_fidelity\_tol} & $0.05$ & Dense SVD when the step's normal-equation residual exceeds $0.05\lVert\tilde{\mathbf{J}}_k^\mathsf{T}\tilde{\mathbf{r}}_k\rVert$. \\
 & \texttt{gk\_dense\_fraction} & $0.8$ & Dense SVD while the $q$ last needed is at least $0.8\min(d_r, d_p)$; the truncated factorisation is tried again every $20$ iterations. \\
 & reorthogonalisation & twice & Each new block is projected and normalised twice. \\
\addlinespace[3pt]
\multicolumn{4}{@{}l}{\textbf{Stages and exits} \enspace \cref{sec:ratio}; with time subdomains, \emph{run} means the training of one subdomain} \\
 & stage switch & $\lambda$ increasing & Stage 2 starts once $\lambda$ increases, after the gate has opened. \\
 & \quad gate & $8$ / $5$ orders of magnitude & Open once $\lambda$ has decreased by $8$ orders of magnitude from its maximum in the run, or the loss by $5$ (\texttt{lambda\_fall}, \texttt{loss\_fall}). The loss opens it on a subdomain on which $\lambda$ decreases by less. \\
 & \quad increase test & $30$ & Over the last $30$ iterations (\texttt{lambda\_history}), the least-squares line through $\log_{10}\lambda$ has slope above $10^{-4}$ and correlation above $0.1$, and so does that through its $10$-iteration running median. \\
 & \texttt{stall\_window} & $100$ / $0.1$ & A run ends when the median loss of the last $100$ stage-2 iterations is not at least $10\%$ below that of the $100$ before. \\
 & step-length exit & $\Delta_{\min}$ & A run ends once it takes a step of radius $\Delta_{\min}$, or its search has tried $\Delta_{\min}$ and no step lowers the loss. \\
 & \texttt{max\_steps} & $10{,}000$ & Iterations per run, an upper limit only. \\
\addlinespace[3pt]
\multicolumn{4}{@{}l}{\textbf{Condition weights} \enspace \cref{sec:weights}} \\
$\eta^{(m)}$ & \texttt{weight\_balance} & $\sqrt{\mathcal{L}^{(m)}\mathcal{E}^{(m)}}$ & Equal gradient bounds. \\
 & \quad or \texttt{fixed\_weights} & none & A condition given a weight keeps it, and the others are balanced. \\
$\alpha$ & \texttt{alpha} & $0.05$ & Rate of the weight update, once per iteration. \\
 & \texttt{weights\_start\_balanced} & on & The weights start at the balanced values of the initial network. \\
\bottomrule
\end{tabularx}
\par\smallskip\raggedright\textbf{General rules for settings chosen per problem.} \textit{Points.} $|\mathcal{X}^{(m)}|$ a power of $2$ per problem: for the equation, mostly $2^{15}$ or $2^{16}$ below five dimensions (from $2^{13}$ for the Lorenz systems to $2^{18}$ for the lid-driven cavity), and $2^{15}$ to $2^{19}$ in high dimensions. \textit{Network.} Sine networks with the initialisation of \textcite{Sitzmann2020ImplicitFunctions} and fixed frequencies $\omega_l = 1$, a learnable bias scale per hidden layer, inputs normalised to $[-1, 1]$ (time per subdomain), and a periodic embedding $\cos(m\pi x), \sin(m\pi x)$~\cite{Dong2021Periodic} where the problem is periodic or multiscale; widths $30$ to $120$; $3$ to $8$ hidden layers; separable networks~\cite{Cho2023Separable} from five dimensions. 
\textit{Fast approximate runs.} A small sketch, e.g.\ $1{,}500 \times 1{,}000$, and a fixed truncation $q = d_p/2$ (\cref{sec:fast}). \textit{Budget.} No step budget: runs end on the step-length or loss-stall exit.
\par\smallskip\hrule height \lightrulewidth
\end{table}

\section{Experiments}
\label{sec:experiments}

In this section we test DSGNAR on a wide range of problems: elliptic, parabolic, hyperbolic and dispersive equations, chaotic systems of ordinary and partial differential equations, incompressible flows in two and three dimensions and around a curved body, a kinetic equation in phase space, and equations in up to a hundred dimensions. \Cref{sec:solutions} presents forward problems, compared with earlier PINNs and with classical solvers, and \cref{sec:inverse} inverse problems. \Cref{sec:phenomena} shows known phenomena of flows, and \cref{sec:fast} gives fast approximate solutions.

\textbf{\textit{Setup.}} %
Errors are measured against a reference or exact solution, which plays no part in training. Every error is relative: the norm of the error divided by the same norm of the reference. The $L^2$ norm is taken over the whole domain, including time for an evolution problem. It is computed by a quadrature rule suited to the reference, such as Gauss--Legendre on a box or the trapezoid rule in a periodic direction, and in high dimensions by Monte Carlo. The $H^1$ norm combines the $L^2$ norms of the function and of its gradient in space. The $\ell^2$ norm is the discrete one over a given set of points, each weighted equally, usually the grid of the reference. Many time-dependent problems are solved over time subdomains: consecutive intervals trained in turn, each by a network of its own, whose initial state is the end state of the subdomain before~\cite{Wight2021Solving,Mattey2022Sequential,Krishnapriyan2021Failure}. Every problem's run and settings are given in full on its website page; those shown with figures are defined in \ref{app:problems}.

All runs are in double precision on one NVIDIA H100, with the defaults of \cref{tab:optimiser-defaults} and its rules for the settings that depend on the problem. The parameter sketch is chosen for each problem, and in most runs the residual sketch is twice its size. Some runs change the balanced quantity $\eta^{(m)}$ of \cref{sec:weights}, which can improve accuracy slightly but does not decide whether a good solution is found. Separable networks, used in high dimensions, default to $\Delta_{\max} = 3$, as architectures respond differently to the step length. Three problems solved with sine networks also need a smaller limit: Landau damping (\cref{sol:landau-damping}) needs $\Delta_{\max} = 0.5$, and the Lorenz-63 and Lorenz-96 systems need $\Delta_{\max} = 3$. The limit matters when every trial step has a ratio $\varrho$ above the target: the step then taken realises more of the predicted decrease than the target asks for, which the method sets out to avoid, and it can move the iterate towards a local minimum. Landau damping and the 10D Poisson equation sometimes switched to the second stage before $\lambda$ reached its minimum, so there the switch requires a smaller $\lambda$. Cahn--Hilliard has non-uniform subdomains, with boundaries at $t = 0.01$, $0.02$, $0.04$, $0.08$, $0.16$, $0.32$ and $0.5$, as the solution changes fastest at early times.

\subsection{Forward problems}
\label{sec:solutions}

The forward problems reach relative errors from $3.1 \times 10^{-16}$, for the 10D Poisson equation, to $5.7 \times 10^{-7}$, for Kolmogorov flow, a time-dependent flow whose laminar state is unstable. \Cref{tab:results} lists the result of every forward and inverse problem.

The 100-dimensional Hamilton--Jacobi--Bellman equation is the second example of \textcite{Raissi2018FBSNN}, a terminal-value problem where the solution $u(t, \mathbf{x})$ is evaluated along trajectories $X_t = \sqrt{2}\,W_t$ of a Brownian motion $W_t$ that starts at the origin. Its error is measured at the point where the trajectories start, $Y_0 = u(0, X_0)$, and along the trajectories. The PINN represents $u$ itself, a function of $101$ variables, with a separable network~\cite{Cho2023Separable} and the sine activations and bias scale per layer of \ref{app:networks}. It is trained on the residual of the equation at $2^{19}$ fixed points, each a random time $t$ with a random position $X_t$, drawn from its known distribution: no trajectories are simulated, and no grid in a hundred dimensions is needed. Against the Cole--Hopf solution, the relative error of $Y_0$ is $2.1 \times 10^{-11}$. Along $100$ test trajectories, the mean relative error stays below $2.5 \times 10^{-11}$ at all times. For comparison, \textcite{Raissi2018FBSNN} reports errors of about $10^{-3}$ in $Y_0$ and up to $6 \times 10^{-3}$ along the trajectories with forward--backward stochastic neural networks, which learn the solution along simulated trajectories. The relative $L^2$ error reported in \cref{tab:results}, $3.8 \times 10^{-10}$, is taken over $20{,}000$ new points drawn in the same way; $99\%$ of the points have a relative error below $1.1 \times 10^{-10}$.

The first example of \textcite{Raissi2018FBSNN}, the 100-dimensional Black--Scholes--Barenblatt equation, is trained in the same way. The errors of $Y_0$ and along the trajectories are at rounding level, $1.8 \times 10^{-16}$ and $5.0 \times 10^{-16}$, where the stochastic networks reach about $7 \times 10^{-4}$ and $3 \times 10^{-3}$. The $L^2$ error over new points is $1.9 \times 10^{-8}$, where $99\%$ of the points have a relative error below $2.0 \times 10^{-15}$.

Several of the other problems are popular benchmarks of the PINN literature. The reaction--diffusion problem is one of the failure modes of \textcite{Krishnapriyan2021Failure}, where a standard PINN has a relative error of $0.93$; here the relative error is $1.9 \times 10^{-14}$. For the Kuramoto--Sivashinsky equation (\cref{sol:kuramoto-sivashinsky}), \textcite{Kiyani2025OptimizingNetworks} report $6.5 \times 10^{-4}$ with a quasi-Newton optimiser, against $1.7 \times 10^{-10}$ here. For the Korteweg--de Vries and wave equations, \textcite{Dai2026TINNs} report means over five runs of $1.5 \times 10^{-4}$ and $6.7 \times 10^{-6}$, against $5.6 \times 10^{-13}$ and $5.4 \times 10^{-14}$ here. For the Kovasznay flow, the best run of \textcite{Jnini2026GaussNewton}, with a Gauss--Newton natural gradient in double precision, reaches $1.5 \times 10^{-6}$ in $u$ and $4.5 \times 10^{-6}$ in $v$, against $7.3 \times 10^{-14}$ in the velocity here. For the Klein--Gordon equation, \textcite{Wang2021Gradient} report $2.8 \times 10^{-3}$, against $2.5 \times 10^{-14}$ here.

\begin{table}[p]
\begin{minipage}[c][0.81\textheight][c]{\linewidth}
\centering\small
\caption{Published results. For the forward problems the error is that of the solution, relative to a reference or exact solution, in the norm and for the quantity given. For the two 100-dimensional problems, also given are the relative error of $Y_0 = u(0, X_0)$, and the 99th percentile of the relative error of $u$, at the points over which the $L^2$ error is taken. For the inverse problems it is the relative error of the recovered coefficient. Where a problem is solved on several time subdomains, the mean number of iterations per subdomain follows the total in brackets. The problems are specified in \ref{app:problems}, and the network, points and sketch of each run are listed in \cref{tab:networks}; the last column gives the number of the solution page of those shown in full. Times are compute times in seconds on one NVIDIA H100, without compilation.}
\label{tab:results}
\arrayrulecolor{black}%
\setlength{\tabcolsep}{5pt}%
\begin{tabular}{llrrrrr}
\toprule
Problem & Measure & Error & Iterations & Parameters & Time (s) & Sol. \\
\midrule
\multicolumn{7}{l}{\textbf{Forward problems}} \\
\addlinespace[2.5pt]
\multicolumn{7}{l}{\textit{Elliptic equations}} \\
\addlinespace[2.5pt]
\quad Helmholtz & $L^2$, $u$ & $3.6 \times 10^{-14}$ & 117 & 11{,}345 & 97 &  \\
\rowcolor{tableband}\quad Multiscale diffusion & $H^1$, $u$ & $4.9 \times 10^{-12}$ & 125 & 16{,}145 & 1{,}394 & \ref{sol:oscillating-coefficient} \\
\quad 5D Poisson & $L^2$, $u$ & $1.9 \times 10^{-15}$ & 705 & 41{,}504 & 4{,}541 &  \\
\rowcolor{tableband}\quad 10D Poisson & $L^2$, $u$ & $3.1 \times 10^{-16}$ & 700 & 22{,}294 & 1{,}904 &  \\
\quad Kovasznay flow & $L^2$, velocity & $7.3 \times 10^{-14}$ & 681 & 7{,}957 & 316 &  \\
\rowcolor{tableband}\quad Lid-driven cavity & $L^2$, velocity & $3.1 \times 10^{-10}$ & 201 & 25{,}991 & 1{,}959 & \ref{sol:lid-driven-cavity} \\
\quad Stokes flow in a wedge & $\ell^2$, $u$ & $3.0 \times 10^{-12}$ & 145 & 25{,}991 & 1{,}015 &  \\
 & $\ell^2$, $v$ & $3.9 \times 10^{-12}$ &  &  &  &  \\
\rowcolor{tableband}\quad NACA 0012, manufactured & $L^2$, velocity & $1.3 \times 10^{-11}$ & 495 & 25{,}991 & 8{,}252 & \ref{sol:naca0012} \\
\quad 3D backward-facing step, manufactured & $L^2$, velocity & $2.8 \times 10^{-7\phantom{0}}$ & 316 & 73{,}570 & 16{,}923 & \ref{sol:ns3d-backward-step} \\
\addlinespace[8pt]
\multicolumn{7}{l}{\textit{Parabolic equations}} \\
\addlinespace[2.5pt]
\quad Viscous Burgers & $L^2$, $u$ & $2.3 \times 10^{-15}$ & 240 & 7{,}905 & 191 &  \\
\rowcolor{tableband}\quad Reaction & $L^2$, $u$ & $1.5 \times 10^{-15}$ & 188 & 7{,}905 & 97 &  \\
\quad Reaction--diffusion & $L^2$, $u$ & $1.9 \times 10^{-14}$ & 152 & 7{,}905 & 80 &  \\
\rowcolor{tableband}\quad Allen--Cahn & $L^2$, $u$ & $1.3 \times 10^{-15}$ & 1{,}121\,(280) & 5{,}125 & 792 &  \\
\quad Cahn--Hilliard & $L^2$, $u$ & $2.4 \times 10^{-14}$ & 3{,}882\,(555) & 25{,}990 & 14{,}407 & \ref{sol:cahn-hilliard} \\
\rowcolor{tableband}\quad Black--Scholes & $L^2$, $u$ & $3.5 \times 10^{-15}$ & 155 & 10{,}406 & 72 &  \\
\quad 9D log-Fokker--Planck & $L^2$, $q$ & $2.9 \times 10^{-13}$ & 762 & 20{,}594 & 2{,}317 &  \\
\rowcolor{tableband}\quad 20D Allen--Cahn & $L^2$, $u$ & $2.8 \times 10^{-11}$ & 255 & 48{,}388 & 9{,}700 &  \\
\quad 100D Hamilton--Jacobi--Bellman & $L^2$, $u$ & $3.8 \times 10^{-10}$ & 818 & 75{,}187 & 29{,}420 &  \\
 & $Y_0$ & $2.1 \times 10^{-11}$ &  &  &  &  \\
 & 99th percentile, $u$ & $1.1 \times 10^{-10}$ &  &  &  &  \\
\rowcolor{tableband}\quad 100D Black--Scholes--Barenblatt & $L^2$, $u$ & $1.9 \times 10^{-8\phantom{0}}$ & 484 & 75{,}187 & 32{,}278 &  \\
\rowcolor{tableband} & $Y_0$ & $1.8 \times 10^{-16}$ &  &  &  &  \\
\rowcolor{tableband} & 99th percentile, $u$ & $2.0 \times 10^{-15}$ &  &  &  &  \\
\quad Taylor--Green vortex & $L^2$, velocity & $1.7 \times 10^{-13}$ & 449 & 44{,}647 & 1{,}108 &  \\
\rowcolor{tableband}\quad Beltrami flow & $L^2$, velocity & $6.3 \times 10^{-10}$ & 767\,(384) & 13{,}064 & 8{,}051 &  \\
\addlinespace[8pt]
\multicolumn{7}{l}{\textit{Hyperbolic and dispersive equations}} \\
\addlinespace[2.5pt]
\quad Convection & $L^2$, $u$ & $4.5 \times 10^{-14}$ & 154 & 8{,}407 & 97 &  \\
\rowcolor{tableband}\quad Wave equation & $L^2$, $u$ & $5.4 \times 10^{-14}$ & 149 & 6{,}639 & 83 &  \\
\quad Klein--Gordon & $L^2$, $u$ & $2.5 \times 10^{-14}$ & 428 & 7{,}855 & 116 &  \\
\rowcolor{tableband}\quad Korteweg--de Vries & $L^2$, $u$ & $5.6 \times 10^{-13}$ & 251 & 25{,}929 & 555 &  \\
\quad Nonlinear Schrödinger & $L^2$, $h$ & $9.3 \times 10^{-14}$ & 2{,}188\,(547) & 33{,}368 & 4{,}393 &  \\
\rowcolor{tableband}\quad Landau damping & $L^2$, $g$ & $1.2 \times 10^{-11}$ & 2{,}524\,(316) & 18{,}667 & 13{,}342 & \ref{sol:landau-damping} \\
\addlinespace[8pt]
\multicolumn{7}{l}{\textit{Chaotic systems}} \\
\addlinespace[2.5pt]
\quad Lorenz-63 & $L^2$, $x$ & $9.1 \times 10^{-12}$ & 3{,}929\,(98) & 3{,}486 & 227 &  \\
\rowcolor{tableband}\quad Lorenz-96 & $L^2$, $x$ & $2.4 \times 10^{-12}$ & 4{,}315\,(108) & 9{,}883 & 2{,}774 & \ref{sol:lorenz-96} \\
\quad Kuramoto--Sivashinsky & $L^2$, $u$ & $1.7 \times 10^{-10}$ & 6{,}097\,(610) & 15{,}066 & 13{,}462 & \ref{sol:kuramoto-sivashinsky} \\
\rowcolor{tableband}\quad Complex Ginzburg--Landau & $\ell^2$, $A$ & $9.6 \times 10^{-11}$ & 10{,}909\,(545) & 26{,}887 & 31{,}492 & \ref{sol:cgle} \\
\quad Kolmogorov flow & $L^2$, velocity & $5.7 \times 10^{-7\phantom{0}}$ & 3{,}253\,(325) & 44{,}647 & 37{,}497 & \ref{sol:kolmogorov} \\
\addlinespace[12pt]
\multicolumn{7}{l}{\textbf{Inverse problems}} \\
\addlinespace[2.5pt]
\quad Kovasznay flow, identification & viscosity & $3.9 \times 10^{-14}$ & 610 & 19{,}928 & 510 & \ref{sol:kovasznay-identification} \\
\rowcolor{tableband}\quad Viscous Burgers, identification & viscosity & $2.1 \times 10^{-10}$ & 657 & 7{,}907 & 584 &  \\
\quad Korteweg--de Vries, identification & dispersion coefficient & $2.2 \times 10^{-11}$ & 401 & 11{,}691 & 404 & \ref{sol:kdv-identification} \\
\rowcolor{tableband}\quad Kolmogorov flow, identification & viscosity & $4.4 \times 10^{-10}$ & 417 & 21{,}387 & 6{,}826 &  \\
\bottomrule
\end{tabular}

\end{minipage}
\end{table}

Ten of these problems are shown, each with a full page breakdown (\cref{sol:kuramoto-sivashinsky,sol:cgle,sol:cahn-hilliard,sol:lorenz-96,sol:oscillating-coefficient,sol:landau-damping,sol:kolmogorov,sol:lid-driven-cavity,sol:naca0012,sol:ns3d-backward-step}). Each page puts the solution and its error on the left and the optimiser's record on the right. Every page shows the two stages of \cref{sec:ratio}, as in our earlier work~\cite{Webb2026Optimisation}: $\lambda$ decreases by several orders of magnitude while the loss decreases little, then once the target is $\varrho^\star = 0.9$, the loss decreases by several orders of magnitude in few iterations.

The chaotic problems test accuracy most severely, because an error made early grows exponentially in time.
As each is solved on time subdomains, the error of every subdomain also enters the initial condition of the next. For three of them we compare the PINN with a classical solver in double precision, run at several timesteps or tolerances: a fourth-order exponential time-differencing scheme (ETDRK4)~\cite{Cox2002Exponential,Kassam2005Fourth} for Kuramoto--Sivashinsky and complex Ginzburg--Landau (\cref{sol:cgle}), and the Dormand--Prince method DOP853~\cite{Hairer1993Solving} for Lorenz-96. Each solver is measured against the same high-precision reference as the PINN (\ref{app:problems}).

For Kuramoto--Sivashinsky and Ginzburg--Landau we use ETDRK4 in the product form of \textcite{Kassam2005Fourth}, in which every timestep multiplies the Fourier coefficients $\hat{v}$ of the solution by the propagator $e^{\Delta t L}$, with $\Delta t$ the timestep and $L$ the linear part of the equation.
At $t = 1$ on Kuramoto--Sivashinsky the PINN using DSGNAR with default settings gives $5.6 \times 10^{-10}$. Over 72 timesteps the smallest error of the scheme is $2.4 \times 10^{-10}$, within a factor of about two of the PINN, and the PINN is more accurate than the scheme at 41 of the 47 timesteps between $1.25 \times 10^{-5}$ and $2.9 \times 10^{-5}$. At $t = 20$ on Ginzburg--Landau the PINN gives $2.9 \times 10^{-10}$; over 801 timesteps from $10^{-4}$ to $5 \times 10^{-4}$ the error of the scheme varies irregularly between $1.7 \times 10^{-11}$ and $1.1 \times 10^{-9}$, and the PINN is more accurate at 346 of them. In this form, beyond a point, a smaller timestep does not make the solver more accurate: the computed propagator carries a rounding error that is the same at every timestep, so its effect grows in proportion to the number of timesteps, and gives a lower bound on the error that increases as the timestep decreases. For the modes with small $\lvert \Delta t L \rvert$, this error is large relative to the change $e^{\Delta t L} - 1$ that a timestep makes. The same scheme can be written so that each timestep adds an increment to the solution, with the linear part applied as $\hat{v} + \operatorname{expm1}(\Delta t L)\hat{v}$, which computes that change directly. The two forms give equal errors at large timesteps, where the truncation error dominates.
The incremental form reaches a smallest error of $1.3 \times 10^{-11}$ on Kuramoto--Sivashinsky, with $\Delta t = 2 \times 10^{-6}$, and $7.6 \times 10^{-13}$ on Ginzburg--Landau, with $\Delta t = 5 \times 10^{-5}$.

On Lorenz-96 only a high-order method is more accurate than the PINN, whose error is $2.4 \times 10^{-12}$. The fourth-order Runge--Kutta method has a smallest error of $3.3 \times 10^{-12}$, within a factor of $1.4$ of the PINN's. The eighth-order DOP853 reaches an error of $6.9 \times 10^{-12}$ at relative and absolute tolerances of $10^{-13}$, and an error of $2.6 \times 10^{-13}$ at the tightest relative tolerance it accepts, $2.3 \times 10^{-14}$.
A Taylor-series method with step $0.01$ needs order 10 to be an order of magnitude more accurate than the PINN: at order 10 its error is $1.0 \times 10^{-13}$ (better than the PINN), but at order 9 it is $1.1 \times 10^{-11}$ (worse). From order 14 onwards the error is $1.8 \times 10^{-13}$, the value that \cref{sol:lorenz-96} quotes.

The Cahn--Hilliard problem (\cref{sol:cahn-hilliard}) is not chaotic, but we compare in a similar manner. We use Fourier collocation with $512$ modes in space and ETDRK4 in time, and measure every error against the same scheme run in 80-bit arithmetic. In the product form the smallest error of the solver in double precision is $2.1 \times 10^{-12}$, and the PINN, at $2.4 \times 10^{-14}$, is more than eighty times more accurate. In the incremental form the same scheme reaches $2.3 \times 10^{-14}$, against $2.4 \times 10^{-14}$ for the PINN.

PINNs trained with DSGNAR are also accurate on multiscale problems. In the diffusion problem of \cref{sol:oscillating-coefficient} the coefficient oscillates with period $\varepsilon = 3/(16\pi) \approx 0.06$. The solution is a smooth mode carrying a ripple of relative amplitude $\varepsilon$ at that period. The period is irrational so that $1/\varepsilon$ equals no frequency of the network's Fourier inputs, which are set without tuning to $1/2$ and the whole numbers up to $20$ waves per unit. The coefficient has $1/\varepsilon = 16\pi/3 \approx 16.8$ waves per unit. The PINN resolves both scales, to a relative error of $6.8 \times 10^{-13}$ in $L^2$ and $4.9 \times 10^{-12}$ in $H^1$.

Landau damping is a problem in phase space: the PINN represents a scaled perturbation $g(x, v, t)$ of the electron distribution, whose derivatives in $v$ grow with $t$. Its error is $1.2 \times 10^{-11}$, and the electric field, which is computed from the network's output rather than represented by it, has a relative error of $1.6 \times 10^{-12}$.

Of the flows, the lid-driven cavity at $\mathrm{Re} = 100$ (\cref{sol:lid-driven-cavity}) reaches $3.1 \times 10^{-10}$ in the velocity against a Legendre--Galerkin reference, and resolves the two eddies of the bottom-right corner. Past the NACA 0012 section at $10^\circ$ incidence (\cref{sol:naca0012}), the manufactured flow is approximated to $1.3 \times 10^{-11}$ in the velocity and $8.0 \times 10^{-11}$ in the pressure. In three dimensions the backward-facing step at $\mathrm{Re} = 1000$ (\cref{sol:ns3d-backward-step}) reaches $2.8 \times 10^{-7}$, and Kolmogorov flow, solved on ten subdomains, at a viscosity for which its laminar state is unstable, reaches $5.7 \times 10^{-7}$.

\subsection{Inverse problems}
\label{sec:inverse}

In an inverse problem, the data are one more condition of the PINN, and the unknown coefficients of the equation are trained alongside the network. The result is a network whose residuals of the equation, with the learned coefficients, and of the data are minimised together at the same time. \Cref{tab:results} lists four inverse problems, all with noise-free data; the two shown here, one per page, differ in how the data are sampled. In \cref{sol:kovasznay-identification}, the problem of the title page, the velocity of Kovasznay flow~\cite{Kovasznay1948Laminar} is given at 50 points scattered over the domain. The viscosity is recovered to $3.9 \times 10^{-14}$, the velocity everywhere to $5.3 \times 10^{-11}$ and the pressure to $8.1 \times 10^{-11}$. No boundary data are given, and the pressure is never observed.

In \cref{sol:kdv-identification}, after a problem of \textcite{Raissi2019Physics-InformedEquations}, the solution of the Korteweg--de Vries equation is given at two instants only: at 200 points of the line $t = 0.2$ and 200 of the line $t = 0.8$, while the equation is imposed on $0 \le t \le 1$. Both coefficients are recovered, $\lambda_1$ to $3.4 \times 10^{-11}$ and the dispersion coefficient $\lambda_2$ to $2.2 \times 10^{-11}$, and the solution on $0 \le t \le 1$ to $3.8 \times 10^{-10}$. Its relative error is $2.1 \times 10^{-10}$ on $0 \le t \le 0.2$, \textit{before} the first measurement; $4.5 \times 10^{-10}$ between the two; and $2.9 \times 10^{-10}$ after the second, and last, measurement. \textcite{Raissi2019Physics-InformedEquations} report a relative error of $6 \times 10^{-5}$ in $\lambda_2$.

The other two inverse problems of \cref{tab:results} recover two coefficients each, a convection coefficient $\lambda_1$ and a viscosity $\lambda_2$, from samples scattered in space and time, with no initial or boundary data. For Burgers' equation, we take 100 values of $u$ from their dataset as our data, whose solution steepens into a thin internal layer. The viscosity is recovered to $2.1 \times 10^{-10}$ and $\lambda_1$ to $7.0 \times 10^{-13}$, where they report $4.7 \times 10^{-3}$ and $9.6 \times 10^{-4}$ from 2{,}000 samples. The solution is recovered to $1.4 \times 10^{-5}$. Its error is largest near $x = 0$ at $t = 0$ and decreases by four orders of magnitude by $t = 0.5$: with no initial condition, recovering the early states of a viscous flow from later data is ill-posed. From 2{,}000 samples, as they use, the viscosity is recovered to $2.5 \times 10^{-11}$, $\lambda_1$ to $1.6 \times 10^{-12}$ and the solution to $2.3 \times 10^{-10}$. We also look at an inverse problem using Kolmogorov flow of \cref{sol:kolmogorov}, from a spectral solver accurate to about $10^{-11}$. From 5{,}000 samples of the velocity, with the pressure never observed, the viscosity is recovered to $4.4 \times 10^{-10}$ and $\lambda_1$ to $9.6 \times 10^{-9}$, the velocity to $3.0 \times 10^{-8}$ and the pressure to $1.4 \times 10^{-6}$.

\subsection{Phenomena}
\label{sec:phenomena}
\begin{figure}[p]
\input{figures/phenomena/wake}
\vspace{10pt}
\input{figures/phenomena/cavity}
\end{figure}
\begin{figure}[!t]
\centering
\includegraphics[width=0.84\textwidth]{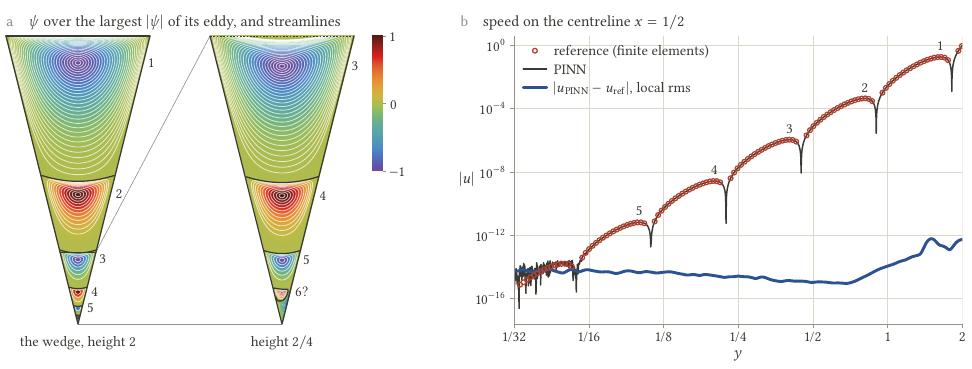}
\caption{Stokes flow in a wedge (\ref{app:problems}). (a) The stream function $\psi$ over the largest $|\psi|$ in its eddy, in the whole wedge and, enlarged four times, for $y \le 1/2$. The white lines are streamlines and the black lines are $\psi = 0$, which separate the eddies, numbered from the lid. (b) The speed $|u|$ on the centreline $x = 1/2$ of the PINN and of a finite-element reference (circles), and the local root mean square of the error $|u_{\mathrm{PINN}} - u_{\mathrm{ref}}|$.}
\label{fig:stokes-wedge}
\end{figure}

Trained with DSGNAR, PINNs also reproduce known phenomena of flows, which we compare with experiment and theory. Behind a cylinder that blocks 24\% of the channel of the benchmark of \textcite{Schafer1996Benchmark} (\cref{fig:wake}), the length of the recirculation bubble increases linearly with $\mathrm{Re}$ over $\mathrm{Re} = 10$ to $40$, and the fitted line reaches zero length at $\mathrm{Re} = 5.5$, close to where separation is observed behind an unbounded cylinder~\cite{Taneda1956Wakes}. Each steady solution is started from the one at the Reynolds number before. The length $L$ of the bubble is measured from the rear of the cylinder to the zero of the streamwise velocity on the line $y = 0.2$ through its centre, and the line is fitted to the three solutions with a bubble. At $\mathrm{Re} = 20$, a case of the benchmark, the bubble is $0.842$ diameters long.
At $\mathrm{Re} = 1000$ the wake sheds a vortex street; the flow is solved over time subdomains of length $1 D/U$.

In the cavity (\cref{fig:cavity}) the relative $L^2$ error of the velocity against Legendre--Galerkin references, for Reynolds numbers from $1000$ to $10{,}000$, is between $2.4 \times 10^{-7}$ and $3.2 \times 10^{-6}$. The corner eddies form a sequence of decreasing size and strength, as predicted by \textcite{Moffatt1964Eddies}, and new eddies appear under the lid as $\mathrm{Re}$ increases: one at the top left by $\mathrm{Re} = 2000$, and one at the top right by $\mathrm{Re} = 5000$. At $\mathrm{Re} = 12{,}000$ the flow, started from the steady flow at $\mathrm{Re} = 10{,}000$, is time-dependent, consistent with \textcite{Shen1991Hopf}, who found this regularised cavity flow steady at $\mathrm{Re} = 10{,}000$ and unsteady at $12{,}000$.
The streamlines in \cref{fig:cavity} are level lines of the stream function $\psi$, with $\mathbf{u} = (\partial_y \psi, -\partial_x \psi)$ and $\psi = 0$ on the walls. The three corner eddies at $\mathrm{Re} = 10{,}000$ alternate in sign, with largest $|\psi|$ of $2.3 \times 10^{-3}$, $1.8 \times 10^{-5}$ and $4.8 \times 10^{-10}$ in the bottom-right corner, and $1.1 \times 10^{-3}$, $1.1 \times 10^{-7}$ and $2.7 \times 10^{-12}$ in the bottom-left. The flow at $\mathrm{Re} = 12{,}000$
is solved over time subdomains of length $1.5$. In \cref{fig:cavity}(c), a region of alternating sign travels clockwise around the edge of the primary vortex: it is absent at $t = 1$, lies along the bottom wall at $t = 3$, is in the bottom-left corner at $t = 6$ and reaches the top of the left wall at $t = 10$.

We also solve Stokes flow in a wedge (\cref{fig:stokes-wedge}, \ref{app:problems}). Towards the apex the flow forms a sequence of corner eddies, each about half the size of the one above it and weaker by a factor that depends only on the angle of the wedge~\cite{Moffatt1964Eddies}, here about 400. \textcite{Jnini2026Curvature} test many optimisers; on the centreline, the speed from the most accurate one follows their reference through three eddies, the weakest with a largest speed of about $10^{-6}$, and its streamlines show a fourth. DSGNAR, training the PINN for 145 iterations in $1{,}015$ seconds, resolves five eddies accurately and arguably shows a sixth. Against a finite-element reference that uses polynomials of degree 7 for the velocity, its relative $\ell^2$ errors are $3.0 \times 10^{-12}$ in $u$ and $3.9 \times 10^{-12}$ in $v$. These come from near the lid, where $|u|$ is of order one and the reference itself is accurate to $2.6 \times 10^{-12}$. For $1/32 < y < 1$, on the centreline, this reference agrees with one of degree 6 to $1.3 \times 10^{-14}$, and the PINN agrees with it to $1.6 \times 10^{-14}$, while the peak speed is $6.7 \times 10^{-12}$ in the fifth eddy and $1.7 \times 10^{-14}$ in the sixth.

\subsection{Fast approximate solutions}
\label{sec:fast}
\begin{table}[!t]
\centering\small
\caption{Fast approximate runs, each with a relative error below $10^{-3}$, beside the runs of \cref{tab:results}. The error of a fast run is the relative $\ell^2$ error on the reference grid, or at random test points for the Poisson problems in 5 and 10 dimensions. Brackets give the mean iterations per time subdomain. Times are in seconds on one NVIDIA H100, excluding compilation.}
\label{tab:fast}
\arrayrulecolor{black}%
\begin{tabular}{lrrrrr|rr}
\toprule
 & \multicolumn{5}{c}{Fast approximate run} & \multicolumn{2}{c}{Run of \cref{tab:results}} \\
\cmidrule(lr){2-6}\cmidrule(l){7-8}
Problem & Error & Time (s) & Iterations & Size $q$ & Sketch & Error & Time (s) \\
\midrule
Reaction--diffusion & $3.2 \times 10^{-5\phantom{0}}$ & 3.1 & 55 & 200 & $600 \times 400$ & $1.9 \times 10^{-14}$ & 80 \\
\rowcolor{tableband}Reaction & $2.6 \times 10^{-5\phantom{0}}$ & 3.2 & 71 & 200 & $600 \times 400$ & $1.5 \times 10^{-15}$ & 97 \\
Kovasznay flow & $9.0 \times 10^{-5\phantom{0}}$ & 4.9 & 65 & 200 & $600 \times 400$ & $7.3 \times 10^{-14}$ & 316 \\
\rowcolor{tableband}Viscous Burgers & $1.2 \times 10^{-5\phantom{0}}$ & 8.5 & 99 & 500 & $1{,}500 \times 1{,}000$ & $2.3 \times 10^{-15}$ & 191 \\
Klein--Gordon & $1.2 \times 10^{-6\phantom{0}}$ & 9.9 & 140 & 200 & $600 \times 400$ & $2.5 \times 10^{-14}$ & 116 \\
\rowcolor{tableband}Helmholtz & $8.7 \times 10^{-7\phantom{0}}$ & 10.5 & 71 & 500 & $1{,}500 \times 1{,}000$ & $3.6 \times 10^{-14}$ & 97 \\
Black--Scholes & $2.2 \times 10^{-8\phantom{0}}$ & 13.6 & 77 & 200 & $600 \times 400$ & $3.5 \times 10^{-15}$ & 72 \\
\rowcolor{tableband}Convection & $1.8 \times 10^{-5\phantom{0}}$ & 13.9 & 113 & 500 & $1{,}500 \times 1{,}000$ & $4.5 \times 10^{-14}$ & 97 \\
Wave equation & $6.4 \times 10^{-5\phantom{0}}$ & 26.8 & 174 & 500 & $1{,}500 \times 1{,}000$ & $5.4 \times 10^{-14}$ & 83 \\
\rowcolor{tableband}Allen--Cahn & $1.5 \times 10^{-7\phantom{0}}$ & 36.0 & 360\,(90) & 500 & $1{,}500 \times 1{,}000$ & $1.3 \times 10^{-15}$ & 792 \\
Korteweg--de Vries & $8.4 \times 10^{-5\phantom{0}}$ & 50.3 & 118 & 1{,}000 & $3{,}000 \times 2{,}000$ & $5.6 \times 10^{-13}$ & 555 \\
\rowcolor{tableband}10D Poisson & $1.0 \times 10^{-4\phantom{0}}$ & 76.9 & 142 & 500 & $1{,}500 \times 1{,}000$ & $3.1 \times 10^{-16}$ & 1{,}904 \\
5D Poisson & $1.1 \times 10^{-5\phantom{0}}$ & 113.4 & 65 & 1{,}000 & $3{,}000 \times 2{,}000$ & $1.9 \times 10^{-15}$ & 4{,}541 \\
\rowcolor{tableband}NACA 0012, manufactured & $5.3 \times 10^{-4\phantom{0}}$ & 402.6 & 205 & 1{,}000 & $3{,}000 \times 2{,}000$ & $1.3 \times 10^{-11}$ & 8{,}252 \\
Kuramoto--Sivashinsky & $1.5 \times 10^{-4\phantom{0}}$ & 975.3 & 3{,}588\,(179) & 1{,}000 & $3{,}000 \times 2{,}000$ & $1.7 \times 10^{-10}$ & 13{,}462 \\
\bottomrule
\end{tabular}

\end{table}

Many applications need a quick approximate solution rather than one at machine precision. A PINN trained with DSGNAR can trade accuracy for time: fixing the truncation size $q$ at a small value and shrinking the sketch gives the runs of \cref{tab:fast}, with $q$ of $200$, $500$ or $1{,}000$ and a sketch of $3q \times 2q$. Each problem and its network are unchanged, except that the fast Kuramoto--Sivashinsky run uses twenty time subdomains where the run beside it uses ten. Every one of the fifteen runs reaches a relative error below $10^{-3}$, and twelve reach below $10^{-4}$; Black--Scholes reaches $2.2 \times 10^{-8}$ in 14 seconds.
Several match or improve on earlier PINN results of \cref{sec:solutions}, in a fraction of their time: Kuramoto--Sivashinsky reaches $1.5 \times 10^{-4}$ in 975 seconds, against $6.5 \times 10^{-4}$ in 130{,}222 seconds on an NVIDIA RTX A6000~\cite{Kiyani2025OptimizingNetworks}; Korteweg--de Vries $8.4 \times 10^{-5}$ in 50 seconds, against $1.5 \times 10^{-4}$ in 0.69 hours on an A6000~\cite{Dai2026TINNs}.
\FloatBarrier

\section{Conclusions}
\label{sec:conclusion}

In this paper we have substantially improved the training of PINNs through an update to our DSGNAR optimiser. A key addition is the residual curvature estimate that the Gauss--Newton model neglects. We use this curvature to correct each trial step efficiently, and to set the target ratio by which each step is selected. A telescoping search and a truncated factorisation make each step more precise and each iteration cheaper. The same optimiser now trains PINNs on a wide range of problems, many of them to errors near the rounding level of double precision. On the chaotic Kuramoto--Sivashinsky equation and on Cahn--Hilliard, the PINN reaches the accuracy of a spectral scheme in double precision. In a hundred dimensions, it solves the Black--Scholes--Barenblatt equation to machine precision at $99\%$ of sampled points, and a Hamilton--Jacobi--Bellman equation seven orders of magnitude more accurately than the stochastic networks applied to it before. It recovers unknown coefficients from sparse data, such as a viscosity to a relative error of $3.9 \times 10^{-14}$ from 50 samples, and reproduces complex flows: a vortex street, nested corner eddies in a cavity, and Moffatt eddies in a wedge. When accuracy is traded for time, it gives approximate solutions accurate to more than three figures within seconds on easier problems, and within minutes for harder ones. The package and the record of every result are available at \url{https://taro.wephy.com}.

\clearpage
\providecommand{\affichedir}{figures/affiche}
\providecommand{\affichedir}{.}
\providecommand{\affhead}[2]{%
  \refstepcounter{figbox}%
  \noindent{\sffamily{\bfseries\color{ink}Solution~\thefigbox}\enspace
  {\color{boxframe}\textbar}\enspace{\color{ink}#1}\hfill{\color{warmgrey}#2}}\par
  \vspace{3pt}{\color{boxframe}\hrule height 0.4pt}\vspace{8pt}}

\begin{figure}[p]
\definecolor{afflabel}{HTML}{5F5850}%
\input{figures/affiche/affiche-kuramoto-sivashinsky-data}%
\affhead{\AffTitle}{\color{ink}$\AffEquation$}\label{sol:kuramoto-sivashinsky}
\includegraphics[width=\textwidth]{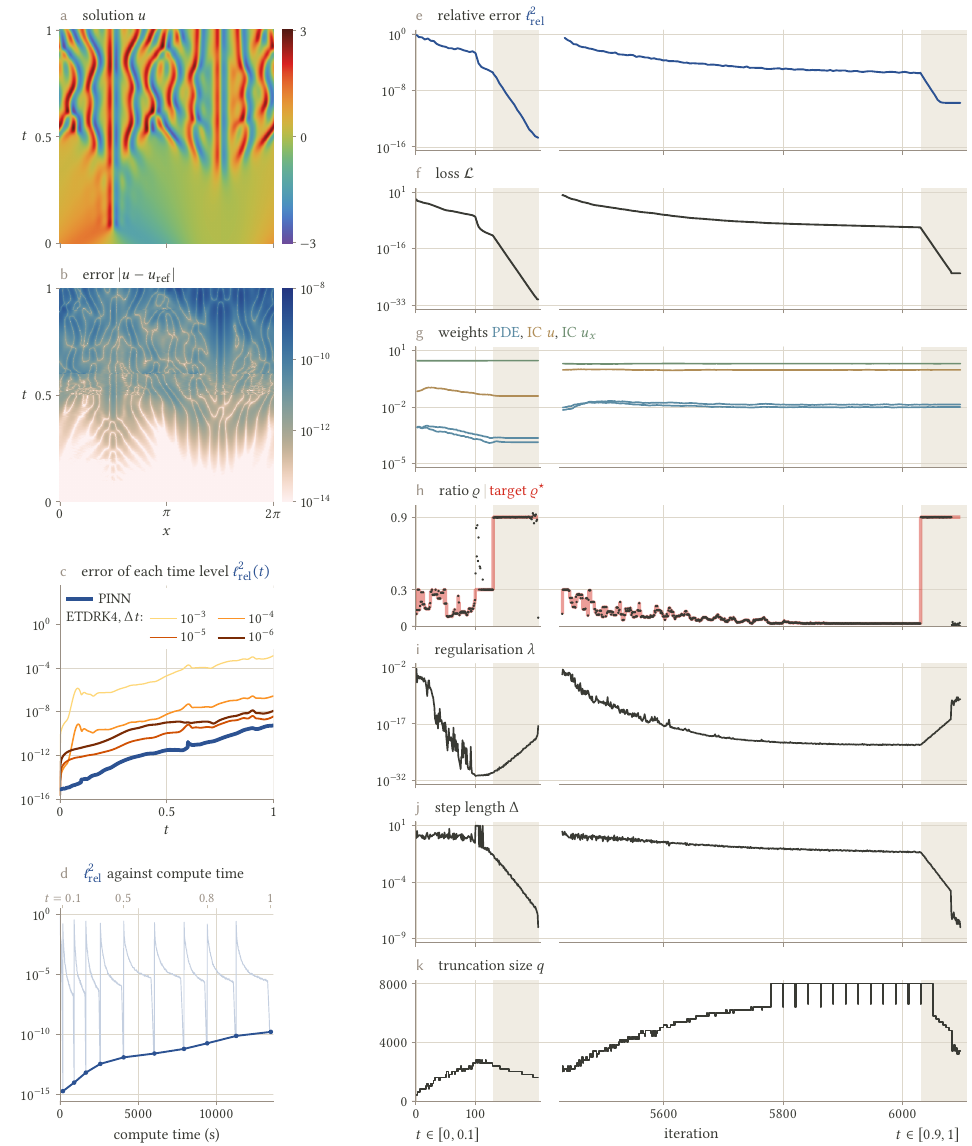}
\par\vspace{8pt}\noindent
\begin{minipage}[t]{0.535\linewidth}\small\raggedright
{\sffamily\bfseries Solution~\thefigbox.}\enspace \AffCaption
\end{minipage}\hfill
\begin{minipage}[t]{0.425\linewidth}\small\arrayrulecolor{boxframe}\setlength{\tabcolsep}{0pt}%
\begin{tabular*}{\linewidth}[t]{@{}l@{\extracolsep{\fill}}r@{}}
\color{afflabel}\sffamily \AffFirstLabel & \AffErr \\
\color{afflabel}\sffamily \AffSecondLabel & \AffSecond \\
\color{afflabel}\sffamily \AffTimeLabel\ (\AffDevice) & \AffWall\,s \\
\color{afflabel}\sffamily iterations & \AffSteps \\
\color{afflabel}\sffamily network & \AffNetwork \\
\color{afflabel}\sffamily parameters & \AffParams\ ($\AffShape$) \\
\color{afflabel}\sffamily sketch & $\AffSketchRes \times \AffSketchPar$ \\
\color{afflabel}\sffamily \AffPointsLabel & \AffPoints \\
\end{tabular*}
\end{minipage}
\end{figure}

\begin{figure}[p]
\definecolor{afflabel}{HTML}{5F5850}%
\input{figures/affiche/affiche-cgle-data}%
\affhead{\AffTitle}{\color{ink}$\AffEquation$}\label{sol:cgle}
\includegraphics[width=\textwidth]{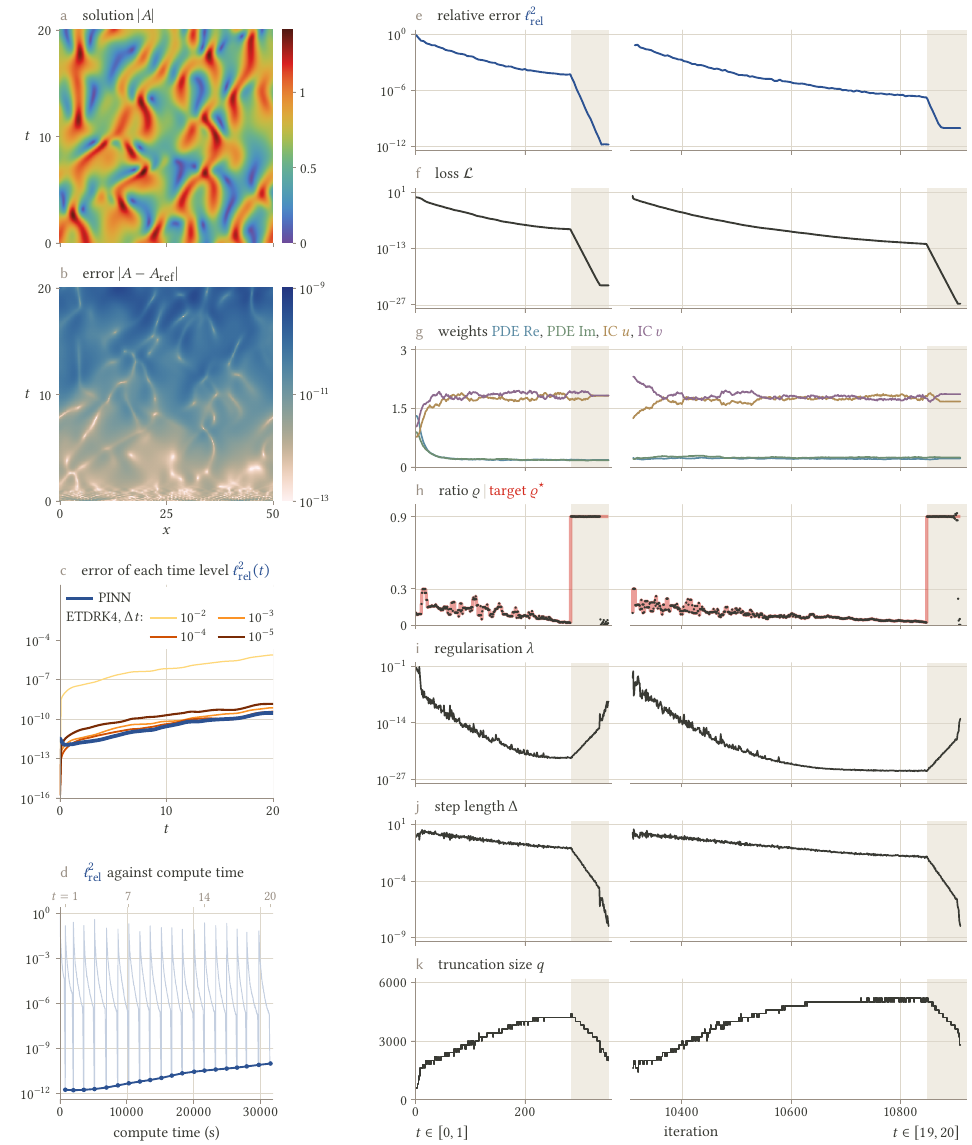}
\par\vspace{8pt}\noindent
\begin{minipage}[t]{0.535\linewidth}\small\raggedright
{\sffamily\bfseries Solution~\thefigbox.}\enspace \AffCaption
\end{minipage}\hfill
\begin{minipage}[t]{0.425\linewidth}\small\arrayrulecolor{boxframe}\setlength{\tabcolsep}{0pt}%
\begin{tabular*}{\linewidth}[t]{@{}l@{\extracolsep{\fill}}r@{}}
\color{afflabel}\sffamily \AffFirstLabel & \AffErr \\
\color{afflabel}\sffamily \AffSecondLabel & \AffSecond \\
\color{afflabel}\sffamily \AffTimeLabel\ (\AffDevice) & \AffWall\,s \\
\color{afflabel}\sffamily iterations & \AffSteps \\
\color{afflabel}\sffamily network & \AffNetwork \\
\color{afflabel}\sffamily parameters & \AffParams\ ($\AffShape$) \\
\color{afflabel}\sffamily sketch & $\AffSketchRes \times \AffSketchPar$ \\
\color{afflabel}\sffamily \AffPointsLabel & \AffPoints \\
\end{tabular*}
\end{minipage}
\end{figure}

\begin{figure}[p]
\definecolor{afflabel}{HTML}{5F5850}%
\input{figures/affiche/affiche-cahn-hilliard-data}%
\affhead{\AffTitle}{\color{ink}$\AffEquation$}\label{sol:cahn-hilliard}
\includegraphics[width=\textwidth]{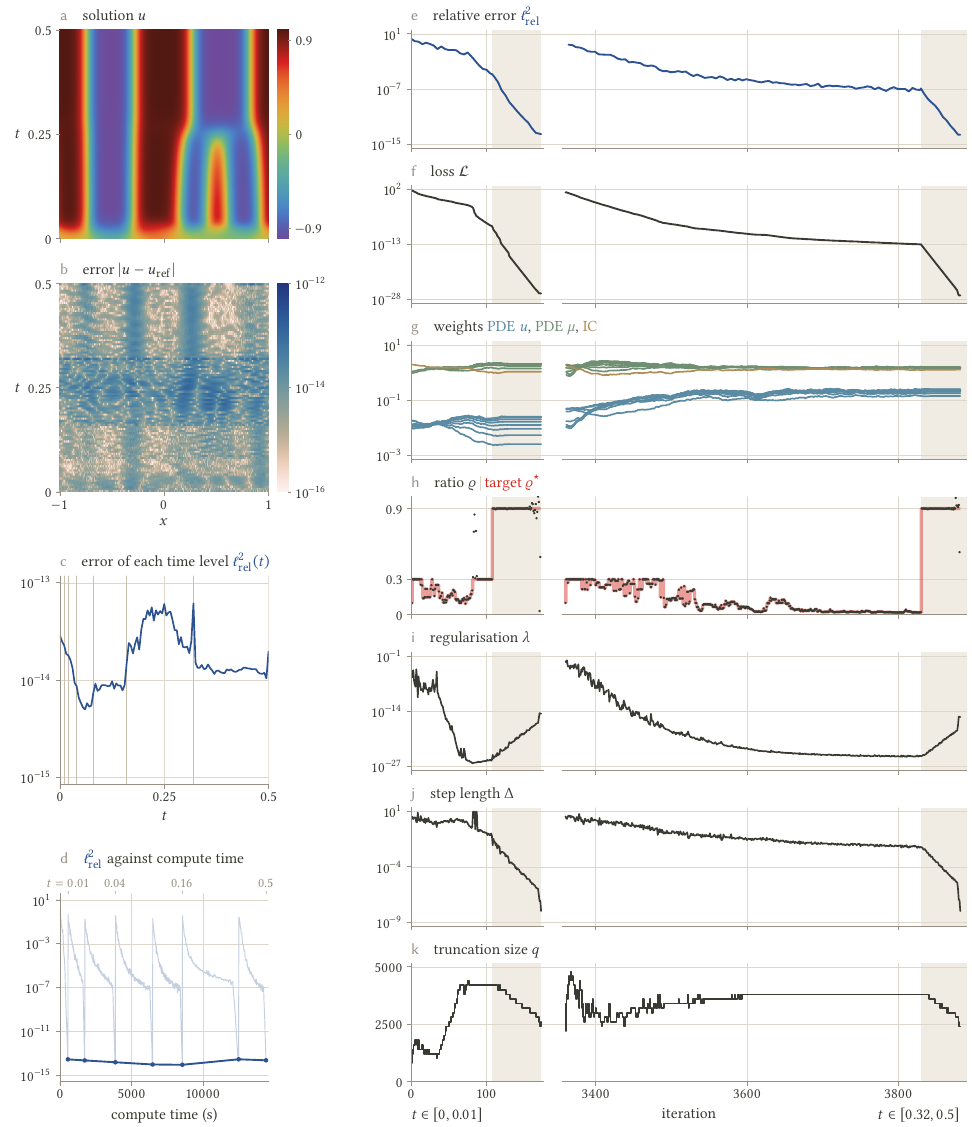}
\par\vspace{8pt}\noindent
\begin{minipage}[t]{0.535\linewidth}\small\raggedright
{\sffamily\bfseries Solution~\thefigbox.}\enspace \AffCaption
\end{minipage}\hfill
\begin{minipage}[t]{0.425\linewidth}\small\arrayrulecolor{boxframe}\setlength{\tabcolsep}{0pt}%
\begin{tabular*}{\linewidth}[t]{@{}l@{\extracolsep{\fill}}r@{}}
\color{afflabel}\sffamily \AffFirstLabel & \AffErr \\
\color{afflabel}\sffamily \AffSecondLabel & \AffSecond \\
\color{afflabel}\sffamily \AffTimeLabel\ (\AffDevice) & \AffWall\,s \\
\color{afflabel}\sffamily iterations & \AffSteps \\
\color{afflabel}\sffamily network & \AffNetwork \\
\color{afflabel}\sffamily parameters & \AffParams\ ($\AffShape$) \\
\color{afflabel}\sffamily sketch & $\AffSketchRes \times \AffSketchPar$ \\
\color{afflabel}\sffamily \AffPointsLabel & \AffPoints \\
\end{tabular*}
\end{minipage}
\end{figure}

\begin{figure}[p]
\definecolor{afflabel}{HTML}{5F5850}%
\input{figures/affiche/affiche-lorenz-96-data}%
\affhead{\AffTitle}{\color{ink}$\AffEquation$}\label{sol:lorenz-96}
\includegraphics[width=\textwidth]{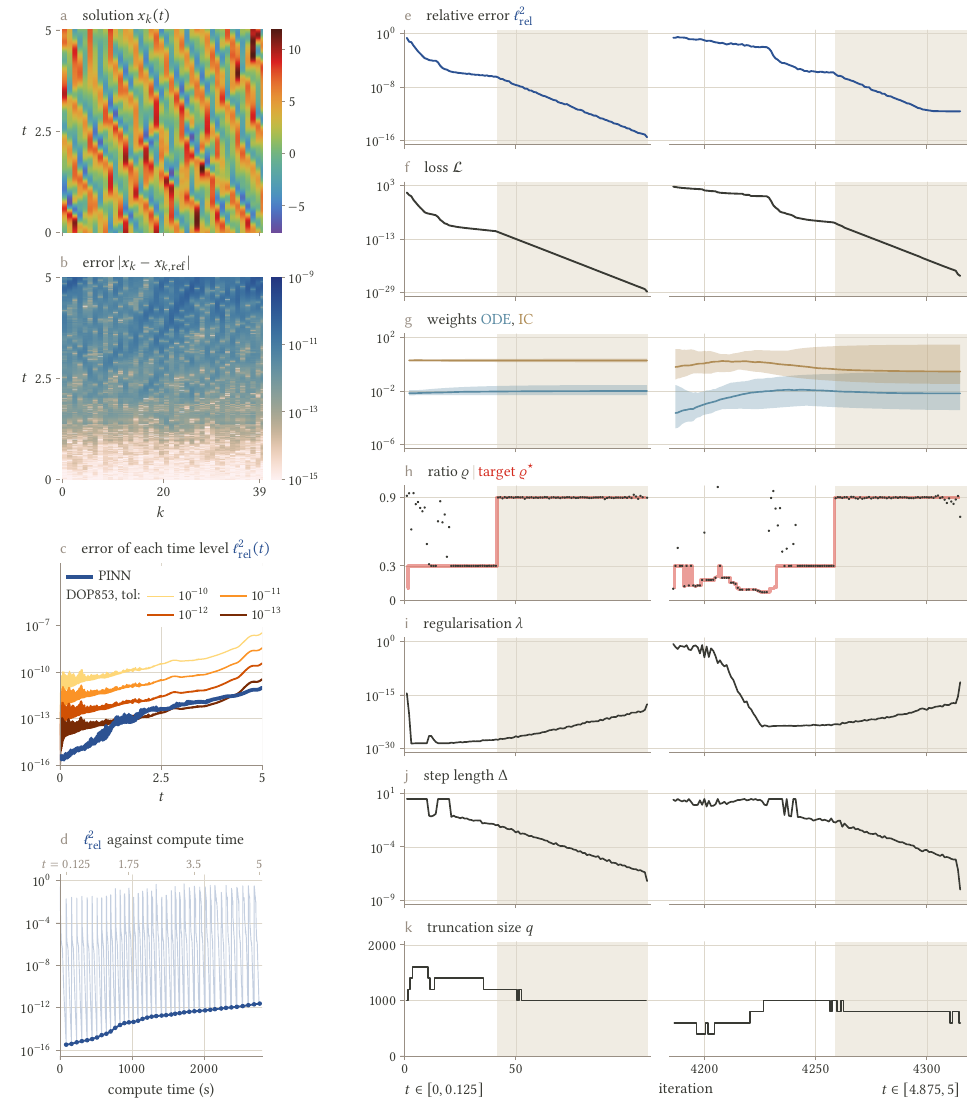}
\par\vspace{8pt}\noindent
\begin{minipage}[t]{0.535\linewidth}\small\raggedright
{\sffamily\bfseries Solution~\thefigbox.}\enspace \AffCaption
\end{minipage}\hfill
\begin{minipage}[t]{0.425\linewidth}\small\arrayrulecolor{boxframe}\setlength{\tabcolsep}{0pt}%
\begin{tabular*}{\linewidth}[t]{@{}l@{\extracolsep{\fill}}r@{}}
\color{afflabel}\sffamily \AffFirstLabel & \AffErr \\
\color{afflabel}\sffamily \AffSecondLabel & \AffSecond \\
\color{afflabel}\sffamily \AffTimeLabel\ (\AffDevice) & \AffWall\,s \\
\color{afflabel}\sffamily iterations & \AffSteps \\
\color{afflabel}\sffamily network & \AffNetwork \\
\color{afflabel}\sffamily parameters & \AffParams\ ($\AffShape$) \\
\color{afflabel}\sffamily sketch & $\AffSketchRes \times \AffSketchPar$ \\
\color{afflabel}\sffamily \AffPointsLabel & \AffPoints \\
\end{tabular*}
\end{minipage}
\end{figure}

\begin{figure}[p]
\definecolor{afflabel}{HTML}{5F5850}%
\input{figures/affiche/affiche-oscillating-coefficient-data}%
\affhead{\AffTitle}{\color{ink}$\AffEquation$}\label{sol:oscillating-coefficient}
\includegraphics[width=\textwidth]{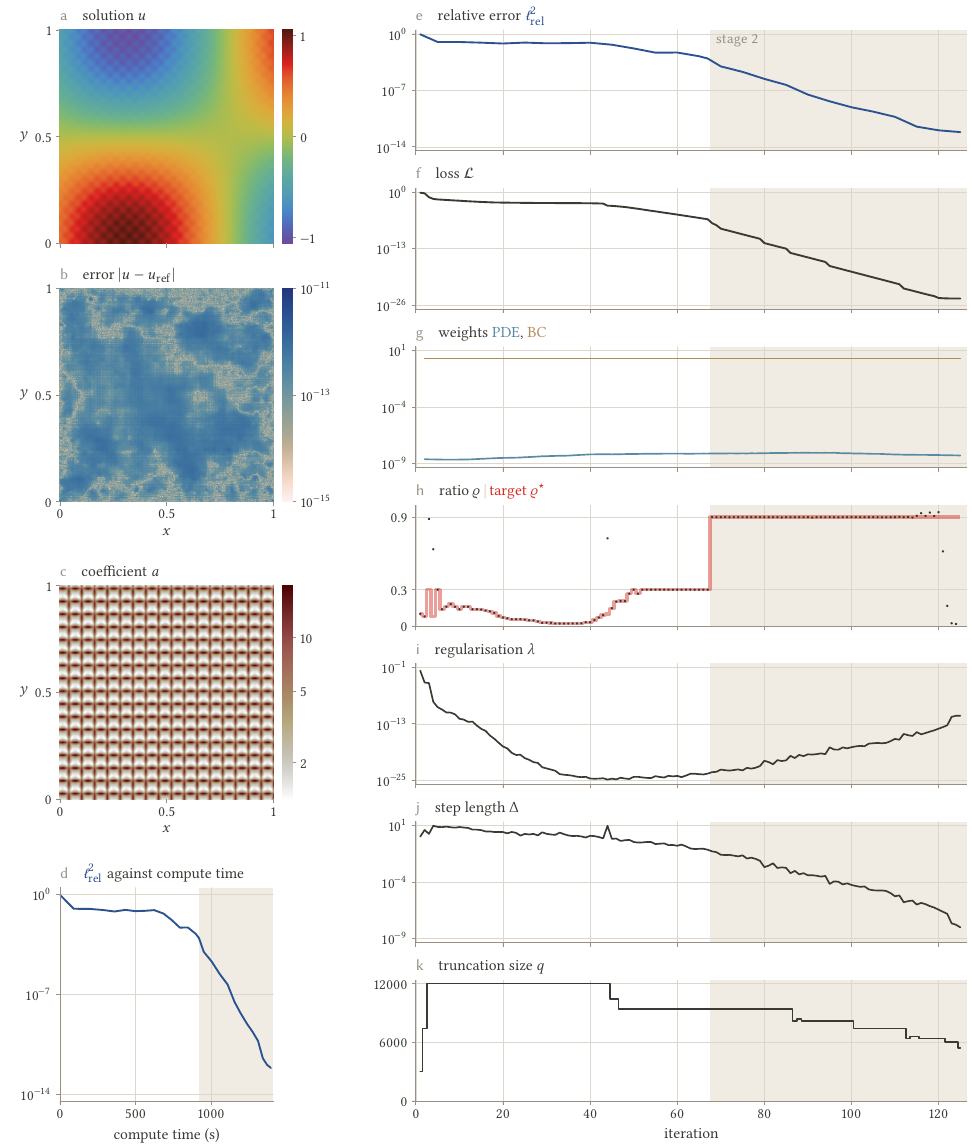}
\par\vspace{8pt}\noindent
\begin{minipage}[t]{0.535\linewidth}\small\raggedright
{\sffamily\bfseries Solution~\thefigbox.}\enspace \AffCaption
\end{minipage}\hfill
\begin{minipage}[t]{0.425\linewidth}\small\arrayrulecolor{boxframe}\setlength{\tabcolsep}{0pt}%
\begin{tabular*}{\linewidth}[t]{@{}l@{\extracolsep{\fill}}r@{}}
\color{afflabel}\sffamily \AffFirstLabel & \AffErr \\
\color{afflabel}\sffamily \AffSecondLabel & \AffSecond \\
\color{afflabel}\sffamily \AffTimeLabel\ (\AffDevice) & \AffWall\,s \\
\color{afflabel}\sffamily iterations & \AffSteps \\
\color{afflabel}\sffamily network & \AffNetwork \\
\color{afflabel}\sffamily parameters & \AffParams\ ($\AffShape$) \\
\color{afflabel}\sffamily sketch & $\AffSketchRes \times \AffSketchPar$ \\
\color{afflabel}\sffamily \AffPointsLabel & \AffPoints \\
\end{tabular*}
\end{minipage}
\end{figure}

\begin{figure}[p]
\definecolor{afflabel}{HTML}{5F5850}%
\input{figures/affiche/affiche-landau-damping-data}%
\affhead{\AffTitle}{\color{ink}$\AffEquation$}\label{sol:landau-damping}
\includegraphics[width=\textwidth]{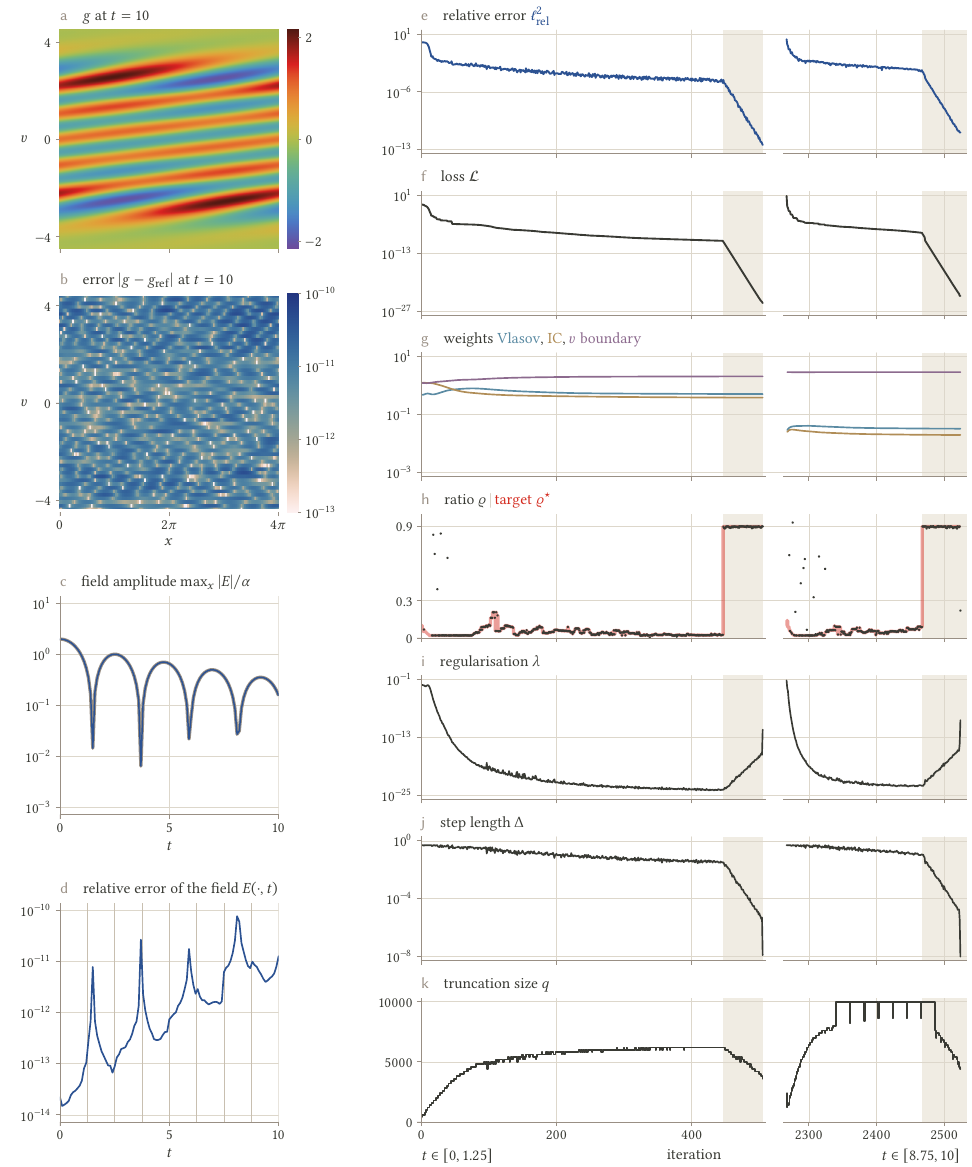}
\par\vspace{8pt}\noindent
\begin{minipage}[t]{0.535\linewidth}\small\raggedright
{\sffamily\bfseries Solution~\thefigbox.}\enspace \AffCaption
\end{minipage}\hfill
\begin{minipage}[t]{0.425\linewidth}\small\arrayrulecolor{boxframe}\setlength{\tabcolsep}{0pt}%
\begin{tabular*}{\linewidth}[t]{@{}l@{\extracolsep{\fill}}r@{}}
\color{afflabel}\sffamily \AffFirstLabel & \AffErr \\
\color{afflabel}\sffamily \AffSecondLabel & \AffSecond \\
\color{afflabel}\sffamily \AffTimeLabel\ (\AffDevice) & \AffWall\,s \\
\color{afflabel}\sffamily iterations & \AffSteps \\
\color{afflabel}\sffamily network & \AffNetwork \\
\color{afflabel}\sffamily parameters & \AffParams\ ($\AffShape$) \\
\color{afflabel}\sffamily sketch & $\AffSketchRes \times \AffSketchPar$ \\
\color{afflabel}\sffamily \AffPointsLabel & \AffPoints \\
\end{tabular*}
\end{minipage}
\end{figure}

\begin{figure}[p]
\definecolor{afflabel}{HTML}{5F5850}%
\input{figures/affiche/affiche-kolmogorov-data}%
\affhead{\AffTitle}{\color{ink}$\AffEquation$}\label{sol:kolmogorov}
\includegraphics[width=\textwidth]{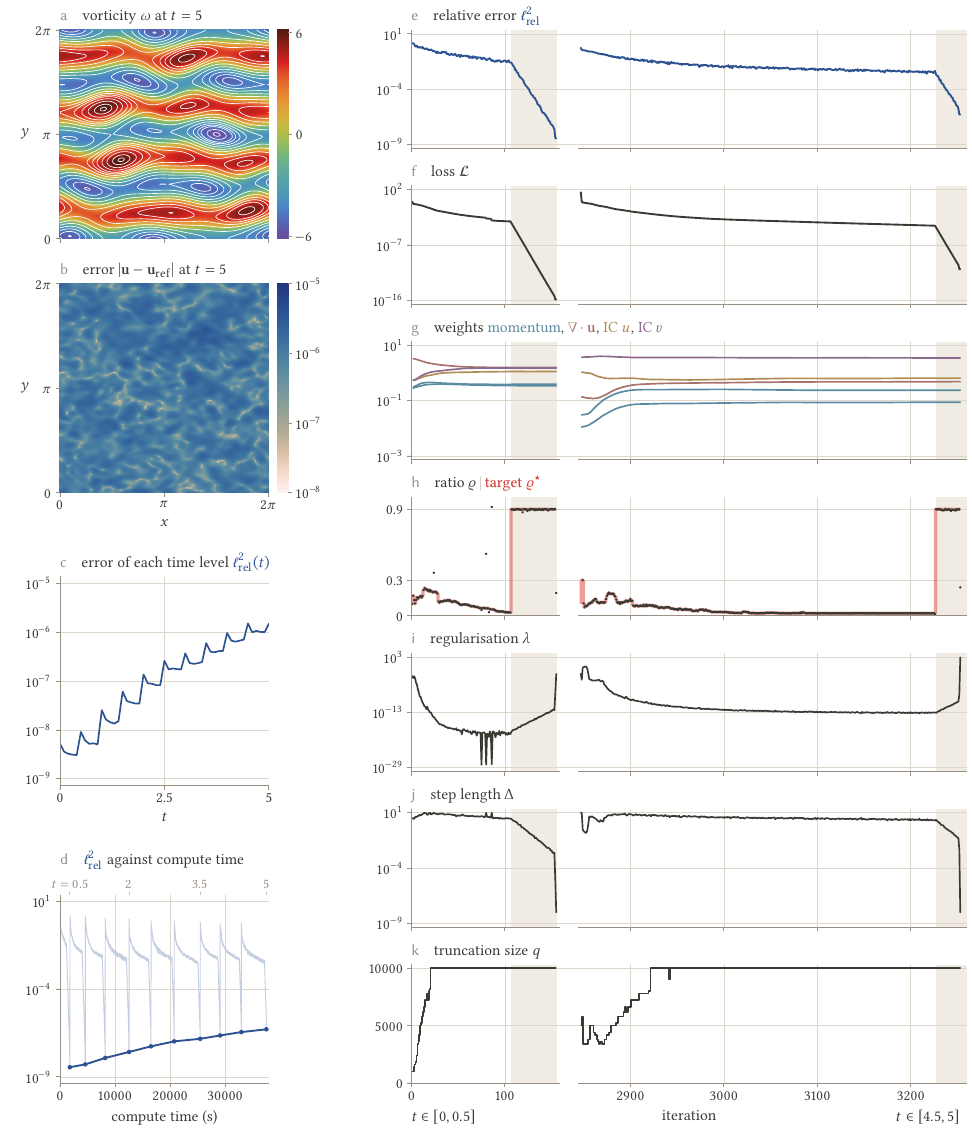}
\par\vspace{8pt}\noindent
\begin{minipage}[t]{0.535\linewidth}\small\raggedright
{\sffamily\bfseries Solution~\thefigbox.}\enspace \AffCaption
\end{minipage}\hfill
\begin{minipage}[t]{0.425\linewidth}\small\arrayrulecolor{boxframe}\setlength{\tabcolsep}{0pt}%
\begin{tabular*}{\linewidth}[t]{@{}l@{\extracolsep{\fill}}r@{}}
\color{afflabel}\sffamily \AffFirstLabel & \AffErr \\
\color{afflabel}\sffamily \AffSecondLabel & \AffSecond \\
\color{afflabel}\sffamily \AffTimeLabel\ (\AffDevice) & \AffWall\,s \\
\color{afflabel}\sffamily iterations & \AffSteps \\
\color{afflabel}\sffamily network & \AffNetwork \\
\color{afflabel}\sffamily parameters & \AffParams\ ($\AffShape$) \\
\color{afflabel}\sffamily sketch & $\AffSketchRes \times \AffSketchPar$ \\
\color{afflabel}\sffamily \AffPointsLabel & \AffPoints \\
\end{tabular*}
\end{minipage}
\end{figure}

\begin{figure}[p]
\definecolor{afflabel}{HTML}{5F5850}%
\input{figures/affiche/affiche-lid-driven-cavity-data}%
\affhead{\AffTitle}{\color{ink}$\AffEquation$}\label{sol:lid-driven-cavity}
\includegraphics[width=\textwidth]{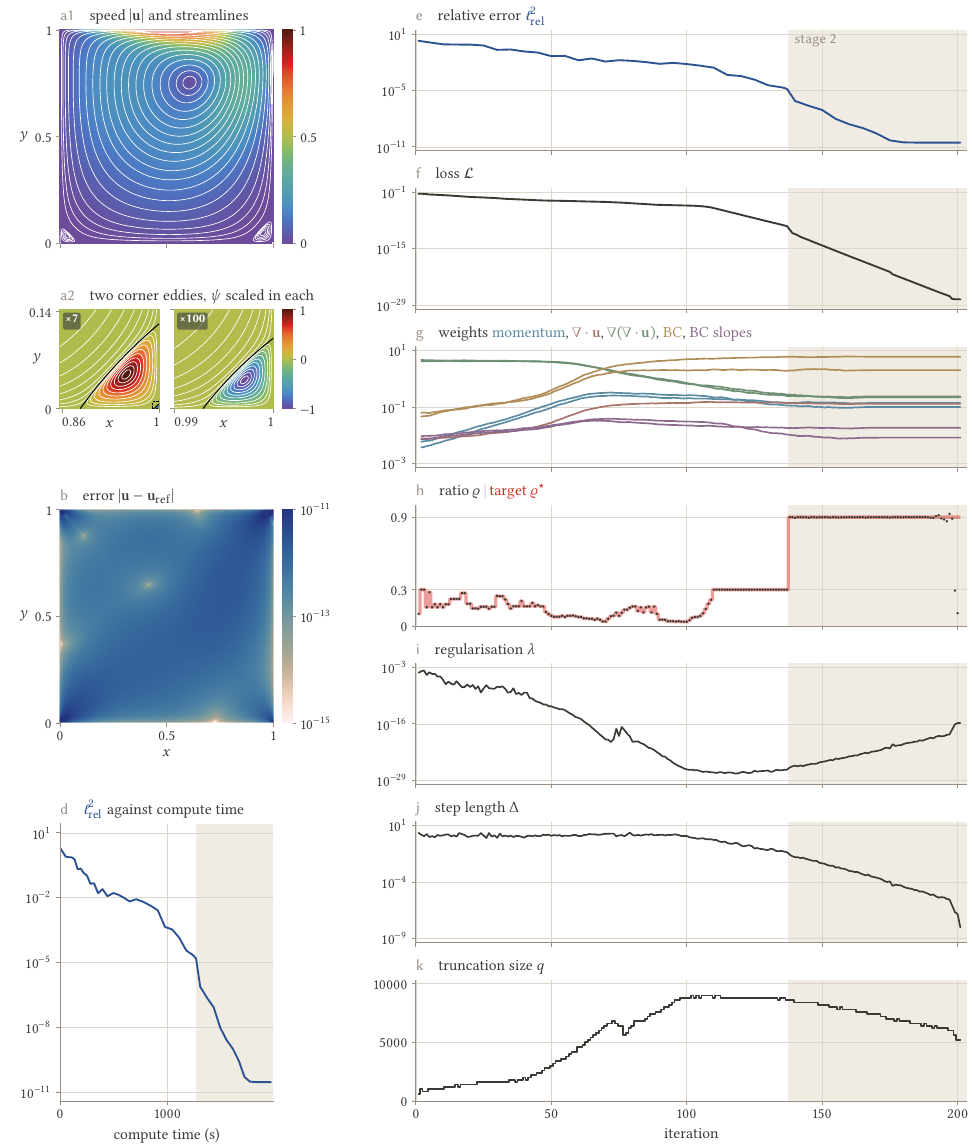}
\par\vspace{8pt}\noindent
\begin{minipage}[t]{0.535\linewidth}\small\raggedright
{\sffamily\bfseries Solution~\thefigbox.}\enspace \AffCaption
\end{minipage}\hfill
\begin{minipage}[t]{0.425\linewidth}\small\arrayrulecolor{boxframe}\setlength{\tabcolsep}{0pt}%
\begin{tabular*}{\linewidth}[t]{@{}l@{\extracolsep{\fill}}r@{}}
\color{afflabel}\sffamily \AffFirstLabel & \AffErr \\
\color{afflabel}\sffamily \AffSecondLabel & \AffSecond \\
\color{afflabel}\sffamily \AffTimeLabel\ (\AffDevice) & \AffWall\,s \\
\color{afflabel}\sffamily iterations & \AffSteps \\
\color{afflabel}\sffamily network & \AffNetwork \\
\color{afflabel}\sffamily parameters & \AffParams\ ($\AffShape$) \\
\color{afflabel}\sffamily sketch & $\AffSketchRes \times \AffSketchPar$ \\
\color{afflabel}\sffamily \AffPointsLabel & \AffPoints \\
\end{tabular*}
\end{minipage}
\end{figure}

\begin{figure}[p]
\definecolor{afflabel}{HTML}{5F5850}%
\input{figures/affiche/affiche-naca0012-data}%
\affhead{\AffTitle}{\color{ink}$\AffEquation$}\label{sol:naca0012}
\includegraphics[width=\textwidth]{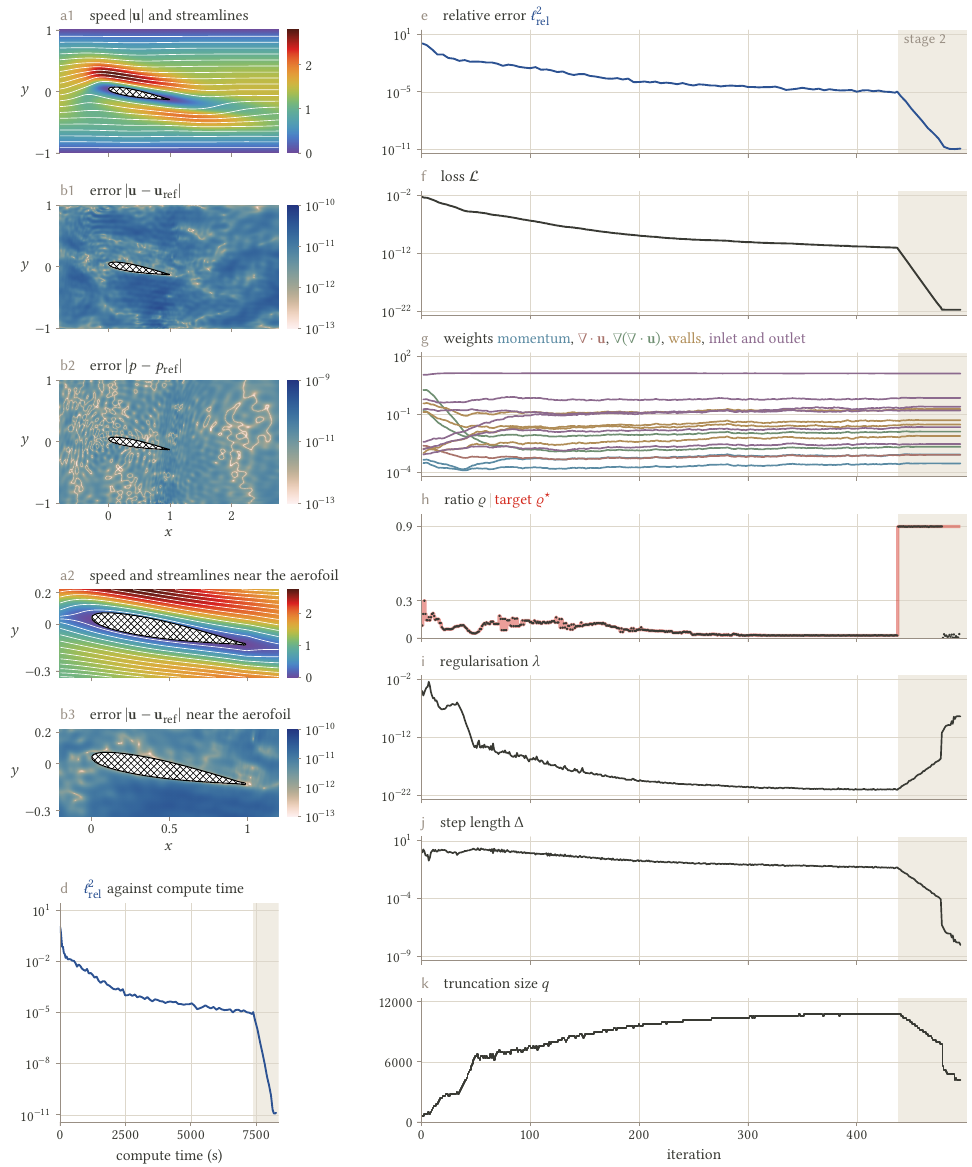}
\par\vspace{8pt}\noindent
\begin{minipage}[t]{0.535\linewidth}\small\raggedright
{\sffamily\bfseries Solution~\thefigbox.}\enspace \AffCaption
\end{minipage}\hfill
\begin{minipage}[t]{0.425\linewidth}\small\arrayrulecolor{boxframe}\setlength{\tabcolsep}{0pt}%
\begin{tabular*}{\linewidth}[t]{@{}l@{\extracolsep{\fill}}r@{}}
\color{afflabel}\sffamily \AffFirstLabel & \AffErr \\
\color{afflabel}\sffamily \AffSecondLabel & \AffSecond \\
\color{afflabel}\sffamily \AffTimeLabel\ (\AffDevice) & \AffWall\,s \\
\color{afflabel}\sffamily iterations & \AffSteps \\
\color{afflabel}\sffamily network & \AffNetwork \\
\color{afflabel}\sffamily parameters & \AffParams\ ($\AffShape$) \\
\color{afflabel}\sffamily sketch & $\AffSketchRes \times \AffSketchPar$ \\
\color{afflabel}\sffamily \AffPointsLabel & \AffPoints \\
\end{tabular*}
\end{minipage}
\end{figure}

\begin{figure}[p]
\definecolor{afflabel}{HTML}{5F5850}%
\input{figures/affiche/affiche-ns3d-backward-step-data}%
\affhead{\AffTitle}{\color{ink}$\AffEquation$}\label{sol:ns3d-backward-step}
\includegraphics[width=\textwidth]{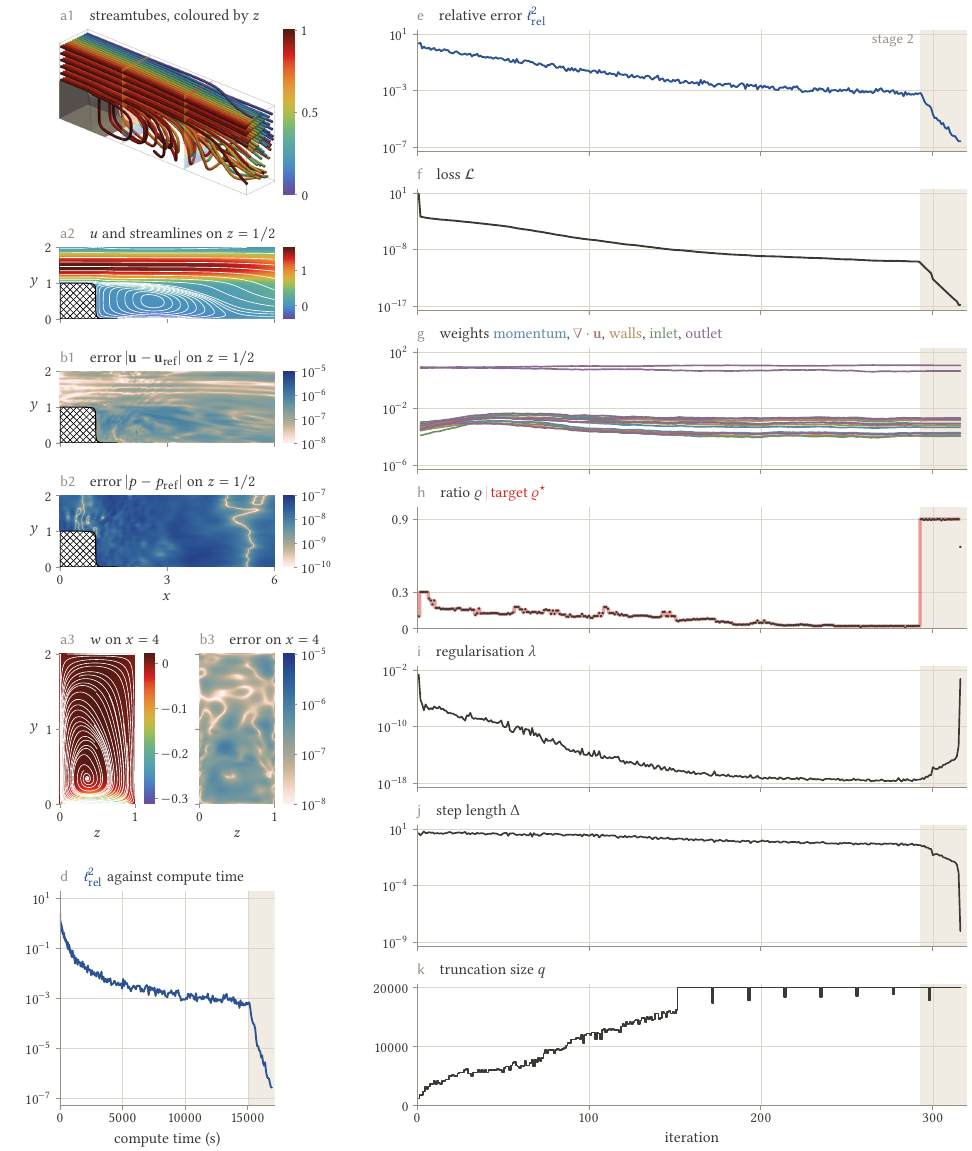}
\par\vspace{8pt}\noindent
\begin{minipage}[t]{0.535\linewidth}\small\raggedright
{\sffamily\bfseries Solution~\thefigbox.}\enspace \AffCaption
\end{minipage}\hfill
\begin{minipage}[t]{0.425\linewidth}\small\arrayrulecolor{boxframe}\setlength{\tabcolsep}{0pt}%
\begin{tabular*}{\linewidth}[t]{@{}l@{\extracolsep{\fill}}r@{}}
\color{afflabel}\sffamily \AffFirstLabel & \AffErr \\
\color{afflabel}\sffamily \AffSecondLabel & \AffSecond \\
\color{afflabel}\sffamily \AffTimeLabel\ (\AffDevice) & \AffWall\,s \\
\color{afflabel}\sffamily iterations & \AffSteps \\
\color{afflabel}\sffamily network & \AffNetwork \\
\color{afflabel}\sffamily parameters & \AffParams\ ($\AffShape$) \\
\color{afflabel}\sffamily sketch & $\AffSketchRes \times \AffSketchPar$ \\
\color{afflabel}\sffamily \AffPointsLabel & \AffPoints \\
\end{tabular*}
\end{minipage}
\end{figure}

\begin{figure}[p]
\definecolor{afflabel}{HTML}{5F5850}%
\input{figures/affiche/affiche-kovasznay-identification-data}%
\affhead{\AffTitle}{\color{ink}$\AffEquation$}\label{sol:kovasznay-identification}
\includegraphics[width=\textwidth]{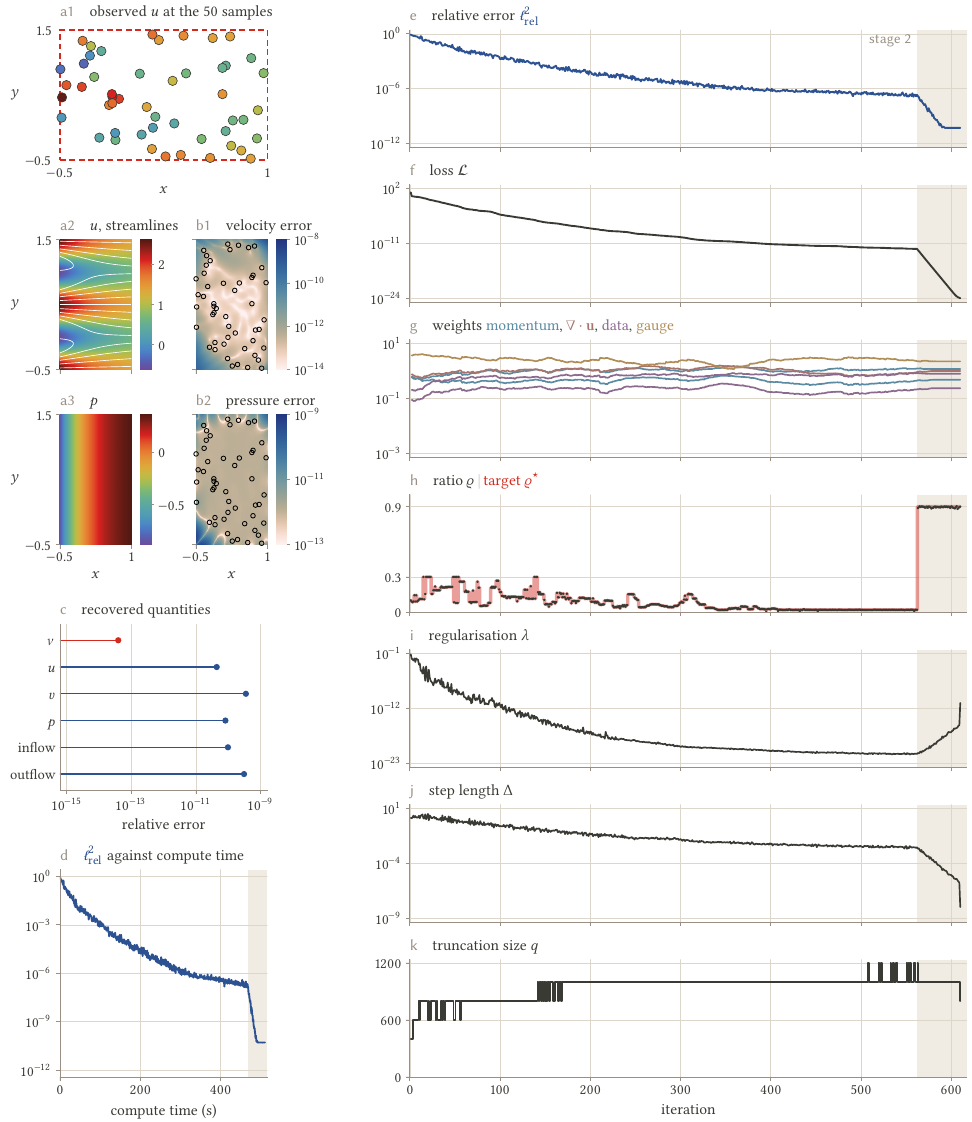}
\par\vspace{8pt}\noindent
\begin{minipage}[t]{0.535\linewidth}\small\raggedright
{\sffamily\bfseries Solution~\thefigbox.}\enspace \AffCaption
\end{minipage}\hfill
\begin{minipage}[t]{0.425\linewidth}\small\arrayrulecolor{boxframe}\setlength{\tabcolsep}{0pt}%
\begin{tabular*}{\linewidth}[t]{@{}l@{\extracolsep{\fill}}r@{}}
\color{afflabel}\sffamily \AffFirstLabel & \AffErr \\
\color{afflabel}\sffamily \AffSecondLabel & \AffSecond \\
\color{afflabel}\sffamily \AffTimeLabel\ (\AffDevice) & \AffWall\,s \\
\color{afflabel}\sffamily iterations & \AffSteps \\
\color{afflabel}\sffamily network & \AffNetwork \\
\color{afflabel}\sffamily parameters & \AffParams\ ($\AffShape$) \\
\color{afflabel}\sffamily sketch & $\AffSketchRes \times \AffSketchPar$ \\
\color{afflabel}\sffamily \AffPointsLabel & \AffPoints \\
\end{tabular*}
\end{minipage}
\end{figure}

\begin{figure}[p]
\definecolor{afflabel}{HTML}{5F5850}%
\input{figures/affiche/affiche-kdv-identification-data}%
\affhead{\AffTitle}{\color{ink}$\AffEquation$}\label{sol:kdv-identification}
\includegraphics[width=\textwidth]{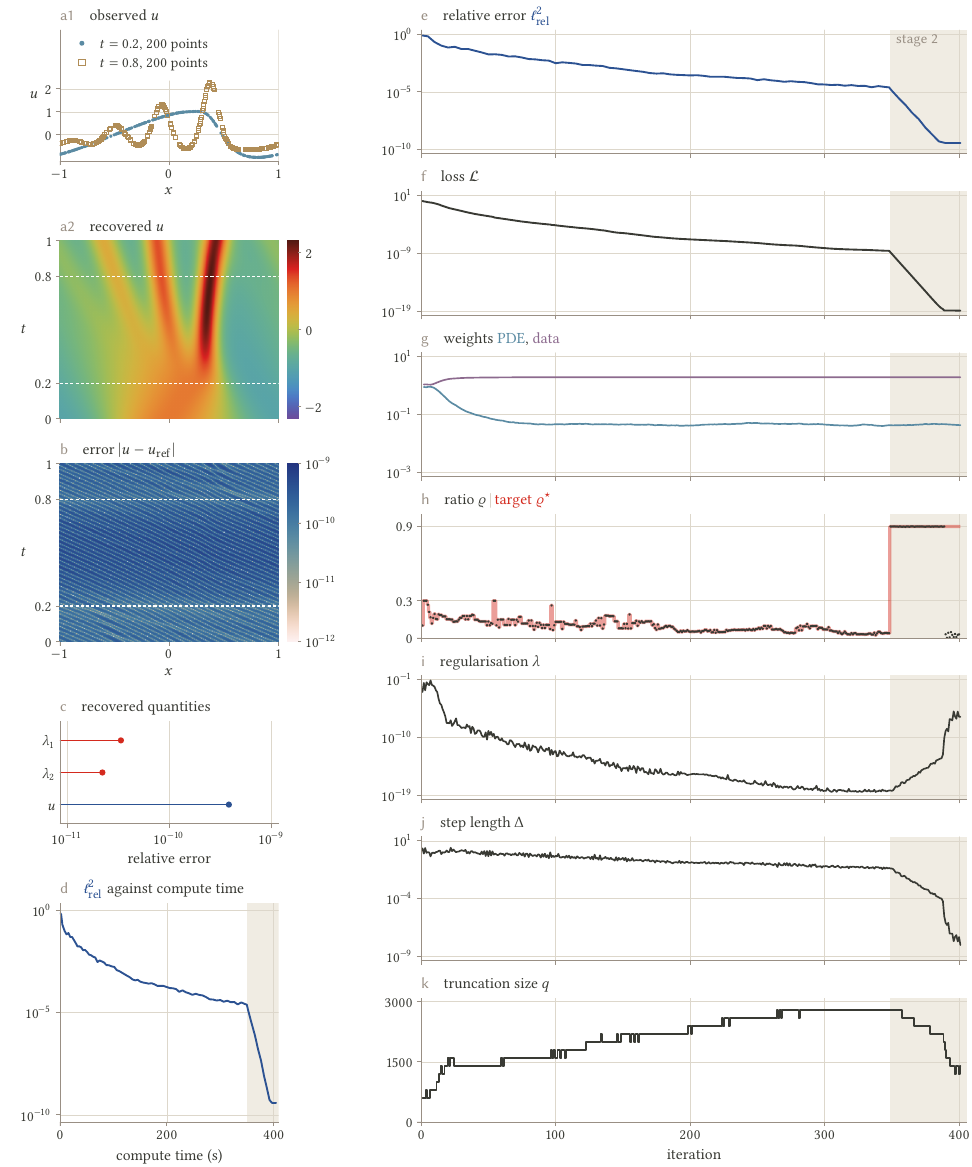}
\par\vspace{8pt}\noindent
\begin{minipage}[t]{0.535\linewidth}\small\raggedright
{\sffamily\bfseries Solution~\thefigbox.}\enspace \AffCaption
\end{minipage}\hfill
\begin{minipage}[t]{0.425\linewidth}\small\arrayrulecolor{boxframe}\setlength{\tabcolsep}{0pt}%
\begin{tabular*}{\linewidth}[t]{@{}l@{\extracolsep{\fill}}r@{}}
\color{afflabel}\sffamily \AffFirstLabel & \AffErr \\
\color{afflabel}\sffamily \AffSecondLabel & \AffSecond \\
\color{afflabel}\sffamily \AffTimeLabel\ (\AffDevice) & \AffWall\,s \\
\color{afflabel}\sffamily iterations & \AffSteps \\
\color{afflabel}\sffamily network & \AffNetwork \\
\color{afflabel}\sffamily parameters & \AffParams\ ($\AffShape$) \\
\color{afflabel}\sffamily sketch & $\AffSketchRes \times \AffSketchPar$ \\
\color{afflabel}\sffamily \AffPointsLabel & \AffPoints \\
\end{tabular*}
\end{minipage}
\end{figure}

\clearpage
\section*{Acknowledgements}

Joseph Webb's work was supported by NAG Ltd.\ and an EPSRC CASE Award. Coralia Cartis acknowledges the support of the Hong Kong Innovation and Technology Commission (InnoHK Project CIMDA). Coralia Cartis' work was also supported by the EPSRC grant EP/Y028872/1, Mathematical Foundations of Intelligence: An ``Erlangen Programme'' for AI. The authors are grateful to Umberto Zerbinati and Khemraj Shukla
for useful discussions and suggestions regarding the numerical experiments.

\printbibliography

\renewcommand{\appendixname}{Appendix}
\appendix
\section{Problem definitions}
\label{app:problems}

This appendix states the problems with a solution figure in \cref{sec:experiments}: the equations, domain and data, parameters, the training formulation where it differs from the equation, and the reference for the error. The reference is never used in training. The remaining problems of \cref{tab:results,tab:fast} are specified on the website, \url{https://taro.wephy.com}, one page each.

\newcommand{\problemgroup}[1]{\par\addvspace{14pt}\needspace{16\baselineskip}%
  \noindent{\large\sffamily\bfseries\color{ink}#1}\par\nobreak\vspace{2pt}}
\newcommand{\problementry}[2]{\par\addvspace{10pt}\needspace{5\baselineskip}%
  \noindent{\sffamily\color{ink}#1\hfill{\color{warmgrey}#2}}\par\nobreak
  \vspace{2pt}{\color{boxframe}\hrule height 0.4pt}\nobreak\vspace{5pt}\noindent\ignorespaces}

\problemgroup{Forward problems}

\problementry{Kuramoto--Sivashinsky~\cite{Kuramoto1978Diffusion,Sivashinsky1977Nonlinear}}{\Cref{sol:kuramoto-sivashinsky}} For $x \in [0, 2\pi)$, periodic, and $t \in [0, 1]$,
\begin{gather*}
u_t + \alpha u u_x + \beta u_{xx} + \gamma u_{xxxx} = 0, \\
u(x, 0) = \cos x\,(1 + \sin x), \qquad \alpha = 100/16, \quad \beta = 100/16^2, \quad \gamma = 100/16^4.
\end{gather*}
This is the benchmark of \textcite{Wang2024Causality}. Posed for the potential $w$, $u = w_x$, on ten time subdomains of length $0.1$, each with initial values of $u$ and $u_x$ taken from the end of the one before. Reference: Fourier spectral, 512 modes, ETDRK4~\cite{Cox2002Exponential,Kassam2005Fourth} in extended precision.

\problementry{Complex Ginzburg--Landau~\cite{Aranson2002World}}{\Cref{sol:cgle}} For $x \in [0, 50)$, periodic, and $t \in [0, 20]$,
\begin{gather*}
A_t = A + (1 + \mathrm{i} c_1) A_{xx} - (1 + \mathrm{i} c_3) |A|^2 A, \\
A(x, 0) = \textstyle\sum_{|n| \le 123} a_n e^{2\pi \mathrm{i} n x / 50}, \qquad c_1 = 3, \quad c_3 = -2.
\end{gather*}
The coefficients $a_n$ are a state on the attractor, obtained by integrating a random band-limited state to $t = 300$. Posed for $A = u + \mathrm{i} v$ as two real outputs, on twenty subdomains of length $1$. Reference: Fourier spectral, 256 modes, ETDRK4 in extended precision.

\problementry{Cahn--Hilliard~\cite{Cahn1958Free}}{\Cref{sol:cahn-hilliard}} For $x \in [-1, 1)$, periodic, and $t \in [0, 0.5]$,
\begin{gather*}
u_t = \mu_{xx}, \quad \mu = u^3 - u - \gamma u_{xx}, \\
u(x, 0) = 0.1 \cos \pi x + 0.25 \cos 2\pi x - 0.15 \sin 3\pi x, \qquad \gamma = 0.0025.
\end{gather*}
Posed in mixed form for $(u, \mu)$, on seven subdomains ending at $t = 0.01$, $0.02$, $0.04$, $0.08$, $0.16$, $0.32$, $0.5$. Reference: Fourier spectral, 512 modes, ETDRK4, in 80-bit arithmetic with the linear propagator applied through $\mathrm{expm1}$ and timestep $5 \times 10^{-7}$, accurate to about $10^{-15}$.

\problementry{Lorenz-96~\cite{Lorenz2006Predictability}}{\Cref{sol:lorenz-96}} For $k = 0, \dots, 39$, indices cyclic, and $t \in [0, 5]$,
\begin{gather*}
\dot x_k = (x_{k+1} - x_{k-2}) x_{k-1} - x_k + F, \quad F = 8.
\end{gather*}
The initial state is the state at $t = 20$ of the trajectory from $x_k = F$, except $x_{20} = F + 0.01$, computed by RK4 with timestep $0.01$; it lies on the attractor. Posed on forty subdomains. Reference: a Taylor series in fixed-point arithmetic with 192 fractional bits.

\problementry{Multiscale diffusion}{\Cref{sol:oscillating-coefficient}} On the unit square,
\begin{gather*}
-\nabla \cdot (a \nabla u) = f \ \text{ in } (0, 1)^2, \qquad u = g \ \text{ on } \partial(0, 1)^2, \\
a = \frac{2 + P \sin(2\pi x/\varepsilon)}{2 + P \cos(2\pi y/\varepsilon)} + \frac{2 + \sin(2\pi y/\varepsilon)}{2 + P \sin(2\pi x/\varepsilon)}, \qquad P = 1.8, \\
u^* = \sin(kx + p_1) \sin(ky + p_2) \bigl(1 + \varepsilon \sin(2\pi x/\varepsilon + p_3) \sin(2\pi y/\varepsilon + p_4)\bigr),
\end{gather*}
with $\varepsilon = 3/(16\pi) \approx 0.05968$, $k = \pi^2/3 \approx 3.290$, $p_1 = 0.5381$, $p_2 = 1.488$, $p_3 = 5.035$, $p_4 = 3.658$, and $f$, $g$ those of $u^*$. The coefficient is that of \textcite{Hou1997Multiscale}, but the solution is not their test problem. It is a manufactured smooth mode with a ripple of relative amplitude $\varepsilon$ at the period of the coefficient. The network's inputs are $\cos m\pi(2x - 1)$, $\sin m\pi(2x - 1)$, $\cos m\pi(2y - 1)$ and $\sin m\pi(2y - 1)$ for $m = \tfrac12, 1, 2, \dots, 20$. The largest, 20, is above the highest frequency of $u^*$, $1/\varepsilon + k/2\pi \approx 17.28$ waves per unit. Reference: $u^*$.

\problementry{Landau damping~\cite{Landau1946Vibrations}}{\Cref{sol:landau-damping}} For $x \in [0, 4\pi)$, periodic, $v \in \mathbb{R}$ and $t \in [0, 10]$,
\begin{gather*}
f_t + v f_x - E f_v = 0, \quad E_x = 1 - \textstyle\int f \,\mathrm{d}v, \\
f(x, v, 0) = (1 + \alpha \cos kx) M(v), \qquad M = e^{-v^2/2} / \sqrt{2\pi}, \quad \alpha = 0.01, \quad k = 0.5.
\end{gather*}
Posed for $g = e^{-v^2/4} (f/M - 1)/\alpha$, which decays as $\lvert v \rvert \to \infty$, with $E$ computed from $g$; on eight subdomains, the first half of a run of sixteen subdomains to $t = 20$. Reference: a Hermite expansion in $v$~\cite{Grant1967Fourier}, accurate to about $4 \times 10^{-14}$ in $g$ on $t \le 10$.

\problementry{Kolmogorov flow~\cite{Meshalkin1961Investigation}}{\Cref{sol:kolmogorov}} For $\mathbf{x} \in [0, 2\pi)^2$, periodic, and $t \in [0, 5]$,
\begin{gather*}
\mathbf{u}_t + (\mathbf{u} \cdot \nabla) \mathbf{u} + \nabla p - \nu \Delta \mathbf{u} = \sin(4y) \mathbf{e}_x, \quad \nabla \cdot \mathbf{u} = 0, \\
\omega(\mathbf{x}, 0) = 0.1 \omega_{\mathrm{lam}} + \sin x \cos y + 0.5 \cos(2x + y), \qquad \omega_{\mathrm{lam}} = -\cos(4y)/(4\nu), \quad \nu = 0.05,
\end{gather*}
with $\omega = v_x - u_y$ and the initial velocity that of $\omega(\cdot, 0)$. Posed for $(u, v, p)$ on ten subdomains of length $0.5$. Reference: Fourier spectral, $256^2$ modes, ETDRK4.

\problementry{Lid-driven cavity}{\Cref{sol:lid-driven-cavity}} On the unit square,
\begin{gather*}
(\mathbf{u} \cdot \nabla) \mathbf{u} + \nabla p - \nu \Delta \mathbf{u} = 0, \quad \nabla \cdot \mathbf{u} = 0 \ \text{ in } (0, 1)^2, \qquad \nu = 1/\mathrm{Re}, \quad \mathrm{Re} = 100, \\
\mathbf{u} = (16 x^2 (1 - x)^2, 0) \ \text{ on } y = 1, \qquad \mathbf{u} = 0 \ \text{ on the other walls}.
\end{gather*}
The lid velocity, that of the regularised cavity of \textcite{Shen1991Hopf}, vanishes to second order at the corners, so the solution is smoother at the corners than that of the classical cavity, whose lid velocity is discontinuous there. The equations determine the pressure only up to a constant. Reference: Legendre--Galerkin~\cite{Shen1994Efficient} for the stream function.

\problementry{NACA 0012, manufactured}{\Cref{sol:naca0012}} In a channel past an aerofoil section,
\begin{gather*}
(\mathbf{u} \cdot \nabla) \mathbf{u} + \nabla p - \nu \Delta \mathbf{u} = \mathbf{f}, \quad \nabla \cdot \mathbf{u} = 0 \ \text{ in } \Omega, \qquad \nu = 0.05.
\end{gather*}
The domain $\Omega$ is the channel $[-1, 4] \times [-1, 1]$ without a NACA 0012 aerofoil of length 1 with a rounded trailing edge, at an angle of attack of $10^\circ$. The aerofoil is $\Phi < 0$ for an analytic level set $\Phi$. The exact solution $(\mathbf{u}^*, p^*)$ is in closed form, with $\mathbf{u}^*$ derived from a stream function and so divergence-free. It slips along the aerofoil without crossing it, vanishes on the channel walls, and enters and leaves as $(1.5(1 - y^2), 0)$, of mean speed $1$. The Reynolds number from this mean speed and the chord is $\mathrm{Re} = 1 \cdot 1/\nu = 20$. The forcing $\mathbf{f}$ is that of $(\mathbf{u}^*, p^*)$. Data: $\mathbf{u} = \mathbf{u}^*$ on the section, the walls and the inlet; the traction of $(\mathbf{u}^*, p^*)$ at the outlet. Reference: $(\mathbf{u}^*, p^*)$, stated in full on the website.

\problementry{3D backward-facing step, manufactured}{\Cref{sol:ns3d-backward-step}} In a channel with a step,
\begin{gather*}
(\mathbf{u} \cdot \nabla) \mathbf{u} + \nabla p - \nu \Delta \mathbf{u} = \mathbf{f}, \quad \nabla \cdot \mathbf{u} = 0 \ \text{ in } \Omega, \qquad \nu = 10^{-3}.
\end{gather*}
The domain $\Omega \subset [0, 10] \times [0, 2] \times [0, 1]$ is a channel of section $1 \times 1$ that widens to $2 \times 1$ at a step of height 1 at $x = 1$, with both edges of the step rounded to radius $0.1$. The exact solution is $\mathbf{u}^* = (\psi_y, -\psi_x + \chi_z, -\chi_y)$ for closed-form $\psi$ and $\chi$, so it is divergence-free, and $p^*$ is in closed form too. It separates at the step, recirculates behind it and carries a streamwise vortex, and it slips along every wall and crosses none. The forcing $\mathbf{f}$ is that of $(\mathbf{u}^*, p^*)$. Data: $\mathbf{u} = \mathbf{u}^*$ on the walls and the inlet $x = 0$; both $\mathbf{u} = \mathbf{u}^*$ and the traction of $(\mathbf{u}^*, p^*)$ at the outlet $x = 10$, which over-specifies the outlet. Reference: $(\mathbf{u}^*, p^*)$, stated in full on the website.

\problemgroup{Inverse problems}

\problementry{Kovasznay flow from 50 velocity samples~\cite{Kovasznay1948Laminar}}{\Cref{sol:kovasznay-identification}} In $\Omega = (-0.5, 1) \times (-0.5, 1.5)$,
\begin{gather*}
(\mathbf{u} \cdot \nabla) \mathbf{u} + \nabla p - \nu \Delta \mathbf{u} = 0, \quad \nabla \cdot \mathbf{u} = 0.
\end{gather*}
Unknown: $\mathbf{u}$, $p$, $\nu$. Data: $\mathbf{u}$ at 50 random points of $\Omega$, from Kovasznay's exact solution at $\mathrm{Re} = 1/\nu = 40$. No boundary data are given. The pressure $p$ is never observed, and its constant is fixed at the point $(1, 0.5)$. Truth: $\nu = 1/40$. Reference: the exact solution.

\problementry{Korteweg--de Vries from two snapshots, after \textcite{Raissi2019Physics-InformedEquations}}{\Cref{sol:kdv-identification}} For $x \in [-1, 1)$, periodic, and $t \in [0, 1]$,
\begin{gather*}
u_t + \lambda_1 u u_x + \lambda_2 u_{xxx} = 0.
\end{gather*}
Unknown: $u$, $\lambda_1$, $\lambda_2$. Data: $u$ at 200 random points of the line $t = 0.2$ and at 200 of the line $t = 0.8$, from the dataset of \textcite{Raissi2019Physics-InformedEquations}, the solution from $u(x, 0) = \cos \pi x$ on a grid of 512 points in $x$. Nothing else is observed, not even the initial state. Truth: $\lambda_1 = 1$, $\lambda_2 = 0.0025$. Reference: the dataset on $[0, 1]$, accurate to $6 \times 10^{-12}$: it differs by that much, in the relative $L^2$ norm, from our own solution of the same problem in 80-bit arithmetic.

\problemgroup{Phenomena}

\problementry{Wake behind a cylinder}{\Cref{fig:wake}} In a channel past a cylinder,
\begin{gather*}
(\mathbf{u} \cdot \nabla) \mathbf{u} + \nabla p - \nu \Delta \mathbf{u} = 0, \quad \nabla \cdot \mathbf{u} = 0 \ \text{ in } [0, 2.2] \times [0, 0.41] \setminus B_{0.05}(0.2, 0.2), \\
\mathbf{u} = \bigl(1.2 y (0.41 - y)/0.41^2, 0\bigr) \ \text{ at } x = 0, \qquad -p + \nu u_x = \nu v_x = 0 \text{ at } x = 2.2, \\
\mathbf{u} = 0 \ \text{ on the walls and the cylinder},
\end{gather*}
with $B_{0.05}(0.2, 0.2)$ the cylinder, the disc of radius $0.05$ centred at $(0.2, 0.2)$, and $\mathrm{Re} = 0.2 \cdot 0.1/\nu$, from the mean inflow speed and the diameter. The channel and the cylinder are those of the benchmark of \textcite{Schafer1996Benchmark}. The steady equations are solved at $\mathrm{Re} = 5$, $10$, $20$, $40$, each from the network of the one before, in 100 iterations each, to root-mean-square residuals in the interior of $2.6 \times 10^{-3}$ to $6.7 \times 10^{-3}$. The unsteady equations are solved at $\mathrm{Re} = 1000$, from the $\mathrm{Re} = 40$ solution plus a small divergence-free perturbation, of largest speed $10^{-2}$ times the mean inflow speed, on thirty subdomains of length $0.5$.

\problementry{Lid-driven cavity across Reynolds numbers}{\Cref{fig:cavity}} The lid-driven cavity above, steady at $\mathrm{Re} = 1000$, $2000$, $3200$, $5000$, $7500$, $10{,}000$. At $\mathrm{Re} = 12{,}000$ the time-dependent equations, $\mathbf{u}_t + (\mathbf{u} \cdot \nabla) \mathbf{u} + \nabla p - \nu \Delta \mathbf{u} = 0$, are solved from the steady $\mathrm{Re} = 10{,}000$ solution, on sixteen subdomains of length $1.5$ to $t = 24$.

\problementry{Stokes flow in a wedge}{\Cref{fig:stokes-wedge}} After \textcite{Jnini2026Curvature}, in the triangle with vertices $(0, 2)$, $(1, 2)$ and $(1/2, 0)$,
\begin{equation*}
    -\Delta \mathbf{u} + \nabla p = \mathbf{0}, \qquad \nabla \cdot \mathbf{u} = 0,
\end{equation*}
with $\mathbf{u} = (16 x^2 (1 - x)^2, 0)$ on the lid $y = 2$ and $\mathbf{u} = \mathbf{0}$ on the other two walls. The pressure is determined up to a constant, which training does not fix. As in the cavity, the gradient of the continuity equation is imposed in the interior, and the derivative of the velocity along each wall on the walls. Reference: Taylor--Hood finite elements, with polynomials of degree 7 for the velocity and 6 for the pressure; its error near the lid is about $3 \times 10^{-12}$, and about $10^{-14}$ for $y < 1$.

\needspace{16\baselineskip}
\section{Networks}
\label{app:networks}

The runs of \cref{sec:experiments} use two networks: a sine network and, for the problems in five or more dimensions, a separable network. Here we define both and list the network of every run of \cref{tab:results} in \cref{tab:networks}.

A sine network with $L$ hidden layers is the multilayer perceptron
\begin{equation*}
    \bm{u}_{\bm\theta}(\bm{x}, t) = \mathbf{W}_{L+1} \sin\bigl( \cdots \sin( \omega_1 ( \mathbf{W}_1 \mathbf{e}(\bm{x}, t) + s_1 \mathbf{b}_1 ) ) \cdots \bigr) + \mathbf{b}_{L+1},
\end{equation*}
whose hidden layer $l$ applies $\sin(\omega_l (\mathbf{W}_l\,\cdot\, + s_l \mathbf{b}_l))$ to the output of the layer before, with a frequency $\omega_l$. Its parameters are the weights $\mathbf{W}_l$, the biases $\mathbf{b}_l$ and one positive scalar per hidden layer, the bias scale $s_l$, which starts at $1$. The frequencies can be learned parameters, but in this work they are fixed at $\omega_l = 1$. The embedding $\mathbf{e}$ normalises every input to $[-1, 1]$ over the domain of the problem, and time over each time subdomain on its own. A periodic embedding~\cite{Dong2021Periodic} replaces each normalised spatial input $x'$ in $\mathbf{e}$ by $\cos(m \pi x')$ and $\sin(m \pi x')$ for the modes $m = 1, 2, \dots$ up to a chosen number, which makes the network periodic in space over the domain. Time is never embedded. Multiscale diffusion (\cref{sol:oscillating-coefficient}) adds the mode $1/2$, which is not periodic over the domain, to the whole numbers up to $20$. The weights are drawn as by \textcite{Sitzmann2020ImplicitFunctions} for these frequencies.

A separable network~\cite{Cho2023Separable} of rank $R$ gives each of its $d$ inputs a network of its own and multiplies their outputs:
\begin{equation*}
    u_{\bm\theta}(x_1, \dots, x_d) = \sum_{r=1}^{R} w_r \varphi_r + b + h(\bm\varphi - \mathbf{1}), \qquad \varphi_r = \prod_{i=1}^{d} f_{i,r}(x_i).
\end{equation*}
Each branch $f_i$ is a sine network, with a bias scale per hidden layer, from the normalised input $x_i$ to the $R$ numbers $f_{i,r}$. Time, where the problem has it, is one more input. The products $\varphi_r$ are combined linearly and by the head $h$, a sine network from $R$ numbers to one. Without the head, $u_{\bm\theta}$ is a sum of $R$ products of functions of one variable. The number of parameters grows linearly with $d$. Because each branch depends on its own input alone, the Laplacian takes one pass over the branches instead of one per input. Every branch is initialised near one, so that a product over $d$ inputs is of order one, and the head is initialised near zero.

\renewcommand{\thetable}{\arabic{table}}
\begin{table}[p]
\centering\footnotesize
\caption{The network, collocation points and sketch of every run of \cref{tab:results}. \textit{Network}: the hidden layers of a sine network, as layers $\times$ width; for a separable network those of each branch, with its rank and the hidden layers of its head. \textit{Inputs}: the coordinates that the network takes and, after an arrow, the number of inputs that the embedding passes to its first layer. \textit{Modes}: the number of modes of the embedding, where there is one. \textit{Parameters}: every trained parameter, as in \cref{tab:results}. \textit{Points}: the collocation points of the equation and of all other conditions together, data included, on each time subdomain. \textit{Sketch}: $d_r \times d_p$.}
\label{tab:networks}
\arrayrulecolor{black}%
\setlength{\tabcolsep}{3pt}%
\begin{tabular}{lllrrrrrr}
\toprule
 & & & & & & \multicolumn{2}{c}{Points} & \\
\cmidrule(lr){7-8}
Problem & Network & Inputs & Modes & Outputs & Parameters & equation & other & Sketch \\
\midrule
\multicolumn{9}{l}{\textbf{Forward problems}} \\
\addlinespace[2.5pt]
\multicolumn{9}{l}{\textit{Elliptic equations}} \\
\addlinespace[2.5pt]
\quad Helmholtz & $4 \times 60$ & $2 \to 4$ & 1 & 1 & 11{,}345 & 65{,}536 & 32{,}768 & $10{,}000 \times 5{,}000$ \\
\rowcolor{tableband}\quad Multiscale diffusion & $4 \times 60$ & $2 \to 84$ & 21 & 1 & 16{,}145 & 131{,}072 & 16{,}384 & $24{,}000 \times 12{,}000$ \\
\quad 5D Poisson & separable, $4 \times 40$ & 5 &  & 1 & 41{,}504 & 262{,}144 & 65{,}536 & $40{,}000 \times 20{,}000$ \\
 & rank $60$, head $2 \times 40$ &  &  &  &  &  &  &  \\
\rowcolor{tableband}\quad 10D Poisson & separable, $4 \times 20$ & 10 &  & 1 & 22{,}294 & 131{,}072 & 65{,}536 & $30{,}000 \times 15{,}000$ \\
\rowcolor{tableband} & rank $30$, head $2 \times 40$ &  &  &  &  &  &  &  \\
\quad Kovasznay flow & $4 \times 50$ & 2 &  & 3 & 7{,}957 & 32{,}768 & 8{,}192 & $15{,}000 \times 7{,}500$ \\
\rowcolor{tableband}\quad Lid-driven cavity & $8 \times 60$ & 2 &  & 3 & 25{,}991 & 262{,}144 & 65{,}536 & $15{,}000 \times 12{,}000$ \\
\quad Stokes flow in a wedge & $8 \times 60$ & 2 &  & 3 & 25{,}991 & 262{,}144 & 65{,}536 & $15{,}000 \times 12{,}000$ \\
\rowcolor{tableband}\quad NACA 0012, manufactured & $8 \times 60$ & 2 &  & 3 & 25{,}991 & 131{,}072 & 81{,}920 & $30{,}000 \times 15{,}000$ \\
\quad 3D backward-facing step, manufactured & $6 \times 120$ & 3 &  & 4 & 73{,}570 & 65{,}536 & 49{,}152 & $40{,}000 \times 20{,}000$ \\
\addlinespace[8pt]
\multicolumn{9}{l}{\textit{Parabolic equations}} \\
\addlinespace[2.5pt]
\quad Viscous Burgers & $4 \times 50$ & $2 \to 3$ & 1 & 1 & 7{,}905 & 32{,}768 & 16{,}384 & $8{,}000 \times 4{,}000$ \\
\rowcolor{tableband}\quad Reaction & $4 \times 50$ & $2 \to 3$ & 1 & 1 & 7{,}905 & 32{,}768 & 8{,}192 & $15{,}000 \times 7{,}500$ \\
\quad Reaction--diffusion & $4 \times 50$ & $2 \to 3$ & 1 & 1 & 7{,}905 & 32{,}768 & 8{,}192 & $15{,}000 \times 7{,}500$ \\
\rowcolor{tableband}\quad Allen--Cahn & $4 \times 40$ & $2 \to 3$ & 1 & 1 & 5{,}125 & 65{,}536 & 16{,}384 & $10{,}000 \times 5{,}000$ \\
\quad Cahn--Hilliard & $8 \times 60$ & $2 \to 3$ & 1 & 2 & 25{,}990 & 65{,}536 & 16{,}384 & $30{,}000 \times 15{,}000$ \\
\rowcolor{tableband}\quad Black--Scholes & $5 \times 50$ & 2 &  & 1 & 10{,}406 & 65{,}536 & 65{,}536 & $16{,}000 \times 4{,}000$ \\
\quad 9D log-Fokker--Planck & separable, $3 \times 20$ & 10 &  & 1 & 20{,}594 & 32{,}768 & 32{,}768 & $30{,}000 \times 15{,}000$ \\
 & rank $40$, head $2 \times 40$ &  &  &  &  &  &  &  \\
\rowcolor{tableband}\quad 20D Allen--Cahn & separable, $4 \times 20$ & 21 &  & 1 & 48{,}388 & 524{,}288 &  & $40{,}000 \times 20{,}000$ \\
\rowcolor{tableband} & rank $40$, head $2 \times 40$ &  &  &  &  &  &  &  \\
\quad 100D Hamilton--Jacobi--Bellman & separable, $3 \times 8$ & 101 &  & 1 & 75{,}187 & 524{,}288 &  & $40{,}000 \times 20{,}000$ \\
 & rank $60$, head $2 \times 40$ &  &  &  &  &  &  &  \\
\rowcolor{tableband}\quad 100D Black--Scholes--Barenblatt & separable, $3 \times 8$ & 101 &  & 1 & 75{,}187 & 524{,}288 &  & $40{,}000 \times 20{,}000$ \\
\rowcolor{tableband} & rank $60$, head $2 \times 40$ &  &  &  &  &  &  &  \\
\quad Taylor--Green vortex & $4 \times 120$ & $3 \to 5$ & 1 & 3 & 44{,}647 & 65{,}536 & 16{,}384 & $14{,}000 \times 7{,}000$ \\
\rowcolor{tableband}\quad Beltrami flow & $4 \times 64$ & 4 &  & 4 & 13{,}064 & 65{,}536 & 49{,}152 & $24{,}000 \times 12{,}000$ \\
\addlinespace[8pt]
\multicolumn{9}{l}{\textit{Hyperbolic and dispersive equations}} \\
\addlinespace[2.5pt]
\quad Convection & $6 \times 40$ & $2 \to 3$ & 1 & 1 & 8{,}407 & 65{,}536 & 16{,}384 & $10{,}000 \times 6{,}000$ \\
\rowcolor{tableband}\quad Wave equation & $8 \times 30$ & 2 &  & 1 & 6{,}639 & 65{,}536 & 65{,}536 & $6{,}600 \times 3{,}300$ \\
\quad Klein--Gordon & $4 \times 50$ & 2 &  & 1 & 7{,}855 & 32{,}768 & 24{,}576 & $15{,}000 \times 7{,}500$ \\
\rowcolor{tableband}\quad Korteweg--de Vries & $8 \times 60$ & $2 \to 3$ & 1 & 1 & 25{,}929 & 65{,}536 & 16{,}384 & $16{,}000 \times 8{,}000$ \\
\quad Nonlinear Schrödinger & $6 \times 80$ & $2 \to 9$ & 4 & 2 & 33{,}368 & 65{,}536 & 16{,}384 & $20{,}000 \times 12{,}000$ \\
\rowcolor{tableband}\quad Landau damping & $6 \times 60$ & $3 \to 4$ &  & 1 & 18{,}667 & 65{,}536 & 18{,}432 & $20{,}000 \times 10{,}000$ \\
\addlinespace[8pt]
\multicolumn{9}{l}{\textit{Chaotic systems}} \\
\addlinespace[2.5pt]
\quad Lorenz-63 & $3 \times 40$ & 1 &  & 3 & 3{,}486 & 8{,}192 & 1 & $5{,}000 \times 2{,}500$ \\
\rowcolor{tableband}\quad Lorenz-96 & $3 \times 60$ & 1 &  & 40 & 9{,}883 & 8{,}192 & 1 & $16{,}000 \times 8{,}000$ \\
\quad Kuramoto--Sivashinsky & $5 \times 60$ & $2 \to 5$ & 2 & 1 & 15{,}066 & 32{,}768 & 16{,}384 & $12{,}000 \times 8{,}000$ \\
\rowcolor{tableband}\quad Complex Ginzburg--Landau & $5 \times 80$ & $2 \to 9$ & 4 & 2 & 26{,}887 & 65{,}536 & 8{,}192 & $20{,}000 \times 10{,}000$ \\
\quad Kolmogorov flow & $4 \times 120$ & $3 \to 5$ & 1 & 3 & 44{,}647 & 65{,}536 & 16{,}384 & $15{,}000 \times 10{,}000$ \\
\addlinespace[12pt]
\multicolumn{9}{l}{\textbf{Inverse problems}} \\
\addlinespace[2.5pt]
\quad Kovasznay flow, identification & $4 \times 80$ & 2 &  & 3 & 19{,}928 & 32{,}768 & 51 & $20{,}000 \times 10{,}000$ \\
\rowcolor{tableband}\quad Viscous Burgers, identification & $4 \times 50$ & $2 \to 3$ & 1 & 1 & 7{,}907 & 32{,}768 & 100 & $8{,}000 \times 4{,}000$ \\
\quad Korteweg--de Vries, identification & $8 \times 40$ & $2 \to 3$ & 1 & 1 & 11{,}691 & 65{,}536 & 400 & $15{,}000 \times 7{,}500$ \\
\rowcolor{tableband}\quad Kolmogorov flow, identification & $6 \times 64$ & $3 \to 5$ & 1 & 3 & 21{,}387 & 32{,}768 & 5{,}000 & $24{,}000 \times 12{,}000$ \\
\bottomrule
\end{tabular}

\end{table}

\end{document}